\pdfoutput=1
\documentclass{article}

\usepackage{arxiv}

\usepackage[utf8]{inputenc}
\usepackage[T1]{fontenc}
\usepackage{microtype}
\usepackage{amsmath,amssymb,amsthm}
\usepackage{graphicx}
\usepackage{booktabs}
\usepackage{multirow}
\usepackage{subcaption}
\usepackage{algorithm}
\usepackage{algorithmic}
\usepackage{xcolor}
\usepackage[
  colorlinks=true,
  linkcolor=blue!55!black,
  citecolor=blue!55!black,
  urlcolor=blue!55!black
]{hyperref}

\newtheorem{proposition}{Proposition}

\title{MARL-CD: Cooperative Multi-Agent Reinforcement Learning for Causal Discovery}
\shorttitle{MARL-CD: Cooperative Multi-Agent RL for Causal Discovery}
\undertitle{Preprint}

\author{
  Yuan Le \\
  School of Mathematics and Statistics, Fuzhou University \\
  \texttt{leyuan@fzu.edu.cn}
}
\date{}

\begin{document}
\maketitle

\begin{abstract}
Score-based causal discovery seeks a directed acyclic graph (DAG) that minimizes a regularized goodness-of-fit criterion over a super-exponential combinatorial search space. Existing reinforcement learning (RL) formulations face fundamental trade-offs: one-shot adjacency decoders suffer from quadratic credit-assignment bottlenecks and cyclic rollouts, sequential ordering policies evaluate dense complete super-DAGs that defer sparsity recovery entirely to post-processing, and stateless unconstrained samplers forgo observational conditioning and node-level credit. We introduce \textbf{MARL-CD}, a cooperative multi-agent RL framework that casts causal discovery as a variable-level Markov game directly in DAG space. Assigning one parameter-shared agent to each variable, \texttt{MARL-CD} executes concurrent edge additions, deletions, and single-step reversals while strictly guaranteeing acyclicity through two-phase conflict resolution and exact reachability masking, eliminating soft acyclicity penalties. To align local updates with global graph quality, \texttt{MARL-CD} pairs node-decomposed score credit assignment with a permutation-equivariant, data-conditioned graph policy, further augmented by elite warm-starts and topological-order relocation to escape local ordering traps on larger graphs. Experiments on nine synthetic and real-world benchmarks against $13$ baselines show that \texttt{MARL-CD} achieves consistent structural accuracy across diverse causal mechanisms and noise settings, substantially improving sample efficiency over single-agent RL methods while guaranteeing $100\%$ valid DAGs.
\end{abstract}


\section{Introduction}
\label{sec:intro}

Recovering causal structure from purely observational data, formalized as learning a directed acyclic graph (DAG) over $d$ observed variables, is a foundational problem in biology, econometrics, medicine, and scientific machine learning~\cite{pearl2009causality,sachs2005causal,spirtes2000causation}. Among the major families of causal discovery algorithms, score-based methods assign a regularized goodness-of-fit criterion such as the Bayesian Information Criterion (BIC)~\cite{schwarz1978estimating} to each candidate DAG and seek an optimal graph minimizing this score over the space of all $d$-node DAGs $\mathbb{D}_d$. Despite strong asymptotic consistency guarantees under identifiable structural causal models (SCMs)~\cite{peters2014causal}, exact score optimization is NP-hard~\cite{chickering1996learning} due to the super-exponential growth of $\mathbb{D}_d$ and the non-local combinatorial nature of the acyclicity constraint.

Existing causal discovery families navigate this intractability through distinct structural trade-offs. Constraint-based algorithms such as \texttt{PC}~\cite{spirtes2000causation} rely on sequential conditional independence tests whose statistical power degrades rapidly with conditioning-set size and graph density, whereas greedy equivalence search (\texttt{GES}~\cite{chickering2002optimal}) is asymptotically consistent under faithfulness but can suffer finite-sample errors and local optima on dense graphs. Functional asymmetry methods such as \texttt{DirectLiNGAM}~\cite{shimizu2011directlingam} recover linear non-Gaussian models rapidly, yet fail when noises are Gaussian or mechanisms are nonlinear. Continuous optimization methods, pioneered by \texttt{NOTEARS}~\cite{zheng2018dags,zheng2020learning} and extended by \texttt{DAG-GNN}~\cite{yu2019dag}, \texttt{GraN-DAG}~\cite{lachapelle2020gradient}, \texttt{GOLEM}~\cite{ng2020role}, and \texttt{DAGMA}~\cite{bello2022dagma}, replace combinatorial search with smooth acyclicity constraints, but restrict the objective to differentiable surrogates and remain sensitive to non-convex local minima and noise-variance assumptions. More recently, amortized causal discovery foundation models such as \texttt{AVICI}~\cite{lorch2022avici}, \texttt{TabCausal}~\cite{li2026tabcausal}, \texttt{CDFM}~\cite{qiao2026cdfm}, and \texttt{DAG-FM}~\cite{chen2026dagfm} enable sub-second zero-shot inference via large-scale synthetic pretraining, yet exhibit amortization gaps under distribution shift and do not guarantee strictly acyclic outputs at test time.

Reinforcement learning (RL) has emerged as a flexible score-based search approach because it treats arbitrary exact regression backends, including linear regression (\texttt{LR}), quadratic regression (\texttt{QR}), and Gaussian process regression (\texttt{GPR}), together with discrete $\ell_0$-penalized scoring criteria such as equal- or unequal-variance BIC, as a black-box reward~\cite{zhu2020causal}. Existing single-agent RL formulations, however, face persistent trade-offs between credit assignment, structural feasibility, and sample efficiency. One-shot graph generators such as \texttt{RL-BIC}~\cite{zhu2020causal} decode the entire adjacency matrix from a single global reward while penalizing cycles softly, expending evaluations on cyclic graphs and struggling to assign credit across $d(d-1)$ coupled edge decisions. Ordering-based methods such as \texttt{CORL}~\cite{wang2021ordering}, \texttt{RCL-OG}~\cite{yang2023reinforcement}, and \texttt{GARL}~\cite{yang2023causal} guarantee acyclicity by generating topological permutations sequentially, but evaluate dense complete super-DAGs and defer sparsity recovery entirely to post-hoc pruning. More recently, \texttt{ALIAS}~\cite{duong2025alias} maps an unconstrained continuous vector directly to a valid DAG in $O(d^2)$ time; while fast on equal-variance linear graphs, its stateless, data-blind policy relies solely on a global scalar reward without experience reuse, reducing matched-budget sample efficiency and degrading under unequal-variance scoring.

In this paper, we observe that score-based causal discovery possesses a natural \emph{node-level cooperative structure}: iteratively refining the parent set $\mathrm{pa}(i)$ of each variable $X_i$ is a local decision problem of linear action dimension $O(d)$, coupled across variables only through global acyclicity and shared likelihood terms. Building on this structural alignment with cooperative multi-agent PPO (\texttt{MAPPO}~\cite{yu2022surprising}), we introduce \textbf{MARL-CD}, a cooperative multi-agent reinforcement learning framework that searches directly on the DAG manifold $\mathbb{D}_d$. Rather than decoding an entire adjacency matrix in one shot or collapsing search to complete permutations, \texttt{MARL-CD} assigns one parameter-shared agent to each variable node to concurrently refine local parent sets while strictly preserving acyclicity at every transition.

Our main contributions are as follows:
\begin{itemize}
    \item \textbf{Cooperative DAG-Manifold Markov Game with Hard Acyclicity Coordination:} We formulate score-based causal discovery as a finite-horizon cooperative Markov game over $d$ variable agents equipped with single-step edge additions, deletions, and reversals. Pairing exact reachability masking with \emph{Two-Phase Conflict-Resolved DAG Coordination} provably guarantees $100\%$ DAG-manifold invariance, eliminating soft matrix-exponential penalties and penalty-schedule tuning.
    \item \textbf{Node-Decomposed Credit Assignment and Data-Conditioned Architecture:} To resolve multi-agent credit assignment across equal- and unequal-variance BIC objectives, we combine node-level score decomposition with participation-aware reward shaping. A shared-graph centralized training with decentralized execution (CTDE) architecture conditions a bidirectional graph neural network and parameter-shared pairwise actor on observational data features, keeping its learnable parameter count $O(1)$ with respect to $d$.
    \item \textbf{Elite-Guided Warm-Starts and Topological Relocation:} To accelerate convergence and escape local ordering traps on larger graphs ($d \ge 30$), \texttt{MARL-CD} combines elite warm-starts and rectified experience distillation with a topological-order relocation operator that re-orients learned sparse structures in a single acyclic move.
    \item \textbf{Comprehensive Multi-Paradigm Empirical Validation:} Across nine synthetic and real-world benchmarks against $13$ baselines spanning six methodological families, \texttt{MARL-CD} achieves consistently strong structural accuracy across diverse causal mechanisms and noise regimes while guaranteeing $100\%$ valid DAGs. In particular, it substantially improves accuracy and sample efficiency over one-shot RL decoders, achieves competitive accuracy with consistently higher sample efficiency relative to ordering-based RL, avoids the assumption-specific breakdowns of specialized and continuous solvers, outperforms zero-shot foundation models across nearly all regimes, and complements stateless continuous-space RL under matched evaluation budgets.
\end{itemize}

The remainder of this paper is organized as follows. Section~\ref{sec:related_work} reviews related work across classical, continuous, RL-based, and amortized causal discovery methods. Section~\ref{sec:method} presents the \texttt{MARL-CD} formulation, coordination mechanism, credit assignment, neural architecture, and training algorithm. Section~\ref{sec:experiments} reports our empirical evaluation and ablation studies, and Section~\ref{sec:conclusion} concludes with a discussion of limitations and future directions.

\section{Related Work}
\label{sec:related_work}

Causal structure learning from observational data spans several complementary methodological traditions~\cite{spirtes2000causation,pearl2009causality,zhang2021gcastle,zheng2024causal}. Below, we review the principal families of methods and situate \texttt{MARL-CD} within the literature on reinforcement learning and foundation-model approaches.

\paragraph{Constraint-Based, Greedy Score-Based, and Functional Methods.}
Classical constraint-based methods such as \texttt{PC} and order-independent \texttt{PC-stable}~\cite{spirtes2000causation,colombo2014order} infer the causal skeleton via conditional independence tests and orient edges using $v$-structures and Meek rules; however, hypothesis-test accuracy deteriorates rapidly as graph density and conditioning-set size grow. Greedy score-based methods such as \texttt{GES}~\cite{chickering2002optimal} search over Markov equivalence classes through forward edge additions and backward deletions, offering asymptotic consistency under faithfulness but risking finite-sample local optima and severe slowdown on dense graphs. Functional causal models exploit structural asymmetries for full DAG identifiability~\cite{peters2014causal}: \texttt{DirectLiNGAM}~\cite{shimizu2011directlingam} recovers linear non-Gaussian models via sequential independence testing, while \texttt{CAM}~\cite{buhlmann2014cam} combines order search with generalized additive model (GAM) pruning for additive nonlinear mechanisms. Although highly effective when their parametric assumptions hold, functional methods degrade substantially under misspecification (e.g., \texttt{DirectLiNGAM} on Gaussian noise).

\paragraph{Continuous Differentiable DAG Optimization.}
\texttt{NOTEARS}~\cite{zheng2018dags} reformulated combinatorial acyclicity as the smooth equality constraint $h(W) = \mathrm{tr}(e^{W \circ W}) - d = 0$, motivating a broad family of gradient-based DAG learners including \texttt{DAG-GNN}~\cite{yu2019dag}, \texttt{NOTEARS-MLP}~\cite{zheng2020learning}, \texttt{GraN-DAG}~\cite{lachapelle2020gradient}, likelihood-based \texttt{GOLEM}~\cite{ng2020role}, log-determinant \texttt{DAGMA}~\cite{bello2022dagma}, and unconstrained gradient-flow parameterizations such as \texttt{NoCurl}~\cite{yu2021dags}. While continuous optimization enables parallel updates across edges, it restricts the objective to smooth surrogates, excluding exact discrete $\ell_0$-penalized scores such as BIC over arbitrary regression backends, and can become trapped in poor non-convex basins or struggle under unequal noise variances (Section~\ref{sec:exp_linear12}).

\paragraph{Reinforcement Learning and Generative Search for Causal Discovery.}
Score-based RL decouples structure search from objective differentiability, permitting exact \texttt{LR}, \texttt{QR}, or \texttt{GPR} regression scores. Prior RL and sequential generative approaches fall into three distinct classes:
\begin{enumerate}
    \item \emph{Soft-penalty one-shot graph generation:} \texttt{RL-BIC}~\cite{zhu2020causal} pioneered RL-based causal discovery using a single-agent Transformer encoder-decoder that generates a full $d \times d$ binary adjacency matrix per episode while incorporating \texttt{NOTEARS}'s trace exponential into the reward. Because a single global reward must supervise $O(d^2)$ coupled edge decisions and acyclicity is only softly penalized, \texttt{RL-BIC} expends substantial budget on cyclic graphs and depends on sensitive acyclicity-penalty schedules that scale poorly with $d$.
    \item \emph{Autoregressive ordering and sequential edge generation:} To eliminate cycles altogether, \texttt{CORL}~\cite{wang2021ordering} shifts search from graphs to topological permutations via an autoregressive encoder-decoder, followed by \texttt{GARL}~\cite{yang2023causal} (graph attention priors) and \texttt{RCL-OG}~\cite{yang2023reinforcement} (order-graph state compression from $O(d!)$ to $O(2^d)$). Although strictly acyclic, these ordering-based decoders generate permutations sequentially and evaluate dense complete super-DAGs containing all $\binom{d}{2}$ forward edges, leaving sparsity recovery entirely to post-hoc pruning. Relatedly, \texttt{DAG-GFN}~\cite{deleu2022bayesian} uses generative flow networks to construct DAGs sequentially by adding one acyclic edge per step, which avoids complete super-DAGs but requires up to $O(d^2)$ serial transitions per graph.
    \item \emph{Stateless continuous-space unconstrained policy gradient:} More recently, \texttt{ALIAS}~\cite{duong2025alias} introduced \texttt{Vec2DAG}, a surjective map from $\mathbb{R}^{d(d+1)/2}$ (concatenating $d$ node potentials and $\binom{d}{2}$ undirected edge potentials) onto $\mathbb{D}_d$ in $O(d^2)$ time, optimized with single-step PPO over an isotropic Gaussian policy. \texttt{ALIAS} achieves strong speed and accuracy on large equal-variance linear graphs under generous evaluation budgets. However, because its policy is stateless, blind to observational features and graph context, updated by a single global scalar reward, and devoid of experience replay, it exhibits lower matched-budget sample efficiency and degrades sharply when global equal-variance ordering cues vanish (e.g., under unequal-variance BIC scoring; Appendix~\ref{app:alias}).
\end{enumerate}

\paragraph{Amortized Inference and Causal Discovery Foundation Models.}
A parallel line of research amortizes causal discovery across datasets by pretraining neural architectures on large synthetic SCM distributions to predict edge probabilities in a single forward pass. Early work such as \texttt{AVICI}~\cite{lorch2022avici} demonstrated amortized variational inference over graphs, and recent foundation models, including \texttt{TabCausal}~\cite{li2026tabcausal}, \texttt{CDFM}~\cite{qiao2026cdfm}, and \texttt{DAG-FM}~\cite{chen2026dagfm}, scale transformer pretraining across diverse tabular mechanisms and graph sizes for sub-second zero-shot inference. These models offer rapid inference and strong nonlinear edge ranking, yet suffer from amortization gaps under domain shift, cannot optimize arbitrary user-specified scoring criteria at test time without retraining, and frequently emit cyclic predictions (Appendix~\ref{app:fm}), making per-dataset score-based \texttt{MARL-CD} complementary.

\paragraph{Cooperative Multi-Agent RL for Combinatorial Structure Search.}
The CTDE paradigm, exemplified by \texttt{MAPPO}~\cite{yu2022surprising} with generalized advantage estimation (\texttt{GAE}~\cite{schulman2016high}), provides a natural framework for decomposing high-dimensional combinatorial decision problems into parallel, parameter-shared agent policies. While variable-level multi-agent formulations have previously been explored for unconstrained tabular tasks such as automated feature selection (\texttt{MARLFS}~\cite{liu2019automating}), causal discovery introduces fundamentally tighter structural coupling across all $d$ variables through non-local directed acyclicity and mutual parent--child dependencies across all $d$ structural equations. \texttt{MARL-CD} addresses these requirements through vectorized reachability masking, Two-Phase Conflict-Resolved DAG Coordination, complete single-step edge reversals, counterfactual marginal credit assignment for coupled equal-variance BIC, and topological-order elite warm-starts.

\section{Method}
\label{sec:method}

We formulate score-based causal discovery as a cooperative multi-agent reinforcement learning (MARL) problem over the space of directed acyclic graphs (DAGs), termed \textbf{MARL-CD}. In contrast to single-agent reinforcement learning methods such as \texttt{RL-BIC}~\cite{zhu2020causal}, which decode an entire $d \times d$ adjacency matrix in a single shot and rely on soft acyclicity penalties to discourage cycles, \texttt{MARL-CD} assigns one parameter-shared agent to each variable node to iteratively refine its parent set directly on the DAG manifold. Graph-level coordination, node-decomposed scoring, and elite-guided policy optimization work jointly to address combinatorial scaling, credit assignment, and sample efficiency.

\subsection{Problem Formulation and Node-Level Markov Game}
\label{sec:method_formulation}

Let $\mathbf{X} \in \mathbb{R}^{m \times d}$ denote an observational dataset consisting of $m$ i.i.d.\ samples drawn from a structural causal model (SCM) over $d$ random variables $(X_1, \dots, X_d)$ whose causal relations are represented by an unknown DAG $\mathcal{G} = (V, E)$ with $|V| = d$. We represent $\mathcal{G}$ by its binary adjacency matrix $A \in \{0, 1\}^{d \times d}$ using the convention
\begin{equation}
    A_{ji} = 1 \iff (j \to i) \in E, \qquad A_{ii} = 0 \quad \forall i \in \{1,\dots,d\},
\end{equation}
so that the $i$-th column of $A$ specifies the parent set $\mathrm{pa}_A(i) = \{j \in V : A_{ji} = 1\}$ of node $i$. Let $\mathbb{D}_d \subset \{0,1\}^{d \times d}$ denote the set of all binary DAG adjacency matrices over $d$ nodes. Score-based causal discovery seeks a DAG minimizing a regularized goodness-of-fit score $S(A; \mathbf{X})$:
\begin{equation}
    \hat{A} = \arg\min_{A \in \mathbb{D}_d} S(A; \mathbf{X}).
    \label{eq:score_obj}
\end{equation}

We cast~\eqref{eq:score_obj} as a finite-horizon cooperative Markov game $\mathcal{M} = \langle \mathcal{I}, \mathcal{S}, \{\mathcal{A}_i\}_{i=1}^d, \mathcal{T}, \{r_i\}_{i=1}^d, \gamma, T \rangle$ with $d$ variable-level agents $\mathcal{I} = \{1, \dots, d\}$:
\begin{itemize}
    \item \textbf{State space $\mathcal{S}$:} At decision step $t \in \{0, \dots, T-1\}$, the global environment state $s_t = (A_t, \mathbf{X}, t)$ comprises the current graph $A_t$, the fixed observational dataset $\mathbf{X}$, and the normalized step progress $t/T$; from $s_t$, each agent $i$ receives a node-indexed observation $o_{i,t}$ encoding its local graph context, score features, and pairwise observational statistics (detailed in Section~\ref{sec:method_arch}).
    \item \textbf{Complete 1-step DAG action space $\mathcal{A}_i$:} Each agent $i \in \{1,\dots,d\}$ manages the incoming edges $\mathrm{pa}_{A_t}(i)$ of node $i$ by selecting a discrete target index $a_{i,t} \in \{1, \dots, d\}$, which induces one of four structural operators depending on the current graph $A_t$:
    \begin{equation}
        \mathrm{op}(i, a_{i,t}; A_t) =
        \begin{cases}
            \textsc{No-Op}, & \text{if } a_{i,t} = i, \\
            \textsc{Delete}(j \to i), & \text{if } j = a_{i,t} \neq i \text{ and } A_{t,ji} = 1, \\
            \textsc{Reverse}(i \to j \Rightarrow j \to i), & \text{if } j = a_{i,t} \neq i, \; A_{t,ji} = 0, \text{ and } A_{t,ij} = 1, \\
            \textsc{Add}(j \to i), & \text{if } j = a_{i,t} \neq i, \; A_{t,ji} = 0, \text{ and } A_{t,ij} = 0.
        \end{cases}
        \label{eq:action_ops}
    \end{equation}
    Here, \textsc{No-Op} denotes a no-operation action that leaves node $i$'s parent set unchanged. Including single-step edge reversal (\textsc{Reverse}) alongside \textsc{Add} and \textsc{Delete} makes the operator set complete for traversing Markov equivalence classes without passing through higher-cost intermediate states (e.g., deleting $i \to j$ before adding $j \to i$), while keeping each agent's action dimension linear in $d$.
    \item \textbf{Transition $\mathcal{T}$ and horizon $T$:} Given the joint action $\mathbf{a}_t = (a_{1,t}, \dots, a_{d,t})$, the environment executes a conflict-resolved multi-agent graph transition $A_{t+1} = \mathcal{T}(A_t, \mathbf{a}_t)$ described in Section~\ref{sec:method_dag_coord}, and terminates after $T$ steps.
\end{itemize}
Because all $d$ agents act simultaneously at every step, up to $d$ edge edits can be performed in parallel per transition, enabling fast traversal across dense and high-dimensional graphs with short rollout horizons $T$.

\subsection{Reachability Masking and Two-Phase DAG Coordination}
\label{sec:method_dag_coord}

Single-agent penalty methods enforce acyclicity through the continuous trace characterization $h(A) = \mathrm{tr}(e^{A}) - d = 0$~\cite{zheng2018dags}, which evaluates a matrix exponential per graph and introduces sensitive acyclicity-penalty weights $(\lambda_1, \lambda_2)$ whose ramp-up schedule can fail to keep pace with graph size $d$. In a simultaneous multi-agent game, however, enforcing acyclicity requires addressing \emph{both} single-agent feasibility and multi-agent joint conflicts: even if two agents individually propose acyclic additions (e.g., agent $j$ proposes $i \to j$ while agent $i$ proposes $j \to i$), executing both simultaneously creates a directed cycle.

To address both single-agent feasibility and joint multi-agent conflicts, \texttt{MARL-CD} pairs pre-sampling per-agent reachability masking (filtering individually cyclic actions before sampling) with Two-Phase Conflict-Resolved DAG Coordination (resolving joint conflicts among sampled actions), guaranteeing strict DAG-manifold invariance ($A_t \in \mathbb{D}_d$ for all $t$).

\paragraph{Vectorized Single-Agent Reachability Masking.}
Given $A_t \in \mathbb{D}_d$, we compute the transitive reachability matrix $R_t \in \{0,1\}^{d \times d}$, where $R_{t,uv} = 1$ if and only if there exists a directed path of length $\ge 1$ from $u$ to $v$ in $A_t$. Using repeated Boolean squaring on $M^{(0)} = A_t + I_d$,
\begin{equation}
    M^{(k)} = \mathbb{I}\!\left[M^{(k-1)} M^{(k-1)} > 0\right], \quad k = 1, \dots, \lceil \log_2 d \rceil, \qquad R_t = \mathrm{clip}\!\left(M^{(\lceil \log_2 d \rceil)} - I_d, 0, 1\right),
    \label{eq:reachability}
\end{equation}
$R_t$ is computed across a batch of parallel environments in $\lceil \log_2 d \rceil$ matrix multiplications. The single-agent valid action mask $\mathcal{M}_t \in \{0,1\}^{d \times d}$ marks action $j$ as individually acyclic for agent $i$ if and only if:
\begin{enumerate}
    \item $j = i$ (\textsc{No-Op}) or $A_{t,ji} = 1$ (\textsc{Delete}): unconditionally valid, since edge removal cannot introduce cycles.
    \item $A_{t,ji} = 0$ and $A_{t,ij} = 0$ (\textsc{Add} $j \to i$): valid iff $R_{t,ij} = 0$ (no directed path $i \to^* j$).
    \item $A_{t,ji} = 0$ and $A_{t,ij} = 1$ (\textsc{Reverse} $i \to j$ to $j \to i$): valid iff $(A_t R_t)_{ij} = 0$, which holds if and only if there is no alternative directed path of length $\ge 2$ from $i$ to $j$ (i.e., $i \to k \to^* j$).
\end{enumerate}
Invalid actions are masked to $-\infty$ prior to the softmax policy distribution so that every individually proposed action is locally acyclic.

\paragraph{Two-Phase Conflict-Resolved DAG Coordination.}
To resolve joint conflicts among simultaneous action proposals $\mathbf{a}_t$, the environment initializes two binary indicators per agent, an effective-participation flag $\mathrm{eff}_{i,t} = 0$ and a conflict flag $\text{conflict}_{i,t} = 0$ (used for reward assignment in Section~\ref{sec:method_scoring}), and applies transitions in two deterministic phases:
\begin{itemize}
    \item \textbf{Phase 1 (Parallel Deletions):} All \textsc{Delete} proposals $\{i : A_{t, a_{i,t}, i} = 1\}$ are applied simultaneously to $A_t$ (setting $\mathrm{eff}_{i,t} = 1$), yielding an intermediate DAG $A_t^{\mathrm{del}}$. Because edge deletions monotonically reduce reachability, $A_t^{\mathrm{del}}$ is guaranteed acyclic and widens the feasible region for subsequent edits.
    \item \textbf{Phase 2 (Confidence-Arbitrated Additions and Reversals):} All remaining \textsc{Add} and \textsc{Reverse} proposals are sorted in descending order of policy confidence priority:
    \begin{equation}
        p_{i,t} = \log \pi_{\theta_{\mathrm{old}}}(a_{i,t} \mid o_{i,t}) + \varepsilon_{i,t}, \qquad \varepsilon_{i,t} \sim \mathcal{N}\!\left(0, (10^{-4})^2\right),
        \label{eq:priority}
    \end{equation}
    where $\pi_{\theta_{\mathrm{old}}}(\cdot \mid o_{i,t})$ is the behavior policy conditioned on agent $i$'s observation $o_{i,t}$, and tiny Gaussian jitter ($\sigma = 10^{-4}$) breaks ties without disturbing policy preference. Because the behavior policy $\pi_{\theta_{\mathrm{old}}}$ is held fixed throughout each rollout and priority sorting is non-differentiated during PPO updates, each policy update optimizes the standard clipped surrogate over a fixed transition kernel. Starting from $\tilde{A} \leftarrow A_t^{\mathrm{del}}$, each proposal $j = a_{i,t}$ is tested sequentially:
    \begin{itemize}
        \item If $\tilde{A}_{ji} = 1$ already holds (e.g., created by an earlier Phase-2 action), the proposal is silently skipped ($\mathrm{eff}_{i,t} = 0$, $\text{conflict}_{i,t} = 0$, no conflict penalty).
        \item If $\tilde{A}_{ij} = 1$ (valid \textsc{Reverse} target), we tentatively remove $i \to j$ and accept $j \to i$ iff no directed path $i \to^* j$ exists in the modified graph (otherwise $i \to j$ is restored and $\text{conflict}_{i,t} = 1$). When accepted, \emph{both} agents are marked as effectively participating ($\mathrm{eff}_{i,t} = \mathrm{eff}_{j,t} = 1$).
        \item Otherwise ($\tilde{A}_{ij} = \tilde{A}_{ji} = 0$, covering both original \textsc{Add} proposals and \textsc{Reverse} proposals whose edge $i \to j$ was already deleted by agent $j$ in Phase~1), Phase~2 falls back to testing \textsc{Add}$(j \to i)$: it is accepted iff no directed path $i \to^* j$ exists in $\tilde{A}$ ($\mathrm{eff}_{i,t} = 1$), else rejected ($\text{conflict}_{i,t} = 1$).
    \end{itemize}
    Any agent whose proposal is rejected ($\text{conflict}_{i,t} = 1$) receives a mild conflict penalty $c_{\mathrm{conf}} = 0.02$ in its step reward to encourage coordinated non-conflicting proposals.
\end{itemize}

\begin{proposition}[Strict DAG-Manifold Invariance]
\label{prop:dag_invariance}
If $A_0 \in \mathbb{D}_d$, then every state $A_t$ ($t = 1, \dots, T$) produced by Two-Phase Conflict-Resolved DAG Coordination satisfies $A_t \in \mathbb{D}_d$ with exact acyclicity $h(A_t) = 0$.
\end{proposition}

\noindent\textbf{Proof.} We proceed by induction on the step index $t$, with the base case $A_0 \in \mathbb{D}_d$ given. Assume $A_t \in \mathbb{D}_d$. In Phase~1, deleting a subset of edges only removes directed paths, so the subgraph $A_t^{\mathrm{del}} \subseteq A_t$ contains no directed cycles and hence $A_t^{\mathrm{del}} \in \mathbb{D}_d$. In Phase~2, we apply inner induction over the sorted proposals, assuming $\tilde{A} \in \mathbb{D}_d$ before testing proposal $j = a_{i,t}$ ($j \neq i$, as \textsc{No-Op} leaves $\tilde{A}$ unchanged). Any skipped or rejected proposal leaves $\tilde{A}$ unchanged. When inserting a new directed edge $j \to i$ into an acyclic graph $\tilde{A}$, any resulting directed cycle must traverse $j \to i$ and therefore requires an existing directed path $i \to^* j$ in $\tilde{A}$. For an \textsc{Add}$(j \to i)$ proposal, Phase~2 accepts the edge only after verifying that no directed path $i \to^* j$ exists in $\tilde{A}$, so the updated graph remains acyclic. For a \textsc{Reverse}$(i \to j \Rightarrow j \to i)$ proposal, Phase~2 first removes $i \to j$ (producing an acyclic subgraph $\tilde{A}'$) and inserts $j \to i$ only if no directed path $i \to^* j$ exists in $\tilde{A}'$; otherwise it restores $i \to j$ to recover $\tilde{A} \in \mathbb{D}_d$. By induction over all Phase-2 proposals, $A_{t+1} \in \mathbb{D}_d$, and therefore $A_t \in \mathbb{D}_d$ for all $t = 1, \dots, T$. Finally, since $A_t$ is a binary adjacency matrix, acyclicity is equivalent to $h(A_t) = \mathrm{tr}(e^{A_t}) - d = 0$~\cite{zheng2018dags}. \hfill$\square$

As a direct consequence, \texttt{MARL-CD} allocates $100\%$ of its scoring evaluations to valid DAGs, avoids numerically unstable matrix-exponential cycle penalties, and eliminates penalty-schedule tuning. Computationally, computing exact transitive reachability~\eqref{eq:reachability} via $\lceil \log_2 d \rceil$ Boolean matrix multiplications costs $O(d^3 \log d)$ operations per step (amortized across up to $d$ concurrent edits), plus at most $d$ sequential path checks (up to $O(d(d + |E|))$) during Phase-2 arbitration. This coordination overhead remains modest for moderate dimensions ($d \le 30$), where regression scoring and policy evaluation dominate, while motivating $O(d^2)$ extensions for larger graphs (Section~\ref{sec:conclusion}). For ablation analysis (Section~\ref{sec:exp_ablation}), we also evaluate an unconstrained soft-penalty variant that disables masking and Phase~2 arbitration, penalizing each node $i$ by its node-level cycle load $h_i(A) = (e^A)_{ii} - 1$ (satisfying $\sum_{i=1}^d h_i(A) = h(A)$) under a scheduled pair of acyclicity-penalty weights $(\lambda_1, \lambda_2)$.

\subsection{Node-Decomposed BIC Scoring and Reward Shaping}
\label{sec:method_scoring}

\paragraph{Global and Node-Level BIC Scores.}
Given a candidate DAG $A \in \mathbb{D}_d$, let $\mathrm{RSS}_i(\mathrm{pa}_A(i))$ denote the regression residual sum of squares of variable $X_i$ on its parent set $\mathrm{pa}_A(i)$ under the chosen regression model (\texttt{LR}, \texttt{QR}, or \texttt{GPR}), with cached implementation and score-normalization details provided in Appendix~\ref{app:stats_details}. Let $S_U$ and $S_L$ denote the penalty-free empty-graph and full-parent log-residual bounds, and let $\kappa = S_0 / (S_U - S_L)$ rescale raw scores to a uniform range of width $S_0 = 5.0$ so that reward magnitudes and hyperparameters remain consistent across graph sizes, regression backends, and BIC variants. We support both standard BIC formulations together with a per-node score $s_i(A)$ for node-level credit assignment:
\begin{itemize}
    \item \textbf{Unequal-variance BIC (\texttt{BIC\_different\_var}, denoted \texttt{BIC}):} The global score decomposes strictly additively over nodes:
    \begin{equation}
        S(A) = \sum_{i=1}^d s_i(A), \qquad
        s_i(A) = \kappa \left[ \log\!\left(\frac{\mathrm{RSS}_i(\mathrm{pa}_A(i))}{m}\right) + |\mathrm{pa}_A(i)| \frac{\log m}{m} - s_{L,i} \right],
        \label{eq:bic_diff}
    \end{equation}
    where $s_{L,i}$ is node $i$'s full-parent baseline term (with $\sum_i s_{L,i} = S_L$).
    \item \textbf{Equal-variance BIC (\texttt{BIC}, denoted \texttt{BIC2}):} Under a shared noise variance $\sigma^2$ across all $d$ variables, pooling residuals inside a single logarithm yields the global score
    \begin{equation}
        S(A) = \kappa \left[ \log\!\left(\frac{1}{m}\sum_{i=1}^d \mathrm{RSS}_i(\mathrm{pa}_A(i))\right) + |E(A)| \frac{\log m}{m d} - S_L \right].
        \label{eq:bic_eq}
    \end{equation}
    Because the logarithm couples all $\mathrm{RSS}_i$, \texttt{BIC2} is not strictly additive. To give each agent $i$ informative local credit at zero extra regression cost, we measure how much node $i$'s current parent set improves the pooled score relative to leaving node $i$ with no parents (writing $\mathrm{RSS}_{\mathrm{sum}} = \sum_{k=1}^d \mathrm{RSS}_k(\mathrm{pa}_A(k))$):
    \begin{equation}
        s_i(A) = \kappa \left[
            \log\!\left(\frac{\mathrm{RSS}_{\mathrm{sum}}}{m}\right)
            - \log\!\left(\frac{\mathrm{RSS}_{\mathrm{sum}} - \mathrm{RSS}_i(\mathrm{pa}_A(i)) + \mathrm{RSS}_i(\emptyset)}{m}\right)
            + |\mathrm{pa}_A(i)| \frac{\log m}{m d}
        \right].
        \label{eq:bic_eq_local}
    \end{equation}
\end{itemize}

Because the search loop queries local parent-set regressions tens of thousands of times with exact $(\text{node}, \text{parent\_set})$ caching, \texttt{MARL-CD} favors deterministic, closed-form backends (\texttt{LR}, \texttt{QR}, and \texttt{GPR}) that provide low-variance rewards and reliable cache reuse. The framework itself is agnostic to the regression model: for larger sample sizes or general tabular nonlinearities, one can directly substitute spline-based generalized additive models, scalable kernel approximations (random Fourier features or Nystr\"om methods), or out-of-fold tree-based residual scores, whereas retraining iterative neural networks (e.g., MLPs) from scratch per query is typically impractical due to optimization latency and stochastic score variance unless amortized via shared masked networks or fixed random features.

\paragraph{Participation-Aware Reward Shaping.}
Because minimizing $S(A)$ is equivalent to maximizing $-S(A)$, a natural transition reward for moving from $A_t$ to $A_{t+1}$ is the score reduction $S(A_t) - S(A_{t+1})$. However, assigning purely global score reductions creates severe multi-agent credit-assignment noise when $d$ agents edit the graph simultaneously, whereas purely local reductions ignore cross-node coupling under \texttt{BIC2} and global acyclicity. Motivated by potential-based reward shaping~\cite{ng1999policy}, each agent $i$ receives a single participation-aware step reward combining local and global score improvements with conflict and discovery signals:
\begin{equation}
    r_{i,t} = \underbrace{(1 - \beta)\,\mathrm{eff}_{i,t}\big(s_i(A_t) - s_i(A_{t+1})\big)}_{\text{local improvement (if modified)}}
    + \underbrace{\beta\big(S(A_t) - S(A_{t+1})\big)}_{\text{global improvement}}
    - c_{\mathrm{conf}}\,\mathbb{I}[\text{conflict}_{i,t}]
    + b_{\mathrm{best}}\,\mathbb{I}[\text{new\_best}_t],
    \label{eq:reward}
\end{equation}
where $\beta \in [0, 1]$ (default $\beta = 0.35$) balances individual credit against shared global progress, $c_{\mathrm{conf}} = 0.02$ penalizes proposals rejected in Phase~2, and $b_{\mathrm{best}} = 0.25$ is a cooperative discovery bonus awarded to all agents whenever $A_{t+1}$ attains a new best score $S(A_{t+1}) < S_{\mathrm{best}}$.

Each term in~\eqref{eq:reward} serves a distinct role. Whenever agent $i$'s parent set is actually edited ($\mathrm{eff}_{i,t} = 1$), it receives the weighted combination of its own local score drop and the global score drop; whenever its parent set is unchanged ($\mathrm{eff}_{i,t} = 0$), the local term vanishes so that non-participating agents are insulated from counterfactual spillovers caused by other nodes' edits under coupled \texttt{BIC2}, while still sharing the global progress term. Under additive \texttt{BIC}, $\mathrm{eff}_{i,t} = 0$ automatically implies $s_i(A_{t+1}) = s_i(A_t)$, so the score-improvement terms in~\eqref{eq:reward} reduce to the undiscounted potential difference $\Phi_i(A_{t+1}) - \Phi_i(A_t)$ with potential $\Phi_i(A) = -(1-\beta)s_i(A) - \beta S(A)$; unlike discounted shaping $\gamma\Phi_i(A_{t+1}) - \Phi_i(A_t)$, undiscounted differences telescope directly over a finite trajectory to the net gain $\Phi_i(A_T) - \Phi_i(A_0)$.

\subsection{Shared-Graph CTDE Policy-Value Neural Architecture}
\label{sec:method_arch}

\texttt{MARL-CD} instantiates the CTDE paradigm through a shared-graph factorized architecture, sharing all actor and critic weights across the $d$ variable agents so that the learnable parameter count is $O(1)$ with respect to graph size $d$, while the graph state tensors (adjacency, reachability, and pairwise features) scale as $O(d^2)$.

\paragraph{Observational Static Priors.}
Before training begins, we compute two label-free descriptive tensors purely from the observational matrix $\mathbf{X}$:
\begin{enumerate}
    \item \textbf{Node statistics $\mathbf{u}^{\mathrm{node}} \in \mathbb{R}^{d \times 10}$:} standardized relative log-variance, clipped $\tanh$-scaled skewness and kurtosis, interquartile range, maximum and mean absolute Pearson correlations, maximum and mean absolute partial correlations (from the ridge-regularized precision matrix $\Theta = (\mathrm{Corr}(\mathbf{X}) + 10^{-5} I_d)^{-1}$), full-regression $R^2_i = 1 - 1/\Theta_{ii}$, and relative variance share.
    \item \textbf{Pairwise statistics $\mathbf{u}^{\mathrm{pair}} \in \mathbb{R}^{d \times d \times 4}$:} for each ordered pair $(i, j)$ evaluating candidate parent $j \to i$, the Pearson correlation $\rho_{ji}$, its magnitude $|\rho_{ji}|$, the partial correlation $\rho_{ji \cdot V \setminus \{i,j\}}$, and the directional log-variance asymmetry $\tanh\!\left(\frac{1}{2}(\log \mathrm{Var}(X_i) - \log \mathrm{Var}(X_j))\right)$, which carries directional information under additive noise models.
\end{enumerate}

\paragraph{Static Data Encoder and Bidirectional Dynamic GCN.}
Our static data encoder projects a randomly subsampled observational view $\tilde{\mathbf{X}}_u^\top \in \mathbb{R}^{d \times d_{\mathrm{view}}}$ ($d_{\mathrm{view}} \in \{64, 128\}$) and the node statistics $\mathbf{u}^{\mathrm{node}} \in \mathbb{R}^{d \times 10}$ separately to dimension $d_e = 48$, concatenates them along the feature dimension, fuses them back to $d_e$, and passes the resulting $d$ variable tokens through a 2-layer, 4-head Transformer encoder~\cite{vaswani2017attention} to produce static variable embeddings $\mathbf{E} \in \mathbb{R}^{d \times d_e}$. The view $\tilde{\mathbf{X}}_u$ is resampled once per outer update $u$ as stochastic data-view augmentation and held fixed across update $u$'s rollout and PPO epochs so that PPO importance ratios remain exact.

At each step $t$, we construct a 5-dimensional dynamic node descriptor $\mathbf{z}_{i,t} = \big[|\mathrm{pa}_{A_t}(i)|/(d-1),\; |\mathrm{ch}_{A_t}(i)|/(d-1),\; \mathrm{clip}(s_i(A_t), -10, 15),\; \log(1 + h_i(A_t)),\; \mathbb{I}[h_i(A_t) > 10^{-5}]\big]$ capturing normalized in-/out-degree, clipped local score, and node cycle load; the last two entries are identically zero under hard DAG coordination and active only in the soft-penalty ablation. We project the stacked node inputs $[\mathbf{E}_i \,\|\, \mathbf{z}_{i,t}] \in \mathbb{R}^{d_e + 5}$ via a LayerNorm--GELU linear layer to obtain initial node representations $H^{(0)} \in \mathbb{R}^{d \times d_h}$ ($d_h = 64$). We then apply a 2-layer residual \texttt{BidirectionalDynamicGCN} ($\ell = 1, 2$) aggregating both incoming (parent-to-child) and outgoing (child-to-parent) neighborhoods via row-normalized adjacency matrices $\bar{A}_{\mathrm{in}}$ (from $A_t^\top$) and $\bar{A}_{\mathrm{out}}$ (from $A_t$), with learnable weights $W_{\mathrm{self}}^{(\ell)}, W_{\mathrm{in}}^{(\ell)}, W_{\mathrm{out}}^{(\ell)} \in \mathbb{R}^{d_h \times d_h}$:
\begin{equation}
    H^{(\ell)} = \mathrm{LayerNorm}\!\left(H^{(\ell-1)} + \mathrm{GELU}\!\left(H^{(\ell-1)} W_{\mathrm{self}}^{(\ell)} + \bar{A}_{\mathrm{in}} H^{(\ell-1)} W_{\mathrm{in}}^{(\ell)} + \bar{A}_{\mathrm{out}} H^{(\ell-1)} W_{\mathrm{out}}^{(\ell)}\right)\right),
    \label{eq:bgcn}
\end{equation}
producing contextualized node representations $H_t = H^{(2)} \in \mathbb{R}^{d \times d_h}$ (with $i$-th row $h_{i,t} \in \mathbb{R}^{d_h}$) and a permutation-invariant global graph summary $g_t = \big[\mathrm{mean}(H_t) \,\|\, \mathrm{max}(H_t)\big] \in \mathbb{R}^{2 d_h}$.

\paragraph{Factorized Pairwise Shared Actor and Centralized Critic.}
For factorized per-node action selection conditioned on the shared graph state $(H_t, g_t, R_t)$, the parameter-shared actor scores every candidate action $j \in \{1,\dots,d\}$ for agent $i$ via a bilinear-MLP interaction over node queries $q_i = W_q h_{i,t} \in \mathbb{R}^{d_a}$, keys $k_j = W_k h_{j,t} \in \mathbb{R}^{d_a}$ ($d_a = 64$), the global context $g_t$, and an 8-dimensional edge descriptor $e_{ij,t} = [A_{t,ji},\; A_{t,ij},\; R_{t,ij}(1 - A_{t,ji}),\; \mathbb{I}[j=i],\; \mathbf{u}^{\mathrm{pair}}_{ij}]$ embedded through a 2-layer MLP $\psi_e$ (LayerNorm--GELU):
\begin{equation}
    \ell_{ij,t} = \psi_{\mathrm{head}}\!\left(q_i + k_j + q_i \odot k_j + W_g g_t + \psi_e(e_{ij,t})\right),
    \label{eq:actor_logits}
\end{equation}
where $\psi_{\mathrm{head}}$ is a 2-layer LayerNorm--GELU MLP mapping $\mathbb{R}^{d_a} \to \mathbb{R}^{d_a/2} \to \mathbb{R}$, followed by valid action masking ($\ell_{ij,t} \leftarrow -\infty$ whenever $\mathcal{M}_{t,ij} = 0$) and softmax to obtain $\pi_\theta(a_{i,t} = j \mid o_{i,t})$.

During training, the centralized critic evaluates per-agent state values $V_\phi(s_t, i)$ using a 2-layer MLP over the augmented global representation $[h_{i,t} \,\|\, g_t \,\|\, t/T \,\|\, \tilde{\lambda}_1 \,\|\, \tilde{\lambda}_2] \in \mathbb{R}^{3 d_h + 3}$, where $(\tilde{\lambda}_1, \tilde{\lambda}_2)$ are normalized acyclicity-penalty indicators that remain zero under hard DAG coordination and are active only in the soft-penalty ablation.

\subsection{Elite-Guided Warm-Start and GMM-Rectified MAPPO Training}
\label{sec:method_mappo}

To accelerate convergence and escape local optima without sacrificing exploration, \texttt{MARL-CD} augments on-policy Multi-Agent Proximal Policy Optimization (\texttt{MAPPO})~\cite{schulman2017proximal,yu2022surprising} with two complementary memory mechanisms: an elite DAG archive for perturbed and topological warm-starts, and a rectified experience buffer for advantage-weighted policy distillation.

\paragraph{Elite DAG Archive with Perturbed Warm-Starts.}
We maintain an \texttt{EliteDAGArchive} $\mathcal{E}$ storing the top-$K$ unique DAGs with the lowest global scores discovered so far. At the beginning of each rollout episode in update $u \in \{1,\dots,U\}$, each parallel environment initializes from the empty graph with probability $1 - \rho_u$, or warm-starts from the elite archive with linearly increasing probability $\rho_u = \rho_{\max} \cdot \frac{u - 1}{\max(U - 1, 1)}$. When warm-starting, an elite DAG $A^{(k)}$ is sampled via Boltzmann weights $P(k) \propto \exp\!\big(-(S(A^{(k)}) - S_{\min}) / \tau\big)$ with temperature $\tau > 0$ and subjected to $1$--$2$ random DAG-preserving edge perturbations (deletions, acyclic additions, or acyclic edge reversals) to encourage local neighborhood refinement around high-scoring basins.

\paragraph{Extending Elite Warm-Starts to Larger Graphs (\texttt{OrdElite}).}
On larger, higher-degree graphs ($d \ge 30$), single-edge reversals can become blocked whenever an alternative directed path exists between two misordered nodes, trapping purely edge-local search in suboptimal causal orderings. To overcome this barrier without introducing parametric or equal-variance assumptions, we augment the elite warm-start for larger graphs with a purely score-driven, model-agnostic topological macro-perturbation:
\begin{enumerate}
    \item \emph{Sparse Elite Mirroring:} Whenever the global best DAG $\hat{A}_{\mathrm{raw}}$ improves, its post-processed sparse counterpart $\tilde{A}_{\mathrm{best}}$ is evaluated under the same BIC scorer and registered into a companion sparse elite pool $\mathcal{E}_{\mathrm{sparse}}$ (and into $\mathcal{E}$ if its score improves).
    \item \emph{Local-BIC-Guided Topological Relocation:} During warm-start, with probability $p_{\mathrm{ord}}$, we sample an elite DAG $A^{(k)}$ via Boltzmann weights (preferring $\mathcal{E}_{\mathrm{sparse}}$ when non-empty) and draw a randomized Kahn topological ordering $\pi = (\pi_1, \dots, \pi_d)$ consistent with $A^{(k)}$. We then perform $1$--$2$ atomic node relocations to obtain $\pi'$: a pivot node $v$ is drawn from a mixture of local-BIC-biased sampling ($P(v) \propto \exp(\tilde{s}_v)$, targeting poorly explained nodes with high standardized local scores $\tilde{s}_v$) and uniform sampling, and relocated either within a local window around its current position or to a uniformly random position, with exact sampling probabilities listed in Appendix~\ref{app:stats_details}.
    \item \emph{Skeleton-Preserving Acyclic Re-orientation:} Every existing undirected edge in $A^{(k)}$ is re-oriented strictly along $\pi'$:
    \begin{equation}
        A'_{uv} = \mathbb{I}\!\left[\left(A^{(k)}_{uv} + A^{(k)}_{vu} > 0\right) \;\wedge\; \left(\mathrm{pos}_{\pi'}(u) < \mathrm{pos}_{\pi'}(v)\right)\right].
        \label{eq:ord_elite}
    \end{equation}
\end{enumerate}
Because $A'$ is a subgraph of the complete DAG induced by $\pi'$, $A' \in \mathbb{D}_d$ holds unconditionally. By flipping an entire conflicting neighborhood around a misordered node in a single macro-move while preserving the learned sparse skeleton,~\eqref{eq:ord_elite} combines the global ordering mobility of permutation-based RL with the fine-grained edge control of graph-space MARL at negligible runtime cost.

\paragraph{GMM-Rectified Experience Distillation.}
After each rollout across $N_{\mathrm{env}}$ parallel environments over $T$ steps, we compute per-agent Generalized Advantage Estimates (\texttt{GAE})~\cite{schulman2016high} $\hat{A}^{\mathrm{adv}}_{i,t}$, measuring how much each action improves upon the centralized critic's baseline $V_\phi(s_t, i)$ with truncation bootstrapping from $V_\phi(s_T, i)$~\cite{pardo2018time}, together with value targets $\hat{R}_{i,t} = \hat{A}^{\mathrm{adv}}_{i,t} + V_\phi(s_t, i)$, and standardize $\hat{A}^{\mathrm{adv}}_{i,t}$ across the rollout. Inspired by GMM-based experience rectification~\cite{liu2019automating}, valid-DAG transitions with positive advantage and reward ($\hat{A}^{\mathrm{adv}}_{i,t} > 0.1$, $r_{i,t} > 0$) are scored by $q_{i,t} = 0.7 \hat{A}^{\mathrm{adv}}_{i,t} + 0.3 r_{i,t}$, and the top $20\%$ are stored in a bounded \texttt{RectifiedExperienceBuffer}. A lightweight $3$-component diagonal Gaussian Mixture Model (GMM) is periodically fitted to low-dimensional transition descriptors so that off-policy distillation batches prioritize transitions with both high quality $q_n$ and high density under the learned high-reward modes; buffer retention, descriptor, and density-weighting details are given in Appendix~\ref{app:stats_details}.

\paragraph{Composite \texttt{MAPPO} Objective.}
At each update $u$, we perform $K_{\mathrm{ppo}}$ epochs of mini-batch updates minimizing the standard clipped \texttt{MAPPO} surrogate, centralized critic value loss, and linearly annealed entropy bonus:
\begin{align}
    \mathcal{L}_{\mathrm{MAPPO}}(\theta, \phi) &= -\mathbb{E}\!\left[\min\!\left(\rho_{i,t}(\theta)\hat{A}^{\mathrm{adv}}_{i,t},\; \mathrm{clip}(\rho_{i,t}(\theta), 1-\epsilon, 1+\epsilon)\hat{A}^{\mathrm{adv}}_{i,t}\right)\right] \nonumber \\
    &\quad + \frac{c_v}{2}\,\mathbb{E}\!\left[\left(V_\phi(s_t, i) - \hat{R}_{i,t}\right)^2\right] - c_{\mathrm{ent}}^{(u)}\,\mathbb{E}\!\left[\mathcal{H}\!\left(\pi_\theta(\cdot \mid o_{i,t})\right)\right],
    \label{eq:mappo_loss}
\end{align}
where $\rho_{i,t}(\theta) = \pi_\theta(a_{i,t} \mid o_{i,t}) / \pi_{\theta_{\mathrm{old}}}(a_{i,t} \mid o_{i,t})$ is the policy importance ratio, $\epsilon$ is the PPO clipping threshold, $c_v$ weights the value loss, and $c_{\mathrm{ent}}^{(u)}$ is a linearly annealed entropy coefficient encouraging early exploration. Once per PPO epoch, we also draw a rectified batch $\mathcal{B}_{\mathrm{rect}}$ from the buffer and apply an advantage-weighted maximum-likelihood distillation step evaluated on the current update view $\tilde{\mathbf{X}}_u$:
\begin{equation}
    \mathcal{L}_{\mathrm{rect}}(\theta) = -\alpha_{\mathrm{rect}} \, \frac{1}{|\mathcal{B}_{\mathrm{rect}}|} \sum_{n \in \mathcal{B}_{\mathrm{rect}}} \tilde{w}_n \log \pi_\theta\!\left(a_n \mid o_n\right), \qquad \tilde{w}_n = \frac{\max(\hat{A}^{\mathrm{adv}}_n, \delta)}{\frac{1}{|\mathcal{B}_{\mathrm{rect}}|}\sum_{n'} \max(\hat{A}^{\mathrm{adv}}_{n'}, \delta)},
    \label{eq:rect_loss}
\end{equation}
where $\alpha_{\mathrm{rect}} > 0$ scales the distillation loss and $\delta > 0$ is a small positive advantage floor, with optimizer and PPO hyperparameters summarized in Appendix~\ref{app:stats_details}.

\paragraph{Unified Post-Processing Pruning.}
Upon completing $U$ updates, \texttt{MARL-CD} returns the globally best DAG $\hat{A}_{\mathrm{raw}}$ encountered across all rollouts and applies the standard post-processing pruning protocol used across score-based RL causal discovery~\cite{zhu2020causal,wang2021ordering,duong2025alias}: for \texttt{LR} and \texttt{QR}, edges whose absolute regression coefficients fall below $0.3$ (across all linear and second-order interaction terms for \texttt{QR}) are pruned; for \texttt{GPR}, a backward significance pruning procedure fits a cubic B-spline generalized additive model (GAM, $4$ knots) per node and iteratively removes the least significant parent via a partial $F$-test until all remaining parents satisfy $p \le 0.001$. Algorithm~\ref{alg:marlcd} summarizes the complete training loop.

\begin{algorithm}[t]
\caption{MARL-CD: Multi-Agent Reinforcement Learning for Causal Discovery}
\label{alg:marlcd}
\begin{algorithmic}[1]
\REQUIRE Observational data $\mathbf{X} \in \mathbb{R}^{m \times d}$; score type (\texttt{BIC} or \texttt{BIC2}); regression backend (\texttt{LR}/\texttt{QR}/\texttt{GPR}); updates $U$, parallel environments $N_{\mathrm{env}}$, horizon $T$.
\STATE Compute observational static priors $(\mathbf{u}^{\mathrm{node}}, \mathbf{u}^{\mathrm{pair}})$, score bounds $(S_L, S_U)$, and initialize RSS cache.
\STATE Initialize shared actor-critic $(\theta, \phi)$, \texttt{EliteDAGArchive} $\mathcal{E} \leftarrow \emptyset$, and \texttt{RectifiedExperienceBuffer} $\mathcal{B} \leftarrow \emptyset$.
\FOR{update $u = 1, \dots, U$}
    \STATE Reset $N_{\mathrm{env}}$ environments: with probability $\rho_u = \rho_{\max}\frac{u-1}{\max(U-1,1)}$ (if $\mathcal{E} \neq \emptyset$), initialize from Boltzmann-sampled perturbed elite DAGs (using \texttt{OrdElite}~\eqref{eq:ord_elite} with probability $p_{\mathrm{ord}}$ when \texttt{OrdElite} is enabled); otherwise initialize from $A_0 = \mathbf{0}$.
    \FOR{step $t = 0, \dots, T-1$}
        \STATE Compute reachability $R_t$ via~\eqref{eq:reachability} and valid action masks $\mathcal{M}_t$.
        \STATE Sample joint actions $\mathbf{a}_t \sim \pi_\theta(\cdot \mid o_t, \mathcal{M}_t)$ and values $V_\phi(s_t, \cdot)$ in parallel across $N_{\mathrm{env}}$ environments.
        \STATE Execute Two-Phase Conflict-Resolved DAG Coordination (Phase~1: parallel \textsc{Delete}; Phase~2: confidence-sorted acyclic \textsc{Add}/\textsc{Reverse}) to obtain $A_{t+1} \in \mathbb{D}_d$.
        \STATE Evaluate node-decomposed BIC scores $s_i(A_{t+1})$ and global score $S(A_{t+1})$; update $\mathcal{E}$ and global best $\hat{A}_{\mathrm{raw}}$.
        \STATE Compute participation-aware potential-inspired rewards $r_{i,t}$ via~\eqref{eq:reward}.
    \ENDFOR
    \STATE Compute standardized GAE advantages $\hat{A}^{\mathrm{adv}}_{i,t}$ and returns $\hat{R}_{i,t}$; insert top-$20\%$ DAG transitions ($\hat{A}^{\mathrm{adv}}_{i,t} > 0.1, r_{i,t} > 0$) into $\mathcal{B}$ and refit 3-component diagonal GMM every $5$ updates.
    \FOR{PPO epoch $k = 1, \dots, K_{\mathrm{ppo}}$}
        \STATE Update $(\theta, \phi)$ on mini-batches by minimizing $\mathcal{L}_{\mathrm{MAPPO}}$~\eqref{eq:mappo_loss}.
        \IF{$|\mathcal{B}| \ge 128$}
            \STATE Sample GMM-weighted batch from $\mathcal{B}$ and update $\theta$ via $\mathcal{L}_{\mathrm{rect}}$~\eqref{eq:rect_loss}.
        \ENDIF
    \ENDFOR
\ENDFOR
\STATE Apply unified post-processing pruning (\texttt{LR}/\texttt{QR}: $|w| > 0.3$; \texttt{GPR}: GAM partial $F$-test $p \le 0.001$) to $\hat{A}_{\mathrm{raw}}$ to obtain $\hat{A}$.
\RETURN Estimated DAG $\hat{A}$.
\end{algorithmic}
\end{algorithm}

\section{Numerical Experiments}
\label{sec:experiments}

We evaluate \texttt{MARL-CD} against thirteen baselines spanning six causal discovery families:
(i)~constraint-based testing (\texttt{PC}~\cite{spirtes2000causation}),
(ii)~classical score-based greedy search (\texttt{GES}~\cite{chickering2002optimal}),
(iii)~non-Gaussian linear functional identification (\texttt{DirectLiNGAM}~\cite{shimizu2011directlingam}),
(iv)~continuous differentiable optimization (\texttt{NOTEARS}~\cite{zheng2018dags}, \texttt{GOLEM-EV}/\texttt{NV}~\cite{ng2020role} for equal and non-equal noise variances, \texttt{DAG-GNN}~\cite{yu2019dag}, \texttt{NOTEARS-MLP}~\cite{zheng2020learning}, and \texttt{GraN-DAG}~\cite{lachapelle2020gradient}),
(v)~reinforcement-learning causal discovery, covering single-agent graph-space search (\texttt{RL-BIC2}~\cite{zhu2020causal}, the stronger equal-variance \texttt{BIC2} variant), ordering-based search (\texttt{CORL-2}~\cite{wang2021ordering}, the recommended dense-reward variant), and stateless continuous-space policy gradient (\texttt{ALIAS}~\cite{duong2025alias}, Section~\ref{sec:exp_recent} and Appendix~\ref{app:alias}), and
(vi)~pretrained zero-shot causal discovery foundation models (\texttt{TabCausal}~\cite{li2026tabcausal} and \texttt{CDFM}~\cite{qiao2026cdfm}, Section~\ref{sec:exp_recent} and Appendix~\ref{app:fm}).
Experiments span the complete benchmark suite of~\cite{zhu2020causal} together with an ablation study, with every main benchmark evaluated over $50$ independent random seeds.

Consistent with the primary configurations advocated in~\cite{zhu2020causal} and~\cite{wang2021ordering}, the main text presents the pooled-variance \texttt{BIC2} variant of each RL method (\texttt{MARL-CD}, \texttt{CORL-2}, and \texttt{RL-BIC2}) alongside all applicable non-RL baselines. Complete three-way RL comparisons under the unequal-variance \texttt{BIC} criterion across all applicable benchmarks are provided in Appendix~\ref{app:bic_full}.

\subsection{Experimental Setup}
\label{sec:exp_setup}

\paragraph{Benchmarks and Data Generation.}
All synthetic datasets follow the data-generating mechanisms of~\cite{zhu2020causal}:
\begin{itemize}
    \item \textbf{12-Node Linear SEMs:} Erd\H{o}s--R\'enyi DAGs with $d = 12$ nodes, edge probability $p = 0.5$, and $m = 5{,}000$ samples across four settings: equal-variance Gaussian (\texttt{Eq-Gauss}), equal-variance non-Gaussian LiNGAM (\texttt{Eq-LiNGAM}), unequal-variance Gaussian (\texttt{Uneq-Gauss}), and unequal-variance LiNGAM (\texttt{Uneq-LiNGAM}), scored with \texttt{LR}. Edge weights are drawn uniformly from $[0.5, 2.0]$ (rounded to $0.1$) with random signs $\pm 1$; noise variances are fixed to $1.0$ (equal-variance) or drawn from $\mathrm{Unif}(0.5, 2.0)$ (unequal-variance); LiNGAM noises apply signed power transforms $\mathrm{sign}(z)|z|^q$ with $q \in [0.5, 0.8] \cup [1.2, 2.0]$ standardized to the target scale. Following~\cite{zhu2020causal,wang2021ordering}, linear and quadratic SEMs are evaluated without feature standardization so that variance-ordering identifiability is preserved.
    \item \textbf{30-Node Sparse Linear SEMs:} Moderate-dimensional sparse DAGs with $d = 30$, $p = 0.2$ ($\approx 87$ true edges on average), and $m = 5{,}000$ under equal-variance \texttt{Gaussian} and \texttt{LiNGAM} noise, scored with \texttt{LR}.
    \item \textbf{10-Node Nonlinear Quadratic SEM:} $d = 10$, $p = 0.5$, LiNGAM noise, $5{,}000$ generated samples ($3{,}000$ retained after outlier filtering as in~\cite{zhu2020causal}), scored with \texttt{QR}.
    \item \textbf{10-Node Dense Gaussian Process SEM:} Dense DAGs with $d = 10$, $|E| = 40$ edges, $m = 1{,}000$ samples generated via radial-basis Gaussian processes with additive Gaussian noise, scored with \texttt{GPR}.
    \item \textbf{Sachs Real Protein Signaling Network:} Flow-cytometry observational dataset~\cite{sachs2005causal} with $d = 11$ proteins, $m = 853$ observations, and $17$ consensus reference edges, scored with \texttt{GPR}.
    \item \textbf{Ablation Study:} Ten single-factor ablation and sensitivity variants of \texttt{MARL-CD} evaluated on 12-node \texttt{Uneq-Gauss} under the unequal-variance \texttt{BIC} objective (\texttt{LR}), isolating hard DAG coordination, single-step edge reversal, bidirectional graph message passing, memory mechanisms, and reward-weight $\beta$ sensitivity, complemented by a matched-budget isolation of \texttt{OrdElite} on 30-node graphs.
\end{itemize}

\paragraph{Implementation Protocol and Budgets.}
For every seed, all methods operate on identical observational matrices $\mathbf{X}$. Across the RL algorithms (\texttt{MARL-CD}, \texttt{CORL-2}, \texttt{RL-BIC2}, and \texttt{ALIAS}), we enforce identical normalized BIC score definitions, identical cached regression backends (\texttt{LR}, \texttt{QR}, and median-bandwidth radial-basis \texttt{GPR}), and identical post-processing pruning (\texttt{LR}/\texttt{QR}: $|w| > 0.3$; \texttt{GPR}: cubic B-spline GAM backward partial $F$-test at $p \le 0.001$, matching~\cite{zhu2020causal,wang2021ordering,duong2025alias}). Core architectural widths, reward-shaping weights, and optimization hyperparameters of \texttt{MARL-CD} are held fixed across all nine benchmarks; only the search budget $(U, N_{\mathrm{env}}, T)$, mini-batch sizing, and 30-node \texttt{OrdElite} relocation adapt to graph size and regression cost (Appendix~Table~\ref{tab:exp_budgets}). Classical and continuous baselines use official implementations from \texttt{gCastle}~\cite{zhang2021gcastle} and \texttt{causal-learn}~\cite{zheng2024causal}, while \texttt{TabCausal} and \texttt{CDFM} use their official pretrained checkpoints. Complete architectural details, baseline configurations, feature-standardization conventions, and hardware/runtime settings are documented in Appendix~\ref{app:stats_details}.

\paragraph{Evaluation Metrics and Significance Testing.}
We evaluate structural accuracy via Structural Hamming Distance ($\mathrm{SHD} \downarrow$, counting edge additions, deletions, and reversals needed to match the ground-truth DAG), False Discovery Rate ($\mathrm{FDR} \downarrow$), True Positive Rate ($\mathrm{TPR} \uparrow$), number of predicted non-zero edges ($\mathrm{NNZ}$), and exact-recovery rate ($\mathrm{SHD} = 0$), and measure computational efficiency via unique candidate evaluations (unique graphs for graph-space RL and unique orderings for \texttt{CORL-2}) and wall-clock runtime. For CPDAG-returning methods (\texttt{PC} and \texttt{GES}), we adopt the standard favorable CPDAG convention~\cite{zheng2018dags,zhu2020causal}, counting each undirected edge once and treating it favorably when matching the true skeleton. Because SHD distributions are skewed and zero-inflated across matched synthetic graphs, every pairwise comparison reports Win/Tie/Loss counts (W/T/L, where a Win indicates strictly lower SHD for \texttt{MARL-CD}) together with two-sided paired Wilcoxon signed-rank $p$-values; paired confidence intervals and statistical implementation details are provided in Appendix~\ref{app:stats_details}. On the single fixed Sachs dataset, 50-seed tests measure algorithmic consistency across random initializations rather than cross-dataset inference.

\subsection{12-Node Linear Structural Equation Models}
\label{sec:exp_linear12}

\begin{figure}[t]
\centering
\begin{subfigure}[b]{0.48\textwidth}
    \includegraphics[width=\textwidth]{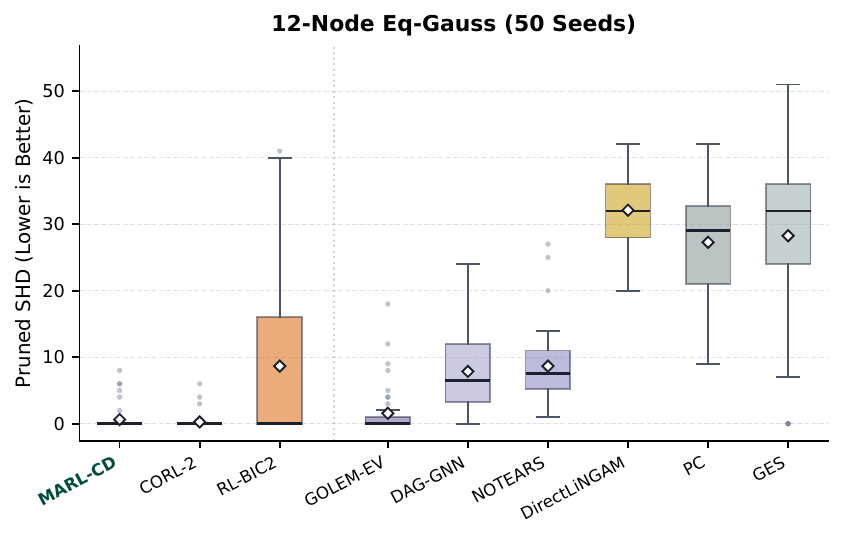}
    \caption{12-node \texttt{Eq-Gauss}}
\end{subfigure}
\hfill
\begin{subfigure}[b]{0.48\textwidth}
    \includegraphics[width=\textwidth]{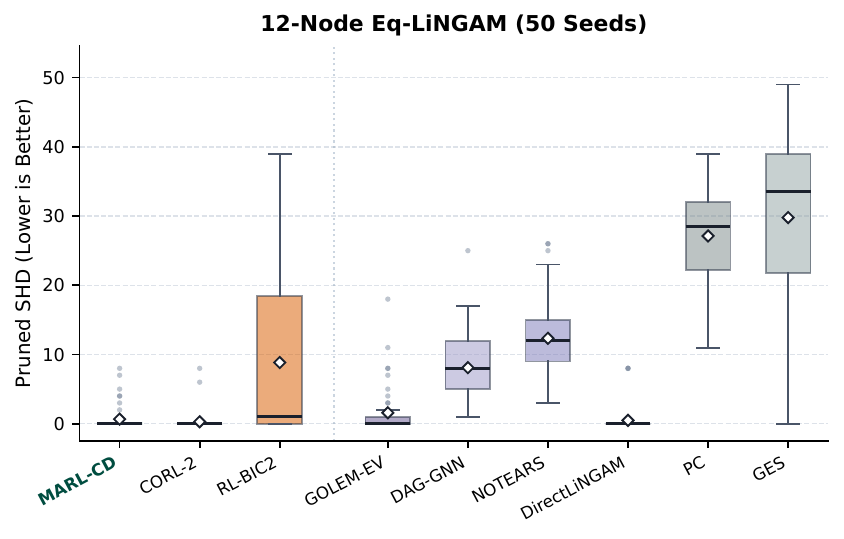}
    \caption{12-node \texttt{Eq-LiNGAM}}
\end{subfigure}
\vspace{0.5em}
\begin{subfigure}[b]{0.48\textwidth}
    \includegraphics[width=\textwidth]{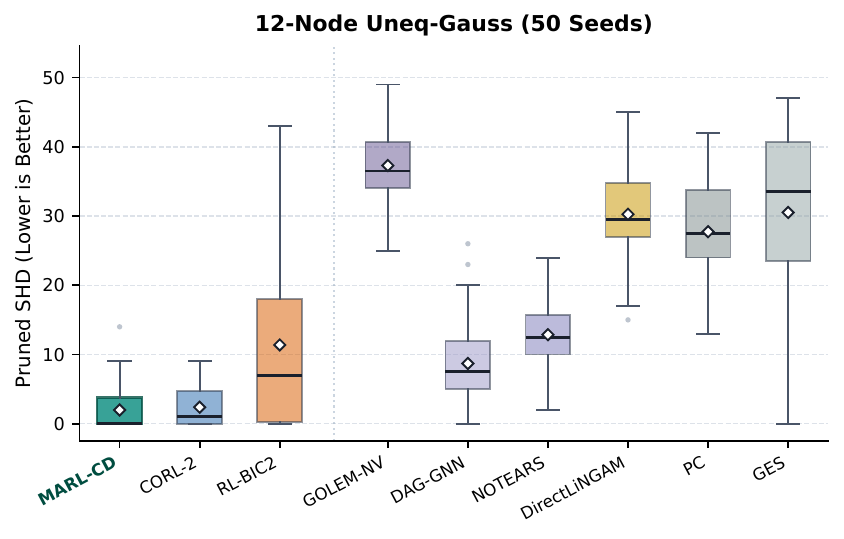}
    \caption{12-node \texttt{Uneq-Gauss}}
\end{subfigure}
\hfill
\begin{subfigure}[b]{0.48\textwidth}
    \includegraphics[width=\textwidth]{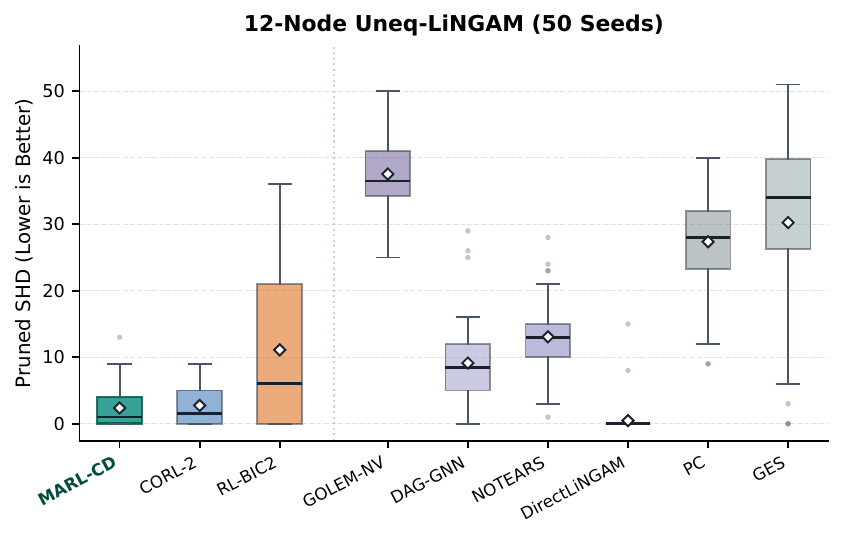}
    \caption{12-node \texttt{Uneq-LiNGAM}}
\end{subfigure}
\caption{SHD distributions across all four 12-node linear SEMs. White diamonds denote means, and vertical dotted lines separate RL from non-RL methods.}
\label{fig:exp1_12}
\end{figure}

Table~\ref{tab:exp1_12} summarizes the results across all four regimes, and Figure~\ref{fig:exp1_12} illustrates the corresponding SHD distributions, while unequal-variance \texttt{BIC} comparisons among the RL methods are reported in Appendix~Table~\ref{tab:app_bic_linear12}.

\begin{table}[t]
\centering
\caption{Results on 12-node linear SEMs. Best mean SHD per dataset is in \textbf{bold}; W/T/L and paired Wilcoxon $p$-values compare \texttt{MARL-CD} against each baseline on SHD.}
\label{tab:exp1_12}
\scriptsize
\setlength{\tabcolsep}{4pt}
\resizebox{\textwidth}{!}{%
\begin{tabular}{llccccccc}
\toprule
Dataset & Method & SHD ($\downarrow$) & FDR ($\downarrow$) & TPR ($\uparrow$) & Unique Evals & Time (s) & W/T/L (MARL vs.) & Wilcoxon $p$ \\
\midrule
\multirow{9}{*}{Eq-Gauss}
 & \textbf{MARL-CD} & 0.62 $\pm$ 1.82 & 0.013 $\pm$ 0.039 & 0.992 $\pm$ 0.022 & \textbf{34,675} & 145.7 & --- & --- \\
 & CORL-2 & \textbf{0.26 $\pm$ 1.08} & \textbf{0.005 $\pm$ 0.021} & \textbf{0.997 $\pm$ 0.014} & 75,150 & 207.8 & 2 / 43 / 5 & 0.173 \\
 & RL-BIC2 & 8.66 $\pm$ 12.58 & 0.150 $\pm$ 0.216 & 0.838 $\pm$ 0.265 & 284,913 & 346.8 & 20 / 29 / 1 & $6.87 \times 10^{-5}$ \\
\cmidrule(lr){2-9}
 & GOLEM-EV & 1.56 $\pm$ 3.44 & 0.022 $\pm$ 0.049 & 0.970 $\pm$ 0.059 & --- & 227.4 & 18 / 27 / 5 & 0.064 \\
 & DAG-GNN & 7.86 $\pm$ 5.53 & 0.152 $\pm$ 0.095 & 0.917 $\pm$ 0.061 & --- & 1,112.7 & 47 / 2 / 1 & $4.07 \times 10^{-9}$ \\
 & NOTEARS & 8.66 $\pm$ 5.46 & 0.095 $\pm$ 0.085 & 0.794 $\pm$ 0.102 & --- & 106.6 & 50 / 0 / 0 & $7.25 \times 10^{-10}$ \\
 & PC & 27.28 $\pm$ 7.72 & 0.495 $\pm$ 0.133 & 0.425 $\pm$ 0.129 & --- & 5.7 & 50 / 0 / 0 & $7.43 \times 10^{-10}$ \\
 & GES & 28.26 $\pm$ 12.37 & 0.534 $\pm$ 0.205 & 0.620 $\pm$ 0.178 & --- & 31.1 & 46 / 4 / 0 & $3.46 \times 10^{-9}$ \\
 & DirectLiNGAM & 32.10 $\pm$ 5.51 & 0.572 $\pm$ 0.132 & 0.388 $\pm$ 0.131 & --- & 1.8 & 50 / 0 / 0 & $7.41 \times 10^{-10}$ \\
\midrule
\multirow{9}{*}{Eq-LiNGAM}
 & \textbf{MARL-CD} & 0.66 $\pm$ 1.81 & 0.015 $\pm$ 0.041 & 0.992 $\pm$ 0.022 & \textbf{34,666} & 148.5 & --- & --- \\
 & CORL-2 & \textbf{0.28 $\pm$ 1.40} & \textbf{0.005 $\pm$ 0.025} & \textbf{0.997 $\pm$ 0.016} & 76,178 & 212.8 & 2 / 43 / 5 & 0.075 \\
 & RL-BIC2 & 8.84 $\pm$ 11.92 & 0.146 $\pm$ 0.190 & 0.832 $\pm$ 0.245 & 289,532 & 353.9 & 23 / 23 / 4 & $4.39 \times 10^{-5}$ \\
\cmidrule(lr){2-9}
 & DirectLiNGAM & 0.48 $\pm$ 1.92 & 0.009 $\pm$ 0.038 & 0.990 $\pm$ 0.041 & --- & 2.0 & 3 / 40 / 7 & 0.837 \\
 & GOLEM-EV & 1.58 $\pm$ 3.42 & 0.022 $\pm$ 0.049 & 0.969 $\pm$ 0.059 & --- & 220.3 & 16 / 29 / 5 & 0.065 \\
 & DAG-GNN & 8.10 $\pm$ 4.62 & 0.160 $\pm$ 0.071 & 0.916 $\pm$ 0.063 & --- & 1,109.4 & 48 / 1 / 1 & $1.33 \times 10^{-9}$ \\
 & NOTEARS & 12.34 $\pm$ 5.35 & 0.158 $\pm$ 0.093 & 0.731 $\pm$ 0.098 & --- & 41.4 & 50 / 0 / 0 & $7.38 \times 10^{-10}$ \\
 & PC & 27.12 $\pm$ 7.20 & 0.501 $\pm$ 0.130 & 0.412 $\pm$ 0.128 & --- & 4.0 & 50 / 0 / 0 & $7.48 \times 10^{-10}$ \\
 & GES & 29.78 $\pm$ 14.01 & 0.548 $\pm$ 0.224 & 0.596 $\pm$ 0.192 & --- & 28.6 & 46 / 4 / 0 & $3.49 \times 10^{-9}$ \\
\midrule
\multirow{9}{*}{Uneq-Gauss}
 & \textbf{MARL-CD} & \textbf{1.98 $\pm$ 3.08} & \textbf{0.043 $\pm$ 0.064} & \textbf{0.973 $\pm$ 0.039} & \textbf{34,640} & 144.5 & --- & --- \\
 & CORL-2 & 2.38 $\pm$ 2.81 & 0.056 $\pm$ 0.066 & \textbf{0.973 $\pm$ 0.031} & 75,891 & 213.5 & 9 / 34 / 7 & 0.325 \\
 & RL-BIC2 & 11.38 $\pm$ 11.48 & 0.207 $\pm$ 0.182 & 0.827 $\pm$ 0.215 & 292,266 & 344.6 & 28 / 17 / 5 & $4.33 \times 10^{-6}$ \\
\cmidrule(lr){2-9}
 & DAG-GNN & 8.70 $\pm$ 5.75 & 0.167 $\pm$ 0.094 & 0.912 $\pm$ 0.077 & --- & 1,106.1 & 45 / 2 / 3 & $2.57 \times 10^{-8}$ \\
 & NOTEARS & 12.86 $\pm$ 4.75 & 0.184 $\pm$ 0.085 & 0.744 $\pm$ 0.079 & --- & 42.9 & 48 / 2 / 0 & $1.57 \times 10^{-9}$ \\
 & PC & 27.74 $\pm$ 7.36 & 0.508 $\pm$ 0.133 & 0.406 $\pm$ 0.125 & --- & 3.7 & 50 / 0 / 0 & $7.39 \times 10^{-10}$ \\
 & DirectLiNGAM & 30.26 $\pm$ 6.56 & 0.540 $\pm$ 0.128 & 0.441 $\pm$ 0.136 & --- & 2.0 & 50 / 0 / 0 & $7.40 \times 10^{-10}$ \\
 & GES & 30.52 $\pm$ 12.96 & 0.573 $\pm$ 0.219 & 0.572 $\pm$ 0.200 & --- & 7.9 & 46 / 4 / 0 & $3.48 \times 10^{-9}$ \\
 & GOLEM-NV & 37.30 $\pm$ 5.03 & 0.769 $\pm$ 0.114 & 0.127 $\pm$ 0.069 & --- & 216.4 & 50 / 0 / 0 & $7.34 \times 10^{-10}$ \\
\midrule
\multirow{9}{*}{Uneq-LiNGAM}
 & \textbf{MARL-CD} & 2.36 $\pm$ 3.01 & 0.052 $\pm$ 0.064 & 0.968 $\pm$ 0.039 & \textbf{34,654} & 143.8 & --- & --- \\
 & CORL-2 & 2.74 $\pm$ 3.17 & 0.063 $\pm$ 0.072 & 0.969 $\pm$ 0.035 & 75,792 & 205.7 & 10 / 34 / 6 & 0.312 \\
 & RL-BIC2 & 11.10 $\pm$ 11.98 & 0.186 $\pm$ 0.190 & 0.796 $\pm$ 0.254 & 298,856 & 343.6 & 25 / 20 / 5 & $3.53 \times 10^{-5}$ \\
\cmidrule(lr){2-9}
 & DirectLiNGAM & \textbf{0.46 $\pm$ 2.38} & \textbf{0.007 $\pm$ 0.035} & \textbf{0.994 $\pm$ 0.033} & --- & 2.1 & 2 / 23 / 25 & $1.57 \times 10^{-4}$ \\
 & DAG-GNN & 9.12 $\pm$ 6.02 & 0.175 $\pm$ 0.094 & 0.903 $\pm$ 0.079 & --- & 1,103.9 & 45 / 2 / 3 & $7.21 \times 10^{-9}$ \\
 & NOTEARS & 13.06 $\pm$ 5.43 & 0.176 $\pm$ 0.088 & 0.737 $\pm$ 0.106 & --- & 44.8 & 49 / 0 / 1 & $8.13 \times 10^{-10}$ \\
 & PC & 27.36 $\pm$ 7.75 & 0.500 $\pm$ 0.145 & 0.421 $\pm$ 0.140 & --- & 3.9 & 50 / 0 / 0 & $7.40 \times 10^{-10}$ \\
 & GES & 30.24 $\pm$ 13.79 & 0.568 $\pm$ 0.229 & 0.568 $\pm$ 0.207 & --- & 7.1 & 46 / 2 / 2 & $2.29 \times 10^{-9}$ \\
 & GOLEM-NV & 37.54 $\pm$ 4.90 & 0.774 $\pm$ 0.119 & 0.124 $\pm$ 0.067 & --- & 214.7 & 50 / 0 / 0 & $7.22 \times 10^{-10}$ \\
\bottomrule
\end{tabular}}
\end{table}

Among the RL solvers, \texttt{MARL-CD} reduces mean SHD by $79\%$--$93\%$ over \texttt{RL-BIC2} across all four linear regimes ($p \le 6.87 \times 10^{-5}$) while requiring $8.2\times$--$8.6\times$ fewer unique evaluations and running $2.4\times$ faster. A 20-seed full-budget convergence check on \texttt{Eq-Gauss} in Appendix~\ref{app:rlbic_audit} confirms that this gap is not an artifact of iteration budgets: even at its full $20{,}000$-epoch budget ($723\text{k}$ evaluations), \texttt{RL-BIC2} reaches only $\mathrm{SHD} = 6.90 \pm 11.63$ versus $0.75 \pm 1.86$ for \texttt{MARL-CD} ($p = 2.08 \times 10^{-2}$), with \texttt{MARL-CD} using $20.8\times$ fewer evaluations and running $7.8\times$ faster. Relative to ordering-based \texttt{CORL-2}, \texttt{MARL-CD} ties on $43/50$ seeds with exact recovery ($\mathrm{SHD} = 0$) under equal-variance noise ($p \ge 0.075$) and achieves lower mean SHD and FDR under unequal-variance noise ($1.98$ vs.\ $2.38$ on \texttt{Uneq-Gauss}; $2.36$ vs.\ $2.74$ on \texttt{Uneq-LiNGAM}), while requiring $2.2\times$ fewer unique evaluations and running $1.4\times$--$1.5\times$ faster across all four settings.

Against continuous and classical baselines, \texttt{MARL-CD} consistently outperforms \texttt{DAG-GNN}, \texttt{NOTEARS}, \texttt{PC}, and \texttt{GES} by wide margins ($p \le 2.57 \times 10^{-8}$), and attains lower mean SHD and higher exact-recovery rates than \texttt{GOLEM-EV} on equal-variance graphs. More importantly, Table~\ref{tab:exp1_12} illustrates the fragility of specialized assumptions: \texttt{DirectLiNGAM} excels under non-Gaussian noise but fails under Gaussian noise, while zero-initialized \texttt{GOLEM-NV} degrades severely on dense unequal-variance graphs. Theoretically, \texttt{DirectLiNGAM}'s advantage on \texttt{Uneq-LiNGAM} arises because Gaussian-likelihood \texttt{BIC}/\texttt{BIC2} scores depend only on second-order residual variances and cannot exploit higher-order non-Gaussian asymmetries within a Markov equivalence class once unequal variances remove variance-ordering cues. Requiring no noise-distribution assumption, \texttt{MARL-CD} ranks first overall on \texttt{Uneq-Gauss} and first among all general methods on \texttt{Uneq-LiNGAM}.

\subsection{30-Node Moderate-Dimensional Sparse Linear Models}
\label{sec:exp_linear30}

\begin{figure}[t]
\centering
\begin{subfigure}[b]{0.48\textwidth}
    \includegraphics[width=\textwidth]{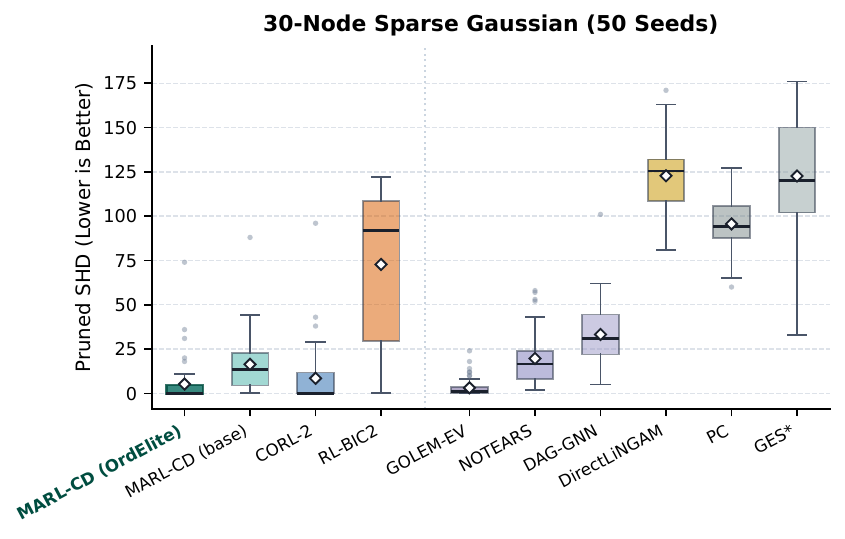}
    \caption{30-node Gaussian}
\end{subfigure}
\hfill
\begin{subfigure}[b]{0.48\textwidth}
    \includegraphics[width=\textwidth]{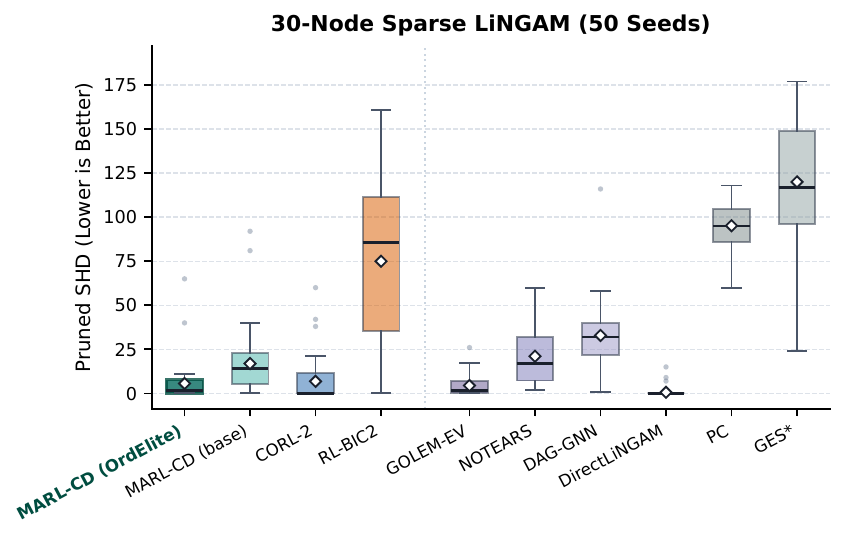}
    \caption{30-node LiNGAM}
\end{subfigure}
\caption{SHD distributions on 30-node sparse linear SEMs.}
\label{fig:exp1_30}
\end{figure}

Scaling to $d = 30$ nodes expands the binary graph space to $2^{870}$ candidates, with $p = 0.2$ yielding $\approx 87$ true edges per graph. Here, we report both the lightweight base configuration \texttt{MARL-CD (T30,U180)} ($87\text{k}$ unique evaluations) and the scaled configuration \texttt{MARL-CD (T60,U250+OrdElite)}, abbreviated \texttt{MARL-CD (OrdElite)} in tables, which runs $U = 250, T = 60$ with Topological-Order Relocation Elite Warm-Start~\eqref{eq:ord_elite} for $241\text{k}$ unique evaluations, still $25\%$ fewer than \texttt{CORL-2}'s $320\text{k}$ and $4.1\times$ fewer than \texttt{RL-BIC2}'s $987\text{k}$. Table~\ref{tab:exp1_30_main} summarizes the comparison across all methods, and Figure~\ref{fig:exp1_30} displays the corresponding SHD distributions.

\begin{table}[t]
\centering
\caption{Results on 30-node sparse linear SEMs. Best mean SHD per dataset is in \textbf{bold}; W/T/L and paired Wilcoxon $p$-values compare \texttt{MARL-CD (OrdElite)} against each baseline on SHD. $^*$\texttt{GES} is summarized over $49/50$ seeds because one dense instance timed out under both \texttt{causal-learn} and \texttt{gCastle}.}
\label{tab:exp1_30_main}
\scriptsize
\setlength{\tabcolsep}{4pt}
\resizebox{\textwidth}{!}{%
\begin{tabular}{llccccccc}
\toprule
Dataset & Method & SHD ($\downarrow$) & FDR ($\downarrow$) & TPR ($\uparrow$) & Unique Evals & Time (s) & W/T/L (OrdElite vs.) & Wilcoxon $p$ \\
\midrule
\multirow{10}{*}{\shortstack[l]{30-Node\\Gaussian}}
 & \textbf{MARL-CD (OrdElite)} & 5.26 $\pm$ 12.60 & 0.040 $\pm$ 0.083 & \textbf{0.985 $\pm$ 0.028} & 240,789 & 3,661.9 & --- & --- \\
 & MARL-CD (T30,U180) & 16.40 $\pm$ 15.76 & 0.131 $\pm$ 0.103 & 0.949 $\pm$ 0.046 & \textbf{87,047} & 1,011.9 & 39 / 8 / 3 & $2.79 \times 10^{-8}$ \\
 & CORL-2 (5k ep) & 8.50 $\pm$ 16.34 & 0.070 $\pm$ 0.109 & 0.978 $\pm$ 0.036 & 320,000 & 1,294.3 & 18 / 21 / 11 & 0.043 \\
 & RL-BIC2 (8k ep) & 72.76 $\pm$ 40.53 & 0.510 $\pm$ 0.271 & 0.496 $\pm$ 0.387 & 989,964 & 3,027.8 & 49 / 1 / 0 & $1.11 \times 10^{-9}$ \\
\cmidrule(lr){2-9}
 & GOLEM-EV & \textbf{3.14 $\pm$ 5.25} & \textbf{0.023 $\pm$ 0.038} & 0.981 $\pm$ 0.027 & --- & 315.6 & 16 / 19 / 15 & 0.746 \\
 & NOTEARS & 19.68 $\pm$ 15.06 & 0.098 $\pm$ 0.095 & 0.864 $\pm$ 0.075 & --- & 295.7 & 43 / 1 / 6 & $1.26 \times 10^{-6}$ \\
 & DAG-GNN & 33.24 $\pm$ 17.58 & 0.237 $\pm$ 0.098 & 0.914 $\pm$ 0.056 & --- & 2,786.5 & 49 / 0 / 1 & $1.60 \times 10^{-9}$ \\
 & PC & 95.62 $\pm$ 15.36 & 0.624 $\pm$ 0.072 & 0.320 $\pm$ 0.068 & --- & 32.1 & 50 / 0 / 0 & $7.52 \times 10^{-10}$ \\
 & GES$^*$ ($N=49$) & 122.63 $\pm$ 30.25 & 0.676 $\pm$ 0.104 & 0.512 $\pm$ 0.123 & --- & 734.6 & 49 / 0 / 0 & $1.11 \times 10^{-9}$ \\
 & DirectLiNGAM & 122.78 $\pm$ 19.04 & 0.695 $\pm$ 0.064 & 0.400 $\pm$ 0.089 & --- & 28.2 & 50 / 0 / 0 & $7.51 \times 10^{-10}$ \\
\midrule
\multirow{10}{*}{\shortstack[l]{30-Node\\LiNGAM}}
 & \textbf{MARL-CD (OrdElite)} & 5.60 $\pm$ 10.79 & 0.046 $\pm$ 0.074 & 0.983 $\pm$ 0.028 & 240,678 & 3,847.5 & --- & --- \\
 & MARL-CD (T30,U180) & 16.94 $\pm$ 18.24 & 0.133 $\pm$ 0.117 & 0.948 $\pm$ 0.054 & \textbf{87,046} & 1,038.0 & 37 / 9 / 4 & $1.75 \times 10^{-7}$ \\
 & CORL-2 (5k ep) & 6.82 $\pm$ 12.24 & 0.058 $\pm$ 0.094 & 0.983 $\pm$ 0.027 & 320,000 & 1,350.7 & 13 / 20 / 17 & 0.781 \\
 & RL-BIC2 (8k ep) & 74.98 $\pm$ 43.58 & 0.511 $\pm$ 0.278 & 0.527 $\pm$ 0.379 & 984,618 & 3,092.7 & 47 / 3 / 0 & $2.39 \times 10^{-9}$ \\
\cmidrule(lr){2-9}
 & DirectLiNGAM & \textbf{0.62 $\pm$ 2.62} & \textbf{0.005 $\pm$ 0.020} & \textbf{0.997 $\pm$ 0.012} & --- & 30.5 & 2 / 20 / 28 & $5.41 \times 10^{-5}$ \\
 & GOLEM-EV & 4.46 $\pm$ 6.14 & 0.032 $\pm$ 0.043 & 0.974 $\pm$ 0.035 & --- & 310.1 & 22 / 14 / 14 & 0.856 \\
 & NOTEARS & 21.08 $\pm$ 15.46 & 0.106 $\pm$ 0.099 & 0.856 $\pm$ 0.077 & --- & 370.4 & 43 / 1 / 6 & $3.15 \times 10^{-7}$ \\
 & DAG-GNN & 32.86 $\pm$ 17.55 & 0.235 $\pm$ 0.093 & 0.909 $\pm$ 0.088 & --- & 2,704.7 & 49 / 0 / 1 & $2.55 \times 10^{-9}$ \\
 & PC & 95.14 $\pm$ 13.23 & 0.624 $\pm$ 0.067 & 0.316 $\pm$ 0.064 & --- & 32.1 & 50 / 0 / 0 & $7.51 \times 10^{-10}$ \\
 & GES$^*$ ($N=49$) & 119.98 $\pm$ 31.81 & 0.668 $\pm$ 0.116 & 0.517 $\pm$ 0.128 & --- & 759.2 & 49 / 0 / 0 & $1.11 \times 10^{-9}$ \\
\bottomrule
\end{tabular}}
\end{table}

Scaling to $d = 30$ exposes both the cost of cyclic exploration and the value of topological mobility. Even at a compact $87\text{k}$ budget, \texttt{MARL-CD (T30,U180)} cuts SHD by $77\%$ over 8k-epoch \texttt{RL-BIC2} and outperforms \texttt{NOTEARS}, \texttt{DAG-GNN}, \texttt{PC}, and \texttt{GES}. Extending the rollout horizon and budget to $(T = 60, U = 250)$ with \texttt{OrdElite} reduces mean SHD by a further $67\%$--$68\%$ across both 30-node settings ($p \le 1.75 \times 10^{-7}$), raising exact recoveries on Gaussian graphs from $8/50$ to $31/50$. To separate budget scaling from \texttt{OrdElite} itself, a matched-budget ablation on 30-node Gaussian graphs in Appendix~Table~\ref{tab:exp1_30_ordelite} shows that scaling to \texttt{T60,U250} alone lowers SHD by $40.2\%$ ($p = 2.60 \times 10^{-6}$), statistically matching $320\text{k}$-eval \texttt{CORL-2} ($p = 0.160$), whereas enabling \texttt{OrdElite} at the \emph{exact same} $241\text{k}$ evaluation budget cuts remaining SHD by an additional $46.3\%$ ($p = 1.62 \times 10^{-4}$) and halves FDR.

Across Table~\ref{tab:exp1_30_main}, \texttt{MARL-CD (OrdElite)} achieves lower mean SHD and FDR than \texttt{CORL-2} on both 30-node Gaussian ($p = 0.0431$) and LiNGAM while using $25\%$ fewer unique evaluations, though its extended $(T = 60, U = 250)$ rollouts incur higher wall-clock runtime due to $O(d^3 \log d)$ reachability updates and GNN rollouts, a trade-off revisited in Section~\ref{sec:conclusion}. A 5-seed check at \texttt{RL-BIC2}'s full $40{,}000$-epoch budget~\cite{zhu2020causal} in Appendix~\ref{app:rlbic_audit} confirms that ramping its acyclicity penalty into the acyclic regime requires $\approx 5.0 \times 10^6$ unique evaluations and over $2.8$ hours per seed, yet \texttt{RL-BIC2} still trails \texttt{MARL-CD (OrdElite)} in mean SHD while using $\approx 20\times$ more evaluations and running $3.1\times$--$3.7\times$ slower. Against non-RL baselines, \texttt{MARL-CD (OrdElite)} shows no statistically significant difference from equal-variance linear-only \texttt{GOLEM-EV} ($p \ge 0.746$), and decisively outperforms \texttt{NOTEARS}, \texttt{DAG-GNN}, \texttt{RL-BIC2}, \texttt{PC}, and \texttt{GES} ($p \le 1.26 \times 10^{-6}$); as on 12 nodes, \texttt{DirectLiNGAM} excels only under non-Gaussian noise and fails on Gaussian graphs.

\subsection{Nonlinear Structural Equation Models}
\label{sec:exp_nonlinear}

\begin{figure}[t]
\centering
\begin{subfigure}[b]{0.48\textwidth}
    \includegraphics[width=\textwidth]{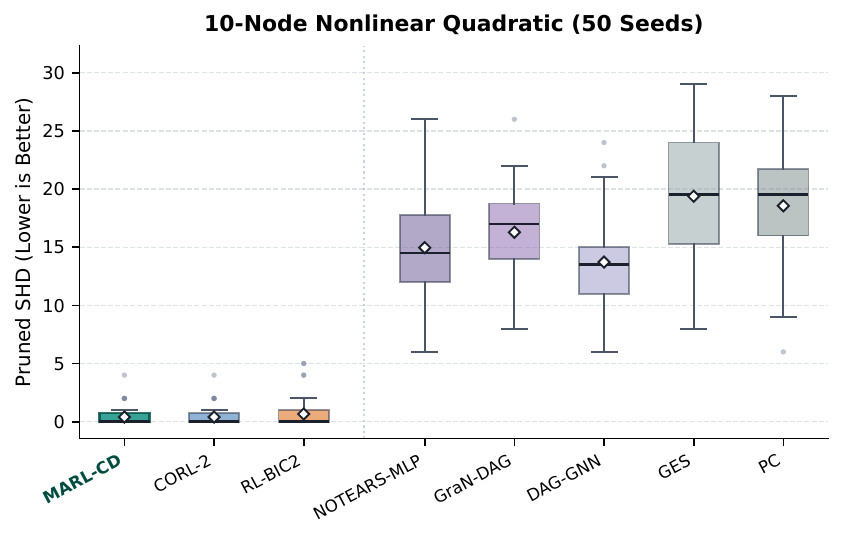}
    \caption{10-node quadratic}
\end{subfigure}
\hfill
\begin{subfigure}[b]{0.48\textwidth}
    \includegraphics[width=\textwidth]{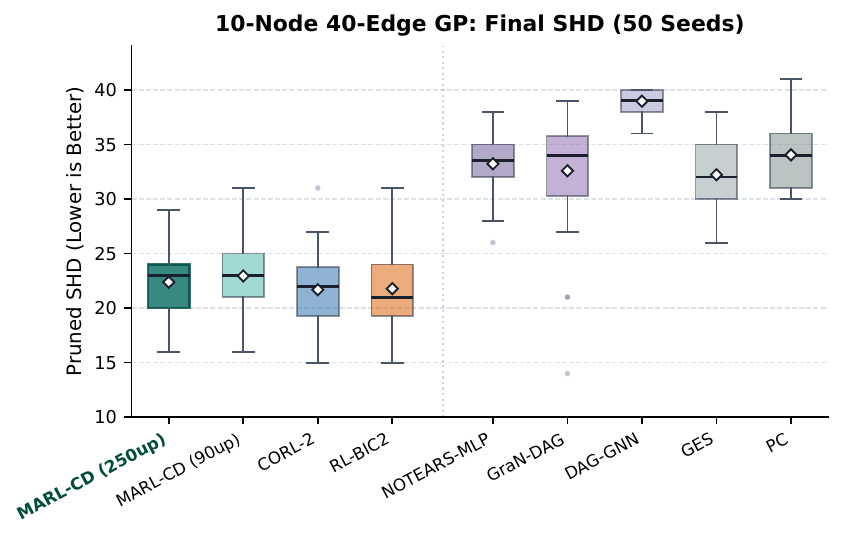}
    \caption{10-node 40-edge GP (GAM-pruned)}
\end{subfigure}
\caption{SHD distributions on nonlinear structural equation models.}
\label{fig:exp_nonlinear}
\end{figure}

\paragraph{10-Node Nonlinear Quadratic Model.}
Table~\ref{tab:exp2_quad} and Figure~\ref{fig:exp_nonlinear}(a) report the results. Both \texttt{MARL-CD} and \texttt{CORL-2} achieve identical near-exact causal recovery across all $50$ seeds and outperform \texttt{RL-BIC2}. Notably, \texttt{MARL-CD} reaches this accuracy using $34\%$ fewer unique evaluations and running $1.6\times$ faster than \texttt{CORL-2}, and using $86\%$ fewer evaluations while running $2.8\times$ faster than \texttt{RL-BIC2}. Against all five non-RL baselines (\texttt{DAG-GNN}, \texttt{NOTEARS-MLP}, \texttt{GraN-DAG}, \texttt{PC}, and \texttt{GES}), \texttt{MARL-CD} wins on every seed ($p \le 7.38 \times 10^{-10}$), underscoring the benefit of discrete score-based DAG search with flexible regression backends.

\begin{table}[t]
\centering
\caption{Results on the 10-node nonlinear quadratic SEM. Best mean SHD is in \textbf{bold}; W/T/L and paired Wilcoxon $p$-values compare \texttt{MARL-CD} against each baseline on SHD.}
\label{tab:exp2_quad}
\scriptsize
\setlength{\tabcolsep}{4pt}
\resizebox{\textwidth}{!}{%
\begin{tabular}{lcccccccc}
\toprule
Method & SHD ($\downarrow$) & FDR ($\downarrow$) & TPR ($\uparrow$) & NNZ & Unique Evals & Time (s) & W/T/L (MARL vs.) & Wilcoxon $p$ \\
\midrule
\textbf{MARL-CD} & \textbf{0.40 $\pm$ 0.81} & \textbf{0.017 $\pm$ 0.033} & \textbf{0.986 $\pm$ 0.026} & 20.3 & \textbf{30,648} & 115.0 & --- & --- \\
CORL-2 & \textbf{0.40 $\pm$ 0.81} & \textbf{0.017 $\pm$ 0.033} & \textbf{0.986 $\pm$ 0.026} & 20.3 & 46,532 & 184.5 & 0 / 50 / 0 & 1.000 \\
RL-BIC2 & 0.66 $\pm$ 1.29 & 0.023 $\pm$ 0.045 & 0.979 $\pm$ 0.037 & 20.3 & 222,963 & 326.6 & 4 / 46 / 0 & 0.068 \\
\midrule
DAG-GNN & 13.72 $\pm$ 3.83 & 0.192 $\pm$ 0.170 & 0.464 $\pm$ 0.127 & 12.8 & --- & 434.2 & 50 / 0 / 0 & $7.08 \times 10^{-10}$ \\
NOTEARS-MLP & 14.96 $\pm$ 4.38 & 0.481 $\pm$ 0.171 & 0.384 $\pm$ 0.145 & 14.9 & --- & 39.2 & 50 / 0 / 0 & $7.28 \times 10^{-10}$ \\
GraN-DAG & 16.28 $\pm$ 3.74 & 0.193 $\pm$ 0.171 & 0.208 $\pm$ 0.123 & 5.2 & --- & 620.5 & 50 / 0 / 0 & $7.09 \times 10^{-10}$ \\
PC & 18.56 $\pm$ 4.94 & 0.589 $\pm$ 0.152 & 0.392 $\pm$ 0.130 & 19.5 & --- & 1.1 & 50 / 0 / 0 & $7.34 \times 10^{-10}$ \\
GES & 19.38 $\pm$ 5.70 & 0.585 $\pm$ 0.135 & 0.488 $\pm$ 0.152 & 24.3 & --- & 0.7 & 50 / 0 / 0 & $7.38 \times 10^{-10}$ \\
\bottomrule
\end{tabular}}
\end{table}

\paragraph{10-Node Dense 40-Edge Gaussian Process Model.}
On this dense benchmark ($40$ out of $45$ possible directed edges), \texttt{RL-BIC2} is run at its default $20{,}000$-epoch budget~\cite{zhu2020causal} and \texttt{CORL-2} for $2{,}000$ episodes, while for \texttt{MARL-CD} we report both a lightweight $90$-update configuration and an enhanced $250$-update configuration. Because additive cubic B-spline GAM pruning substantially alters graph density on non-additive GP functions, we report \emph{both} pre-pruning RL optimization quality in Table~\ref{tab:exp3_gp_raw} and final post-pruning results against all five non-RL baselines in Table~\ref{tab:exp3_gp_pruned} and Figure~\ref{fig:exp_nonlinear}(b), with unequal-variance \texttt{BIC} RL results deferred to Appendix~Table~\ref{tab:app_bic_gpr_sachs}.

\begin{table}[t]
\centering
\caption{Pre-pruning RL results on the 10-node 40-edge GP benchmark.}
\label{tab:exp3_gp_raw}
\scriptsize
\setlength{\tabcolsep}{4pt}
\resizebox{\textwidth}{!}{%
\begin{tabular}{lccccccc}
\toprule
Method & SHD ($\downarrow$) & FDR ($\downarrow$) & TPR ($\uparrow$) & NNZ & Best BIC Score ($\downarrow$) & Unique Evals & Time (s) \\
\midrule
MARL-CD (90up) & 11.50 $\pm$ 2.53 & 0.181 $\pm$ 0.055 & 0.821 $\pm$ 0.058 & 40.1 & 4.0622 $\pm$ 0.0607 & \textbf{19,676} & \textbf{98.0} \\
MARL-CD (250up) & 11.96 $\pm$ 2.33 & \textbf{0.172 $\pm$ 0.053} & 0.807 $\pm$ 0.052 & 39.0 & \textbf{4.0614 $\pm$ 0.0606} & 112,798 & 408.0 \\
CORL-2 (2k ep) & \textbf{8.50 $\pm$ 2.06} & 0.189 $\pm$ 0.046 & \textbf{0.912 $\pm$ 0.052} & 45.0 & --- & 125,685 & 241.3 \\
RL-BIC2 (20k ep) & 9.52 $\pm$ 2.38 & \textbf{0.172 $\pm$ 0.047} & 0.881 $\pm$ 0.057 & 42.6 & 4.0631 $\pm$ 0.0603 & 1,139,263 & 1,173.2 \\
\bottomrule
\end{tabular}}
\end{table}

\begin{table}[t]
\centering
\caption{Post-pruning results on the 10-node 40-edge GP benchmark. Best mean SHD is in \textbf{bold}; W/T/L and paired Wilcoxon $p$-values compare \texttt{MARL-CD (250up)} against each baseline on SHD.}
\label{tab:exp3_gp_pruned}
\scriptsize
\setlength{\tabcolsep}{4pt}
\resizebox{\textwidth}{!}{%
\begin{tabular}{lcccccccc}
\toprule
Method & SHD ($\downarrow$) & FDR ($\downarrow$) & TPR ($\uparrow$) & NNZ & Unique Evals & Time (s) & W/T/L (250up vs.) & Wilcoxon $p$ \\
\midrule
MARL-CD (90up) & 22.94 $\pm$ 3.03 & 0.062 $\pm$ 0.063 & 0.442 $\pm$ 0.072 & 18.8 & \textbf{19,676} & 98.0 & --- & --- \\
\textbf{MARL-CD (250up)} & 22.38 $\pm$ 2.98 & 0.049 $\pm$ 0.053 & 0.451 $\pm$ 0.072 & 19.0 & 112,798 & 408.0 & --- & --- \\
CORL-2 (2k ep) & \textbf{21.68 $\pm$ 3.06} & 0.061 $\pm$ 0.065 & \textbf{0.471 $\pm$ 0.072} & 20.1 & 125,685 & 241.3 & 9 / 17 / 24 & 0.006 \\
RL-BIC2 (20k ep) & 21.78 $\pm$ 3.09 & 0.061 $\pm$ 0.069 & 0.469 $\pm$ 0.074 & 20.0 & 1,139,263 & 1,173.2 & 9 / 18 / 23 & 0.031 \\
\midrule
GES & 32.22 $\pm$ 3.20 & 0.460 $\pm$ 0.168 & 0.216 $\pm$ 0.070 & 16.2 & --- & 0.4 & 48 / 2 / 0 & $1.57 \times 10^{-9}$ \\
GraN-DAG & 32.58 $\pm$ 4.77 & \textbf{0.028 $\pm$ 0.080} & 0.187 $\pm$ 0.121 & 7.7 & --- & 500.8 & 47 / 0 / 3 & $5.22 \times 10^{-9}$ \\
NOTEARS-MLP & 33.22 $\pm$ 2.67 & 0.290 $\pm$ 0.165 & 0.177 $\pm$ 0.065 & 9.9 & --- & 22.1 & 50 / 0 / 0 & $7.28 \times 10^{-10}$ \\
PC & 34.04 $\pm$ 3.12 & 0.580 $\pm$ 0.156 & 0.174 $\pm$ 0.069 & 16.4 & --- & 0.4 & 50 / 0 / 0 & $7.16 \times 10^{-10}$ \\
DAG-GNN & 38.96 $\pm$ 1.12 & 0.401 $\pm$ 0.394 & 0.026 $\pm$ 0.028 & 1.8 & --- & 130.0 & 50 / 0 / 0 & $7.07 \times 10^{-10}$ \\
\bottomrule
\end{tabular}}
\end{table}

Tables~\ref{tab:exp3_gp_raw} and~\ref{tab:exp3_gp_pruned} show that score-based RL substantially outperforms all five non-RL baselines on dense 40-edge GP graphs: non-RL methods suffer severe edge under-recovery, whereas \texttt{MARL-CD (250up)} achieves markedly lower SHD ($p \le 5.22 \times 10^{-9}$). From an optimization standpoint, \texttt{MARL-CD (250up)} finds strictly better normalized \texttt{BIC2} scores than $20\text{k}$-epoch \texttt{RL-BIC2} on $46/50$ seeds ($p = 1.74 \times 10^{-7}$; even at $90$ updates it wins on $45/50$ seeds) while using $10.1\times$ fewer unique evaluations than \texttt{RL-BIC2} and fewer unique evaluations than \texttt{CORL-2}.

Although \texttt{MARL-CD (250up)} attains strictly better \texttt{BIC2} scores than \texttt{RL-BIC2}, it exhibits higher pre-pruning SHD than both \texttt{CORL-2} and \texttt{RL-BIC2} in Table~\ref{tab:exp3_gp_raw}. This contrast arises because the ground-truth 40-edge DAG is nearly complete ($40/45$ possible edges): \texttt{CORL-2}'s complete $45$-edge super-DAG and \texttt{RL-BIC2}'s near-complete outputs cover most true edges by sheer density, whereas \texttt{MARL-CD (250up)} optimizes the $\ell_0$-penalized \texttt{GPR-BIC2} objective directly and omits weak edges whose finite-sample residual reduction does not offset the BIC complexity penalty. Comparing these pre-pruning graphs with the post-pruning results in Table~\ref{tab:exp3_gp_pruned} also explains the $\approx 22$ final SHD floor shared by all three RL solvers. Subsequent additive cubic B-spline GAM pruning removes $20.0$ edges on average from \texttt{MARL-CD (250up)} ($14.2$ true) versus $24.9$ from \texttt{CORL-2} ($17.7$ true) and $22.6$ from \texttt{RL-BIC2} ($16.5$ true), leveling all three RL methods to comparable true-edge counts and final SHDs. Thus, the residual error reflects the combined effect of in-sample \texttt{GPR-BIC2} favoring slightly sparser graphs and conservative additive GAM pruning removing genuine non-additive interaction edges; under unequal-variance \texttt{BIC} in Appendix~Table~\ref{tab:app_bic_gpr_sachs}, \texttt{MARL-CD} achieves lower mean SHD and FDR than \texttt{CORL-2}.

\subsection{Real-World Benchmark: Sachs Protein Signaling Network}
\label{sec:exp_sachs}

\begin{figure}[t]
\centering
\begin{subfigure}[b]{0.48\textwidth}
    \includegraphics[width=\textwidth]{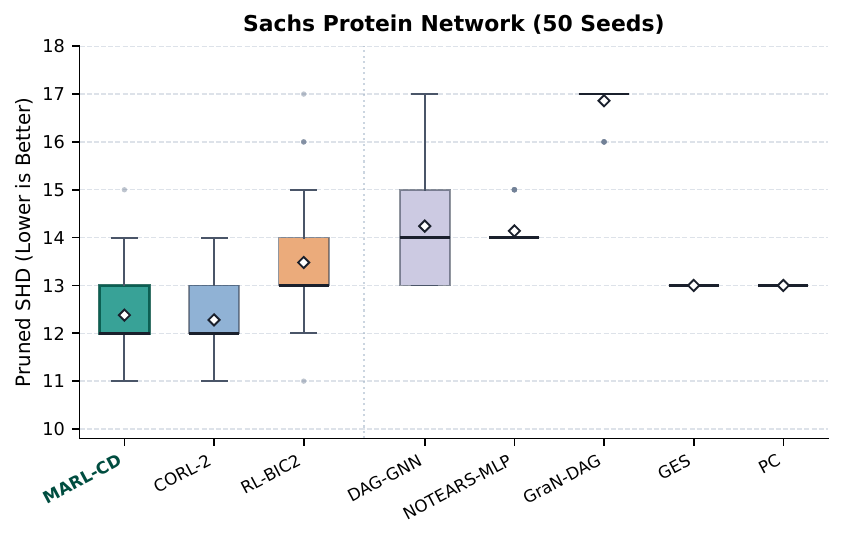}
    \caption{SHD distribution}
\end{subfigure}
\hfill
\begin{subfigure}[b]{0.48\textwidth}
    \includegraphics[width=\textwidth]{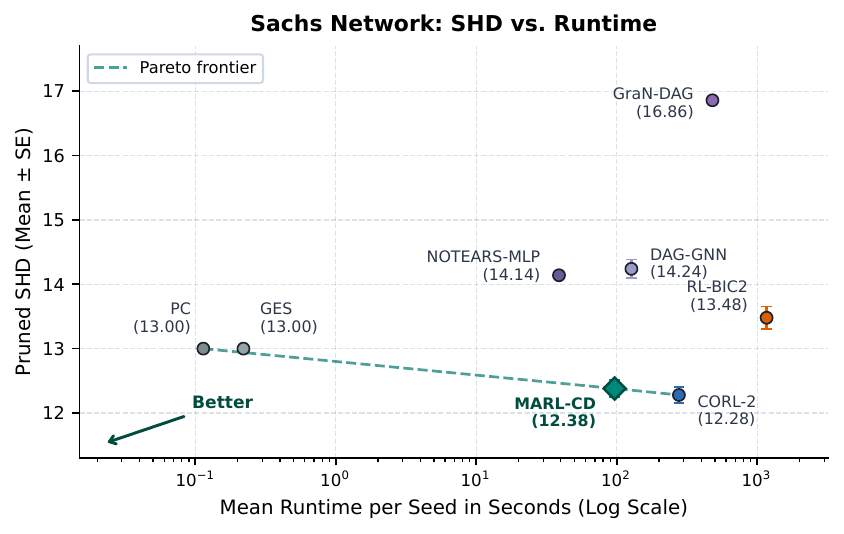}
    \caption{SHD vs.\ runtime trade-off (lower-left is better)}
\end{subfigure}
\caption{SHD distribution and SHD--runtime trade-off on the real-world Sachs signaling network.}
\label{fig:exp4_sachs}
\end{figure}

Table~\ref{tab:exp4_sachs} and Figure~\ref{fig:exp4_sachs} compare lightweight $90$-update \texttt{MARL-CD} against \texttt{CORL-2}, $20{,}000$-epoch \texttt{RL-BIC2}, and all five non-RL baselines, with unequal-variance \texttt{BIC} RL results reported in Appendix~Table~\ref{tab:app_bic_gpr_sachs}.

\begin{table}[t]
\centering
\caption{Results on the real-world Sachs protein signaling network. Correct edges reports mean $\pm$ std (max) out of $17$. Because all runs share one fixed dataset and \texttt{PC}/\texttt{GES} are deterministic, W/T/L and paired Wilcoxon $p$-values reflect consistency across $50$ random initializations rather than cross-dataset inference.}
\label{tab:exp4_sachs}
\scriptsize
\setlength{\tabcolsep}{4pt}
\resizebox{\textwidth}{!}{%
\begin{tabular}{lccccccccc}
\toprule
Method & SHD ($\downarrow$) & Correct ($\uparrow$) & NNZ & FDR ($\downarrow$) & TPR ($\uparrow$) & Unique Evals & Time (s) & W/T/L (MARL vs.) & Wilcoxon $p$ \\
\midrule
\textbf{MARL-CD} (90up) & 12.38 $\pm$ 0.95 & 6.24 $\pm$ 0.85 (\textbf{8}) & 9.3 & \textbf{0.326 $\pm$ 0.096} & 0.367 $\pm$ 0.050 & \textbf{17,494} & 96.6 & --- & --- \\
CORL-2 (2k ep) & \textbf{12.28 $\pm$ 0.90} & \textbf{6.60 $\pm$ 0.99} (\textbf{8}) & 9.9 & 0.333 $\pm$ 0.094 & \textbf{0.388 $\pm$ 0.058} & 125,772 & 277.1 & 18 / 15 / 17 & 0.589 \\
RL-BIC2 (20k ep) & 13.48 $\pm$ 1.25 & 4.78 $\pm$ 1.76 (7) & 7.7 & 0.390 $\pm$ 0.150 & 0.281 $\pm$ 0.104 & 777,513 & 1,166.6 & 31 / 12 / 7 & $3.95 \times 10^{-5}$ \\
\midrule
PC & 13.00 $\pm$ 0.00 & 5.00 $\pm$ 0.00 (5) & 8.0 & 0.375 $\pm$ 0.000 & 0.294 $\pm$ 0.000 & --- & 0.1 & 28 / 17 / 5 & $1.36 \times 10^{-4}$ \\
GES & 13.00 $\pm$ 0.00 & 5.00 $\pm$ 0.00 (5) & 8.0 & 0.375 $\pm$ 0.000 & 0.294 $\pm$ 0.000 & --- & 0.2 & 28 / 17 / 5 & $1.36 \times 10^{-4}$ \\
NOTEARS-MLP & 14.14 $\pm$ 0.35 & 3.94 $\pm$ 0.24 (4) & 7.1 & 0.443 $\pm$ 0.038 & 0.232 $\pm$ 0.014 & --- & 38.8 & 45 / 4 / 1 & $3.48 \times 10^{-9}$ \\
DAG-GNN & 14.24 $\pm$ 1.02 & 2.98 $\pm$ 0.91 (4) & 5.0 & 0.407 $\pm$ 0.174 & 0.175 $\pm$ 0.054 & --- & 127.2 & 43 / 5 / 2 & $3.02 \times 10^{-8}$ \\
GraN-DAG & 16.86 $\pm$ 0.35 & 0.14 $\pm$ 0.35 (1) & 1.0 & 0.860 $\pm$ 0.351 & 0.008 $\pm$ 0.021 & --- & 480.1 & 50 / 0 / 0 & $4.78 \times 10^{-10}$ \\
\bottomrule
\end{tabular}}
\end{table}

On real biological data, \texttt{MARL-CD} significantly outperforms six of the seven baselines, including \texttt{PC}, \texttt{GES}, $20\text{k}$-epoch \texttt{RL-BIC2}, \texttt{NOTEARS-MLP}, \texttt{DAG-GNN}, and \texttt{GraN-DAG} ($p \le 1.36 \times 10^{-4}$). In particular, compared with $20\text{k}$-epoch \texttt{RL-BIC2}, \texttt{MARL-CD} recovers $30.5\%$ more correctly directed edges while running $12.1\times$ faster with $44.4\times$ fewer unique evaluations. Relative to \texttt{CORL-2}, \texttt{MARL-CD} achieves statistical parity in SHD ($p = 0.589$) while requiring $7.2\times$ fewer unique evaluations and running $2.9\times$ faster.

\subsection{Comparison with Recent Unconstrained RL and Foundation Models}
\label{sec:exp_recent}

To situate \texttt{MARL-CD} against the most recent paradigms beyond the classic score-based suite in Tables~\ref{tab:exp1_12}--\ref{tab:exp4_sachs}, we conduct dedicated cross-paradigm comparisons against stateless continuous-space RL (\texttt{ALIAS}~\cite{duong2025alias}) and two zero-shot causal discovery foundation models (\texttt{TabCausal}~\cite{li2026tabcausal} and \texttt{CDFM}~\cite{qiao2026cdfm}). Because these paradigms differ fundamentally in evaluation protocol, with foundation models performing zero-shot inference that can output cycles and \texttt{ALIAS} requiring matched-budget comparison under both its official deterministic output \texttt{[det]} and symmetric best-seen tracking \texttt{[best]}, we present a dedicated summary across representative regimes in Table~\ref{tab:exp_recent_summary}. Complete results, including $320\text{k}$ budgets, \texttt{+Prune} controls, F1/AUROC, runtimes, and Wilcoxon tests, are provided in Appendices~\ref{app:fm} and~\ref{app:alias}.

\begin{table}[t]
\centering
\caption{Summary SHD ($\downarrow$) comparison against \texttt{ALIAS} and zero-shot foundation models across representative benchmarks. For \texttt{MARL-CD} and \texttt{ALIAS}, the first column lists the dataset setting and scoring objective: all rows use \texttt{BIC2} except \texttt{12-Node Uneq-Gauss (BIC)}, which uses unequal-variance \texttt{BIC}, whereas \texttt{TabCausal} and \texttt{CDFM} are score-agnostic. \texttt{Matched} aligns \texttt{ALIAS}'s rollout evaluations to \texttt{MARL-CD}'s unique-evaluation budget, reporting both its official deterministic output \texttt{[det]} and best-seen sampled DAG \texttt{[best]}. Parentheses under \texttt{TabCausal} and \texttt{CDFM} report strict DAG validity rates. Best mean SHD per row is in \textbf{bold}.}
\label{tab:exp_recent_summary}
\scriptsize
\setlength{\tabcolsep}{4pt}
\resizebox{\textwidth}{!}{%
\begin{tabular}{lccccc}
\toprule
Benchmark & MARL-CD & ALIAS (Matched) [det] & ALIAS (Matched) [best] & TabCausal (Valid\%) & CDFM (Valid\%) \\
\midrule
12-Node Eq-Gauss (\texttt{BIC2}) & 0.62 $\pm$ 1.82 & 1.84 $\pm$ 3.15 & \textbf{0.24 $\pm$ 1.19} & 24.70 $\pm$ 8.79 (58\%) & 37.60 $\pm$ 9.12 (2\%) \\
12-Node Uneq-Gauss (\texttt{BIC}) & \textbf{15.08 $\pm$ 13.97} & 27.62 $\pm$ 7.66 & 26.04 $\pm$ 8.09 & 24.84 $\pm$ 7.72 (56\%) & 38.10 $\pm$ 9.04 (0\%) \\
10-Node Quadratic & \textbf{0.40 $\pm$ 0.81} & 1.68 $\pm$ 2.01 & 0.72 $\pm$ 1.14 & 8.18 $\pm$ 4.19 (54\%) & 15.30 $\pm$ 5.01 (8\%) \\
10-Node 40-Edge GP & 22.38 $\pm$ 2.98 & --- & --- & 17.18 $\pm$ 5.69 (84\%) & \textbf{11.74 $\pm$ 4.15} (8\%) \\
Sachs (11-Node) & \textbf{12.38 $\pm$ 0.95} & 13.14 $\pm$ 0.67 & 12.44 $\pm$ 0.88 & 14.00 (100\%) & 17.00 (0\%) \\
30-Node Gaussian & 5.26 $\pm$ 12.60 & 0.68 $\pm$ 1.39 & \textbf{0.32 $\pm$ 0.77} & 49.00 $\pm$ 15.53 (42\%) & 120.32 $\pm$ 29.88 (0\%) \\
\bottomrule
\end{tabular}}
\end{table}

Against \texttt{ALIAS}, Table~\ref{tab:exp_recent_summary} and Appendix~\ref{app:alias} reveal a clear mechanistic complementarity. Under matched evaluation budgets, \texttt{MARL-CD} outperforms official \texttt{ALIAS (Matched) [det]} across all six $10$--$12$ node and real-world tasks ($4/6$ significant, $p \le 0.001$) and retains lower mean SHD than symmetric \texttt{ALIAS (Matched) [best]} on $5/6$ tasks. The advantage is most pronounced under unequal-variance \texttt{BIC} ($p \le 7.15 \times 10^{-5}$), where equal-variance ordering cues vanish, and on nonlinear quadratic SEMs ($p \le 0.036$), confirming the value of data conditioning and node-level credit assignment. Conversely, \texttt{ALIAS}'s stateless $O(d^2)$ policy avoids GNN and reachability overhead, running markedly faster on \texttt{LR}/\texttt{QR} tasks and attaining lower SHD on 30-node equal-variance Gaussian graphs ($p \le 0.006$), though it outputs much denser pre-pruning super-DAGs ($\mathrm{SHD} = 134.5$ vs.\ $33.3$) and overfits misspecified \texttt{BIC2} under \texttt{[best]} at $320\text{k}$ evaluations.

Against zero-shot foundation models, \texttt{MARL-CD} achieves $7.5$- to $60$-fold lower SHD and substantially higher F1 than both \texttt{TabCausal} and \texttt{CDFM} on $8/9$ benchmarks ($p \le 8.00 \times 10^{-10}$ on synthetic datasets), even after applying the exact same regression/GAM pruning to their outputs (Appendix~\ref{app:fm}), while guaranteeing $100\%$ strict DAG validity in contrast to frequent cyclic predictions from \texttt{TabCausal} ($42\%$--$84\%$ acyclic) and \texttt{CDFM} ($0\%$--$8\%$). Conversely, foundation models deliver sub-second to few-second inference and excel on the dense non-additive GP benchmark prior to pruning. Crucially, applying the identical additive GAM pruning ($p \le 0.001$) degrades both foundation models below \texttt{MARL-CD} ($24.60$ and $23.76$ vs.\ $22.38$, $p \le 0.004$), directly confirming that conservative additive GAM pruning, rather than RL search, drives the $\mathrm{SHD} \approx 22$ floor in Section~\ref{sec:exp_nonlinear}.

\subsection{Ablation Study and Sensitivity Analysis}
\label{sec:exp_ablation}

To isolate the contribution of each algorithmic, architectural, memory, and reward-shaping component in \texttt{MARL-CD}, we conduct a single-factor ablation study on 12-node unequal-variance linear-Gaussian SEMs under the unequal-variance \texttt{BIC} objective, selected over \texttt{BIC2} to avoid ceiling effects since \texttt{BIC2} already achieves $\mathrm{SHD} = 1.98$. A complementary matched-budget isolation of 30-node \texttt{OrdElite} is provided in Appendix~\ref{app:ordelite}. Each variant modifies a single factor of \textbf{Full MARL-CD} ($\beta = 0.35$):
\begin{itemize}
    \item \textbf{Core structural and credit mechanisms:} \texttt{Soft Penalty (w/o Hard Coord.)} disables valid action masking and Two-Phase DAG Coordination, replacing them with node-level matrix-exponential penalties $h_i(A) = (e^A)_{ii} - 1$ under a scheduled pair of acyclicity-penalty weights (reaching $94\%$ DAG validity by update $120$) while preserving the complete 1-step \textsc{Add}/\textsc{Delete}/\textsc{Reverse} action semantics; \texttt{w/o Local Reward ($\beta = 1.0$)} uses purely global potential rewards while retaining clipped $s_i(A_t)$ in node features $\mathbf{z}_{i,t}$ to isolate credit assignment from representation; \texttt{w/o 1-Step Reversal} removes \textsc{Reverse} from~\eqref{eq:action_ops}; and \texttt{w/o Elite \& GMM} disables the entire memory subsystem together (both elite warm-starts, $\rho_{\max} = 0$, and rectified distillation, $\alpha_{\mathrm{rect}} = 0$).
    \item \textbf{Architecture, individual memory decomposition, and $\beta$-sensitivity:} \texttt{Residual MLP (w/o BiGCN)} replaces bidirectional graph message passing in~\eqref{eq:bgcn} with a two-layer node-wise residual MLP matched to the exact same parameter budget ($140{,}722$ trainable parameters); to isolate each memory component individually, \texttt{w/o GMM Density} retains top-$20\%$ rectified replay and distillation ($\alpha_{\mathrm{rect}} = 0.15$) without GMM mode-density weighting, \texttt{w/o Rectified Distill.\ ($\alpha_{\mathrm{rect}} = 0$)} removes the distillation loss, and \texttt{w/o Elite only} sets $\rho_{\max} = 0$; finally, $\beta \in \{0.0, 0.35, 0.70, 1.0\}$ sweeps the local--global reward balance in~\eqref{eq:reward}.
\end{itemize}

\begin{table}[t]
\centering
\caption{Single-factor ablation and sensitivity study on 12-node unequal-variance linear-Gaussian SEMs under unequal-variance \texttt{BIC}. W/T/L and paired Wilcoxon $p$-values compare \textbf{Full MARL-CD} ($\beta = 0.35$) against each variant on SHD.}
\label{tab:ablation}
\scriptsize
\setlength{\tabcolsep}{4pt}
\resizebox{\textwidth}{!}{%
\begin{tabular}{lcccccccc}
\toprule
Variant & SHD ($\downarrow$) & $\Delta$SHD & FDR ($\downarrow$) & TPR ($\uparrow$) & NNZ & Time (s) & W/T/L (Full vs.) & Wilcoxon $p$ \\
\midrule
\textbf{Full MARL-CD ($\beta = 0.35$)} & \textbf{15.08 $\pm$ 13.97} & --- & \textbf{0.298 $\pm$ 0.286} & 0.684 $\pm$ 0.316 & 30.2 & 140.8 & --- & --- \\
w/o Elite \& GMM & 16.64 $\pm$ 14.02 & $+1.56$ & 0.329 $\pm$ 0.281 & 0.668 $\pm$ 0.329 & 30.8 & 124.6 & 25 / 2 / 23 & 0.427 \\
w/o 1-Step Reversal & 21.06 $\pm$ 7.75 & $+5.98$ & 0.383 $\pm$ 0.139 & 0.574 $\pm$ 0.158 & 30.2 & 139.0 & 35 / 0 / 15 & 0.011 \\
w/o Local Reward ($\beta = 1.0$) & 29.08 $\pm$ 8.63 & $+14.00$ & 0.540 $\pm$ 0.174 & 0.398 $\pm$ 0.191 & 27.6 & 140.4 & 37 / 1 / 12 & $3.90 \times 10^{-7}$ \\
Soft Penalty (w/o Hard Coord.) & 32.42 $\pm$ 7.80 & $+17.34$ & 0.635 $\pm$ 0.192 & 0.250 $\pm$ 0.176 & 21.0 & 132.0 & 42 / 0 / 8 & $5.93 \times 10^{-8}$ \\
\midrule
w/o GMM Density ($\alpha_{\mathrm{rect}}=0.15$) & 15.28 $\pm$ 13.75 & $+0.20$ & 0.303 $\pm$ 0.280 & \textbf{0.688 $\pm$ 0.311} & 30.9 & 141.5 & 22 / 3 / 25 & 0.941 \\
w/o Rectified Distill.\ ($\alpha_{\mathrm{rect}} = 0$) & 16.28 $\pm$ 15.79 & $+1.20$ & 0.325 $\pm$ 0.312 & 0.665 $\pm$ 0.344 & 30.1 & 125.2 & 26 / 2 / 22 & 0.659 \\
w/o Elite only ($\rho_{\max}=0$) & 18.02 $\pm$ 14.44 & $+2.94$ & 0.357 $\pm$ 0.287 & 0.643 $\pm$ 0.330 & 30.6 & 148.1 & 27 / 3 / 20 & 0.292 \\
Residual MLP (w/o BiGCN) & 30.72 $\pm$ 13.68 & $+15.64$ & 0.615 $\pm$ 0.291 & 0.323 $\pm$ 0.304 & 24.0 & 157.8 & 36 / 1 / 13 & $4.61 \times 10^{-6}$ \\
\midrule
Purely Local ($\beta = 0.0$) & 25.10 $\pm$ 15.96 & $+10.02$ & 0.527 $\pm$ 0.331 & 0.449 $\pm$ 0.373 & 26.8 & 141.3 & 36 / 1 / 13 & $3.46 \times 10^{-4}$ \\
Global-Heavy ($\beta = 0.70$) & 16.12 $\pm$ 12.00 & $+1.04$ & 0.318 $\pm$ 0.238 & \textbf{0.688 $\pm$ 0.274} & 31.9 & 141.6 & 29 / 2 / 19 & 0.307 \\
\bottomrule
\end{tabular}}
\end{table}

\begin{figure}[t]
\centering
\begin{subfigure}[b]{0.48\textwidth}
    \includegraphics[width=\textwidth]{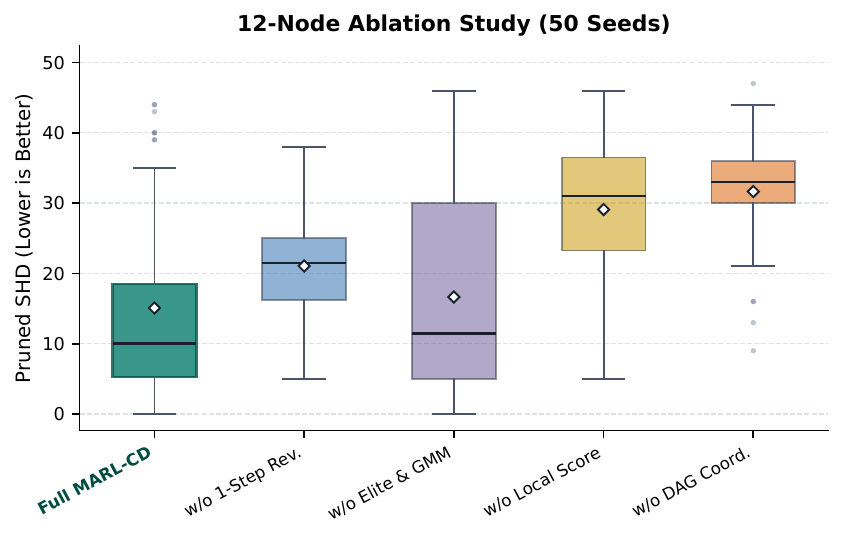}
    \caption{SHD distribution}
\end{subfigure}
\hfill
\begin{subfigure}[b]{0.48\textwidth}
    \includegraphics[width=\textwidth]{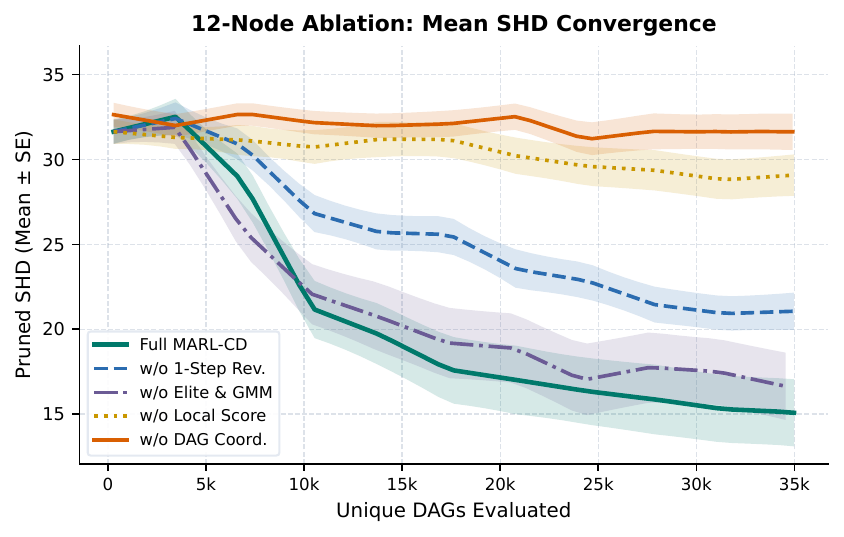}
    \caption{Mean SHD convergence}
\end{subfigure}
\caption{Core ablation study on 12-node unequal-variance linear-Gaussian SEMs under unequal-variance \texttt{BIC}.}
\label{fig:ablation}
\end{figure}

Table~\ref{tab:ablation} and Figure~\ref{fig:ablation} establish five clear empirical findings:
\begin{enumerate}
    \item \textbf{Two-Phase DAG Coordination is the single most critical component:} Replacing hard DAG-manifold execution with soft matrix-exponential penalties (\texttt{Soft Penalty}) more than doubles mean SHD ($+17.34$, $p = 5.93 \times 10^{-8}$) and sharply reduces TPR with $0/50$ exact recoveries, confirming that strict acyclic coordination, rather than operator availability or penalty-schedule tuning, eliminates the bottleneck of uncoordinated cyclic exploration.
    \item \textbf{Mixed local--global credit assignment exhibits a clean U-shaped $\beta$ sensitivity curve:} Both extreme settings degrade sharply: purely global reward ($\beta = 1.0$) increases SHD by $+14.00$ ($p = 3.90 \times 10^{-7}$) due to multi-agent credit noise, while purely local reward ($\beta = 0.0$) increases SHD by $+10.02$ ($p = 3.46 \times 10^{-4}$) because agents ignore cross-node acyclicity interactions. Intermediate weights $\beta \in [0.35, 0.70]$ form a broad, stable optimum ($p = 0.307$).
    \item \textbf{\texttt{BidirectionalDynamicGCN} is a primary architectural driver:} Under exact parameter parity, replacing bidirectional parent/child message passing with a node-wise residual MLP more than doubles SHD ($+15.64$, $p = 4.61 \times 10^{-6}$) and halves TPR, demonstrating that directed graph context, rather than network capacity, drives policy accuracy.
    \item \textbf{Single-Step Edge Reversal prevents Markov-equivalence traps:} Removing 1-step reversal increases SHD by $+5.98$ ($p = 0.011$) and eliminates all exact recoveries ($5/50 \to 0/50$), as policies become trapped in misoriented edge states that otherwise require score-worsening delete-then-add detours.
    \item \textbf{Memory mechanisms act as modest refinements at $d = 12$, whereas \texttt{OrdElite} becomes essential at $d = 30$:} On 12-node graphs, disabling elite warm-starts, rectified distillation, or GMM mode-density weighting, either individually or jointly, yields modest, non-significant shifts ($p \ge 0.292$). By contrast, on 30-node graphs (Appendix~Table~\ref{tab:exp1_30_ordelite}), where edge-local topological lock-in becomes acute, enabling \texttt{OrdElite} at the same $241\text{k}$ evaluation budget cuts remaining SHD by $46.3\%$ ($p = 1.62 \times 10^{-4}$).
\end{enumerate}

\section{Conclusion and Discussion}
\label{sec:conclusion}

We introduced \texttt{MARL-CD}, a cooperative multi-agent RL framework that casts score-based causal discovery as a variable-level Markov game directly on the DAG manifold $\mathbb{D}_d$. By pairing strict two-phase acyclic coordination with node-decomposed BIC credit assignment, data-conditioned shared graph policies, and topological-order elite warm-starts, \texttt{MARL-CD} resolves the coupled scalability, cycle-feasibility, and credit-assignment bottlenecks of single-agent RL causal discovery. Across nine synthetic and real-world benchmarks against $13$ baselines, \texttt{MARL-CD} reduces SHD by $79\%$--$93\%$ over single-agent \texttt{RL-BIC2} on linear SEMs with $4\times$--$9\times$ fewer evaluations, achieves accuracy competitive with ordering-based \texttt{CORL-2} while consistently requiring fewer unique evaluations, and remains reliable across equal- and unequal-variance noise, nonlinear mechanisms, and real-world data where specialized or continuous solvers degrade. Cross-paradigm evaluations further show higher structural accuracy and $100\%$ DAG validity relative to zero-shot foundation models on $8/9$ benchmarks, alongside clear complementarity with stateless \texttt{ALIAS} under matched evaluation budgets.

Two main limitations point to promising directions for future work. First, although exact reachability masking and multi-step GNN rollouts yield sparse pre-pruning DAGs and strong sample efficiency, their $O(d^3 \log d)$ coordination and rollout overhead incurs higher wall-clock runtime than stateless $O(d^2)$ sampling in \texttt{ALIAS} or ordering-based \texttt{CORL-2} at $d = 30$; embedding node-factored \texttt{Vec2DAG} potentials into our data-conditioned CTDE policy, or seeding the elite archive with sub-second foundation-model edge rankings, offers a natural path toward $d \ge 100$. Second, because \texttt{MARL-CD} decouples combinatorial search from the scoring criterion, final accuracy remains bounded by scorer identifiability and post-processing, as illustrated by the over-pruning of non-additive GP interactions under additive GAM tests; this motivates pairing \texttt{MARL-CD} with identifiable heterogeneous scorers, scalable parametric or amortized nonlinear backends, and non-additive pruning. Beyond per-dataset observational discovery, the permutation-equivariant, $O(1)$-parameter architecture of \texttt{MARL-CD} naturally invites cross-dataset pretraining for few-shot adaptation as well as extensions to interventional data and latent-confounder graphs.

\section*{Declaration of generative AI and AI-assisted technologies in the research and manuscript preparation process}
During the preparation of this work, the author used Google Antigravity (Gemini models) to assist with data processing, statistical analysis, figure generation, and manuscript drafting. The author defined the research problem, formulated the conceptual ideas, determined the analytical scope, and made all decisions regarding the selection and interpretation of evidence, and takes full responsibility for the content of the published article.

\clearpage
\appendix
\counterwithin{table}{section}
\counterwithin{figure}{section}
\section{Complete Unequal-Variance \texttt{BIC} Comparisons}
\label{app:bic_full}

For completeness, Tables~\ref{tab:app_bic_linear12} and~\ref{tab:app_bic_gpr_sachs} report three-way RL comparisons (\texttt{MARL-CD\_BIC}, \texttt{CORL-2\_BIC}, and \texttt{RL-BIC}) under the unequal-variance \texttt{BIC} objective across all applicable benchmarks (12-node linear SEMs, 10-node 40-edge GP, and Sachs).

\begin{table}[ht]
\centering
\caption{Unequal-variance \texttt{BIC} results on 12-node linear SEMs. Best mean SHD per dataset is in \textbf{bold}; W/T/L and paired Wilcoxon $p$-values compare \texttt{MARL-CD\_BIC} against each baseline on SHD.}
\label{tab:app_bic_linear12}
\scriptsize
\setlength{\tabcolsep}{4pt}
\resizebox{\textwidth}{!}{%
\begin{tabular}{llccccccc}
\toprule
Dataset & Method & SHD ($\downarrow$) & FDR ($\downarrow$) & TPR ($\uparrow$) & Unique Evals & Time (s) & W/T/L (MARL vs.) & Wilcoxon $p$ \\
\midrule
\multirow{3}{*}{Eq-Gauss}
 & \textbf{MARL-CD\_BIC} & \textbf{11.32 $\pm$ 10.64} & \textbf{0.227 $\pm$ 0.215} & 0.779 $\pm$ 0.235 & \textbf{34,950} & \textbf{146.1} & --- & --- \\
 & CORL-2\_BIC & 13.88 $\pm$ 5.92 & 0.279 $\pm$ 0.103 & \textbf{0.807 $\pm$ 0.072} & 125,550 & 212.8 & 34 / 0 / 16 & 0.084 \\
 & RL-BIC & 22.80 $\pm$ 10.91 & 0.423 $\pm$ 0.189 & 0.555 $\pm$ 0.243 & 347,728 & 352.5 & 41 / 0 / 9 & $2.15 \times 10^{-5}$ \\
\midrule
\multirow{3}{*}{Eq-LiNGAM}
 & MARL-CD\_BIC & 16.12 $\pm$ 13.63 & 0.316 $\pm$ 0.260 & 0.683 $\pm$ 0.301 & \textbf{34,963} & \textbf{149.3} & --- & --- \\
 & CORL-2\_BIC & \textbf{15.16 $\pm$ 7.22} & \textbf{0.291 $\pm$ 0.118} & \textbf{0.782 $\pm$ 0.089} & 125,284 & 218.0 & 25 / 0 / 25 & 0.985 \\
 & RL-BIC & 20.94 $\pm$ 10.34 & 0.395 $\pm$ 0.192 & 0.593 $\pm$ 0.250 & 345,749 & 359.0 & 32 / 2 / 16 & 0.027 \\
\midrule
\multirow{3}{*}{Uneq-Gauss}
 & \textbf{MARL-CD\_BIC} & \textbf{15.08 $\pm$ 13.97} & 0.298 $\pm$ 0.286 & 0.684 $\pm$ 0.316 & \textbf{34,960} & \textbf{145.3} & --- & --- \\
 & CORL-2\_BIC & 15.22 $\pm$ 7.36 & \textbf{0.296 $\pm$ 0.116} & \textbf{0.790 $\pm$ 0.100} & 125,673 & 218.7 & 32 / 0 / 18 & 0.339 \\
 & RL-BIC & 18.14 $\pm$ 10.79 & 0.339 $\pm$ 0.200 & 0.656 $\pm$ 0.242 & 350,255 & 349.9 & 29 / 4 / 17 & 0.112 \\
\midrule
\multirow{3}{*}{Uneq-LiNGAM}
 & \textbf{MARL-CD\_BIC} & \textbf{11.94 $\pm$ 11.46} & \textbf{0.234 $\pm$ 0.235} & 0.764 $\pm$ 0.263 & \textbf{34,957} & \textbf{144.5} & --- & --- \\
 & CORL-2\_BIC & 14.88 $\pm$ 6.46 & 0.282 $\pm$ 0.101 & \textbf{0.797 $\pm$ 0.080} & 125,636 & 210.8 & 33 / 1 / 16 & 0.077 \\
 & RL-BIC & 19.86 $\pm$ 10.58 & 0.369 $\pm$ 0.199 & 0.604 $\pm$ 0.252 & 341,349 & 347.6 & 37 / 1 / 12 & $8.13 \times 10^{-4}$ \\
\bottomrule
\end{tabular}}
\end{table}

\begin{table}[ht]
\centering
\caption{Unequal-variance \texttt{BIC} results on the 10-node 40-edge GP and Sachs benchmarks (GAM-pruned). W/T/L and paired Wilcoxon $p$-values compare \texttt{MARL-CD (250up)} on 40-edge GP and \texttt{MARL-CD (90up)} on Sachs against each baseline.}
\label{tab:app_bic_gpr_sachs}
\scriptsize
\setlength{\tabcolsep}{4pt}
\resizebox{\textwidth}{!}{%
\begin{tabular}{llcccccccc}
\toprule
Benchmark & Method & SHD ($\downarrow$) & FDR ($\downarrow$) & TPR ($\uparrow$) & NNZ & Unique Evals & Time (s) & W/T/L & Wilcoxon $p$ \\
\midrule
\multirow{4}{*}{\shortstack[l]{10-Node GP\\(Pruned)}}
 & MARL-CD (90up) & 23.28 $\pm$ 2.81 & 0.097 $\pm$ 0.089 & 0.430 $\pm$ 0.069 & 19.1 & \textbf{19,666} & \textbf{99.1} & --- & --- \\
 & MARL-CD (250up) & 22.14 $\pm$ 2.70 & \textbf{0.059 $\pm$ 0.061} & 0.460 $\pm$ 0.067 & 19.6 & 111,830 & 407.5 & --- & --- \\
 & CORL-2 (2k ep) & 22.34 $\pm$ 3.11 & 0.080 $\pm$ 0.077 & 0.456 $\pm$ 0.073 & 19.8 & 125,678 & 241.0 & 16 / 21 / 13 & 0.456 \\
 & RL-BIC (20k ep) & \textbf{21.74 $\pm$ 2.71} & 0.068 $\pm$ 0.067 & \textbf{0.471 $\pm$ 0.067} & 20.3 & 1,169,054 & 1,177.4 & 11 / 23 / 16 & 0.411 \\
\midrule
\multirow{3}{*}{\shortstack[l]{Sachs\\(Pruned)}}
 & MARL-CD (90up) & 13.08 $\pm$ 0.70 & 0.404 $\pm$ 0.073 & 0.340 $\pm$ 0.046 & 9.7 & \textbf{17,394} & \textbf{97.0} & --- & --- \\
 & CORL-2 (2k ep) & \textbf{12.80 $\pm$ 0.76} & \textbf{0.388 $\pm$ 0.076} & \textbf{0.353 $\pm$ 0.048} & 9.8 & 127,660 & 278.7 & 10 / 21 / 19 & 0.059 \\
 & RL-BIC (20k ep) & 13.46 $\pm$ 0.68 & 0.444 $\pm$ 0.074 & 0.306 $\pm$ 0.057 & 9.4 & 1,035,961 & 1,198.0 & 19 / 24 / 7 & 0.011 \\
\bottomrule
\end{tabular}}
\end{table}

Across the four 12-node linear benchmarks under unequal-variance \texttt{BIC} (Table~\ref{tab:app_bic_linear12}), \texttt{MARL-CD\_BIC} consistently outperforms \texttt{RL-BIC} in SHD, FDR, and TPR while using $\approx 10\times$ fewer unique evaluations and running $2.4\times$ faster. Relative to \texttt{CORL-2\_BIC}, \texttt{MARL-CD\_BIC} achieves lower mean SHD on $3/4$ settings (winning $32$--$34$ of $50$ seeds on \texttt{Eq-Gauss}, \texttt{Uneq-Gauss}, and \texttt{Uneq-LiNGAM}), whereas \texttt{CORL-2\_BIC} outputs denser graphs ($\approx 37$ edges vs.\ $30$--$33$) that raise TPR at the cost of higher FDR and $3.6\times$ more candidate evaluations. On the 40-edge GP benchmark (Table~\ref{tab:app_bic_gpr_sachs}), \texttt{MARL-CD (250up)} achieves lower SHD and FDR than \texttt{CORL-2} and matches $20\text{k}$-epoch \texttt{RL-BIC} statistically ($p = 0.411$) while finding strictly lower normalized \texttt{BIC} scores on $44/50$ seeds ($p = 3.01 \times 10^{-6}$). On Sachs, \texttt{MARL-CD (90up)} significantly outperforms $20\text{k}$-epoch \texttt{RL-BIC} ($p = 0.011$) and remains statistically comparable to \texttt{CORL-2} ($p = 0.059$) while using $86\%$ fewer unique evaluations and running $2.9\times$ faster.

\clearpage
\section{Cross-Paradigm Comparison with Pretrained Causal Discovery Foundation Models}
\label{app:fm}

Recent amortized causal discovery methods~\cite{lorch2022avici} and causal discovery foundation models~\cite{li2026tabcausal,qiao2026cdfm,chen2026dagfm} pretrain large neural architectures on synthetic SCM priors to perform zero-shot graph prediction at test time. To position \texttt{MARL-CD} relative to this paradigm and characterize their complementary strengths, we evaluate two representative open-source PyTorch foundation models across all nine benchmarks on the same datasets:
\begin{itemize}
    \item \textbf{\texttt{TabCausal}}~\cite{li2026tabcausal}: official public checkpoint (\texttt{tabcausal-base.pt}) with its recommended binarization threshold ($0.5$).
    \item \textbf{\texttt{CDFM}}~\cite{qiao2026cdfm}: official Hugging Face release (\texttt{DMIRLAB/CDFM}, $9.66\text{M}$ parameters) with its built-in graph-adaptive linear threshold calibrator.
\end{itemize}
Foundation models operate under a fundamentally different paradigm, relying on offline synthetic pretraining followed by assumption-agnostic zero-shot inference, whereas \texttt{MARL-CD} performs zero-pretraining, per-dataset combinatorial optimization under an explicit score. To separate pretraining from post-processing, Table~\ref{tab:exp_fm} reports both each foundation model's official end-to-end zero-shot SHD and its SHD after applying the same regression/GAM pruning protocol (\texttt{+Prune}) used by \texttt{MARL-CD}, together with edge-level F1, continuous edge-ranking AUROC, exact DAG validity rate, and inference runtime.

\begin{table}[ht]
\centering
\caption{Cross-paradigm comparison between per-dataset score-based \texttt{MARL-CD} (\texttt{BIC2}) and zero-shot pretrained foundation models (\texttt{TabCausal} and \texttt{CDFM}). \textbf{SHD (+Prune)} applies \texttt{MARL-CD}'s regression/GAM pruning to each foundation model's raw output; \textbf{Valid DAG} reports the fraction of strictly acyclic predictions. Best SHD per benchmark is in \textbf{bold}.}
\label{tab:exp_fm}
\scriptsize
\setlength{\tabcolsep}{4pt}
\resizebox{\textwidth}{!}{%
\begin{tabular}{llcccccccc}
\toprule
Benchmark & Method & SHD ($\downarrow$) & SHD (+Prune) ($\downarrow$) & F1 ($\uparrow$) & AUROC ($\uparrow$) & Valid DAG ($\uparrow$) & Time (s) & W/T/L (Raw) & Wilcoxon $p$ (Raw / +Prune) \\
\midrule
\multirow{3}{*}{\shortstack[l]{12-Node\\Eq-Gauss}}
 & \textbf{MARL-CD} & \textbf{0.62 $\pm$ 1.82} & --- & \textbf{0.989} & --- & \textbf{100\%} & 145.7 & --- & --- \\
 & TabCausal & 24.70 $\pm$ 8.79 & 21.96 $\pm$ 8.85 & 0.544 & 0.805 & 58\% & 0.42 & 50 / 0 / 0 & $7.44 \times 10^{-10}$ / $1.10 \times 10^{-9}$ \\
 & CDFM & 37.60 $\pm$ 9.12 & 22.64 $\pm$ 7.42 & 0.543 & 0.773 & 2\% & 3.83 & 50 / 0 / 0 & $7.45 \times 10^{-10}$ / $7.44 \times 10^{-10}$ \\
\midrule
\multirow{3}{*}{\shortstack[l]{12-Node\\Eq-LiNGAM}}
 & \textbf{MARL-CD} & \textbf{0.66 $\pm$ 1.81} & --- & \textbf{0.988} & --- & \textbf{100\%} & 148.5 & --- & --- \\
 & TabCausal & 20.36 $\pm$ 9.04 & 16.34 $\pm$ 8.52 & 0.666 & 0.877 & 52\% & 0.38 & 50 / 0 / 0 & $7.44 \times 10^{-10}$ / $7.47 \times 10^{-10}$ \\
 & CDFM & 30.92 $\pm$ 8.70 & 18.18 $\pm$ 6.69 & 0.625 & 0.851 & 8\% & 3.67 & 50 / 0 / 0 & $7.46 \times 10^{-10}$ / $7.40 \times 10^{-10}$ \\
\midrule
\multirow{3}{*}{\shortstack[l]{12-Node\\Uneq-Gauss}}
 & \textbf{MARL-CD} & \textbf{1.98 $\pm$ 3.08} & --- & \textbf{0.964} & --- & \textbf{100\%} & 144.5 & --- & --- \\
 & TabCausal & 24.84 $\pm$ 7.72 & 22.62 $\pm$ 7.73 & 0.532 & 0.804 & 56\% & 0.32 & 50 / 0 / 0 & $7.36 \times 10^{-10}$ / $7.30 \times 10^{-10}$ \\
 & CDFM & 38.10 $\pm$ 9.04 & 23.48 $\pm$ 7.03 & 0.537 & 0.770 & 0\% & 3.58 & 50 / 0 / 0 & $7.46 \times 10^{-10}$ / $7.40 \times 10^{-10}$ \\
\midrule
\multirow{3}{*}{\shortstack[l]{12-Node\\Uneq-LiNGAM}}
 & \textbf{MARL-CD} & \textbf{2.36 $\pm$ 3.01} & --- & \textbf{0.957} & --- & \textbf{100\%} & 143.8 & --- & --- \\
 & TabCausal & 17.80 $\pm$ 9.61 & 14.64 $\pm$ 8.30 & 0.701 & 0.883 & 64\% & 0.32 & 50 / 0 / 0 & $7.49 \times 10^{-10}$ / $2.28 \times 10^{-9}$ \\
 & CDFM & 30.56 $\pm$ 9.04 & 18.66 $\pm$ 7.90 & 0.620 & 0.847 & 2\% & 3.58 & 50 / 0 / 0 & $7.48 \times 10^{-10}$ / $7.42 \times 10^{-10}$ \\
\midrule
\multirow{3}{*}{\shortstack[l]{30-Node\\Gaussian}}
 & \textbf{MARL-CD (OrdElite)} & \textbf{5.26 $\pm$ 12.60} & --- & \textbf{0.971} & --- & \textbf{100\%} & 3,661.9 & --- & --- \\
 & TabCausal & 49.00 $\pm$ 15.53 & 44.40 $\pm$ 15.29 & 0.677 & 0.946 & 42\% & 0.77 & 49 / 0 / 1 & $7.98 \times 10^{-10}$ / $7.99 \times 10^{-10}$ \\
 & CDFM & 120.32 $\pm$ 29.88 & 83.52 $\pm$ 14.82 & 0.422 & 0.854 & 0\% & 8.89 & 50 / 0 / 0 & $7.54 \times 10^{-10}$ / $7.52 \times 10^{-10}$ \\
\midrule
\multirow{3}{*}{\shortstack[l]{30-Node\\LiNGAM}}
 & \textbf{MARL-CD (OrdElite)} & \textbf{5.60 $\pm$ 10.79} & --- & \textbf{0.968} & --- & \textbf{100\%} & 3,847.5 & --- & --- \\
 & TabCausal & 50.54 $\pm$ 18.52 & 44.04 $\pm$ 16.75 & 0.677 & 0.936 & 44\% & 0.78 & 49 / 0 / 1 & $8.00 \times 10^{-10}$ / $7.99 \times 10^{-10}$ \\
 & CDFM & 109.82 $\pm$ 26.37 & 76.20 $\pm$ 16.69 & 0.471 & 0.882 & 2\% & 8.97 & 50 / 0 / 0 & $7.54 \times 10^{-10}$ / $7.54 \times 10^{-10}$ \\
\midrule
\multirow{3}{*}{\shortstack[l]{10-Node\\Quadratic}}
 & \textbf{MARL-CD} & \textbf{0.40 $\pm$ 0.81} & --- & \textbf{0.985} & --- & \textbf{100\%} & 115.0 & --- & --- \\
 & TabCausal & 8.18 $\pm$ 4.19 & 6.18 $\pm$ 3.49 & 0.747 & 0.906 & 54\% & 0.14 & 49 / 0 / 1 & $7.64 \times 10^{-10}$ / $8.09 \times 10^{-10}$ \\
 & CDFM & 15.30 $\pm$ 5.01 & 6.46 $\pm$ 3.44 & 0.650 & 0.883 & 8\% & 1.23 & 50 / 0 / 0 & $7.23 \times 10^{-10}$ / $7.20 \times 10^{-10}$ \\
\midrule
\multirow{3}{*}{\shortstack[l]{10-Node\\40-Edge GP}}
 & MARL-CD (250up) & 22.38 $\pm$ 2.98 & --- & 0.609 & --- & \textbf{100\%} & 408.0 & --- & --- \\
 & TabCausal & 17.18 $\pm$ 5.69 & 23.76 $\pm$ 3.19 & 0.717 & 0.907 & 84\% & 0.06 & 10 / 1 / 39 & $8.24 \times 10^{-7}$ / 0.004 \\
 & \textbf{CDFM} & \textbf{11.74 $\pm$ 4.15} & 24.60 $\pm$ 3.88 & \textbf{0.841} & 0.914 & 8\% & 0.37 & 1 / 0 / 49 & $7.67 \times 10^{-10}$ / $1.10 \times 10^{-5}$ \\
\midrule
\multirow{3}{*}{\shortstack[l]{Sachs Real\\(11-Node)}}
 & \textbf{MARL-CD} (90up) & \textbf{12.38 $\pm$ 0.95} & --- & \textbf{0.475} & --- & \textbf{100\%} & 96.6 & --- & --- \\
 & TabCausal & 14.00 (det.) & 14.00 (det.) & 0.320 & 0.618 & \textbf{100\%} & 0.28 & --- & --- \\
 & CDFM & 17.00 (det.) & 17.00 (det.) & 0.333 & 0.593 & 0\% & 4.99 & --- & --- \\
\bottomrule
\end{tabular}}
\end{table}

Table~\ref{tab:exp_fm} reveals a clear trade-off between per-dataset score-based MARL optimization and amortized foundation models. Across all six linear benchmarks, the 10-node quadratic benchmark, and the real-world Sachs network ($8/9$ benchmarks), \texttt{MARL-CD} achieves $7.5$- to $60$-fold lower SHD and substantially higher F1 than both \texttt{TabCausal} and \texttt{CDFM} ($p \le 8.00 \times 10^{-10}$ on every synthetic comparison). Even after granting both foundation models the exact same post-processing pruning (\texttt{+Prune}), large accuracy gaps persist ($p \le 2.28 \times 10^{-9}$), reflecting their amortization gap and column-standardization priors that cannot exploit exact user-specified scoring criteria without retraining. Furthermore, because both models decode edge probabilities directly without strict acyclicity constraints, their thresholded predictions frequently contain cycles (\texttt{TabCausal} is acyclic on $42\%$--$84\%$ of synthetic datasets and \texttt{CDFM} on $0\%$--$8\%$), whereas \texttt{MARL-CD} guarantees $100\%$ valid DAGs.

Conversely, the dense 40-edge GP benchmark highlights their complementary strengths and directly diagnoses the RL pruning bottleneck. Raw zero-shot \texttt{CDFM} and \texttt{TabCausal} achieve substantially lower SHD than GAM-pruned \texttt{MARL-CD} on these dense non-additive functions, alongside sub-second to few-second inference and strong continuous edge rankings ($\mathrm{AUROC} = 0.85$--$0.95$ at $d = 30$ and on dense GP graphs). However, once the identical additive B-spline GAM pruning ($p \le 0.001$) is applied to both foundation models, their SHD degrades sharply to $24.60$ (\texttt{CDFM+Prune}) and $23.76$ (\texttt{TabCausal+Prune}), both significantly worse than \texttt{MARL-CD} ($p \le 0.004$). This confirms that the $\mathrm{SHD} \approx 22$ floor observed for all RL methods on dense GP graphs stems from conservative additive GAM pruning rather than search deficiency, while motivating hybrid pipelines that warm-start \texttt{MARL-CD} with foundation-model edge priors.

\clearpage
\section{Diagnostic Comparison with Stateless Policy Gradient (\texttt{ALIAS})}
\label{app:alias}

To situate \texttt{MARL-CD} against the most recent unconstrained RL paradigm for causal discovery, we conduct a strictly aligned diagnostic comparison against \texttt{ALIAS}~\cite{duong2025alias}, which maps an unconstrained continuous action vector $\mathbf{z} \in \mathbb{R}^{d(d+1)/2}$ directly to a valid DAG via a single-step surjective operator (\texttt{Vec2DAG}) and optimizes a stateless isotropic Gaussian policy with PPO under a single global scalar reward.

\paragraph{Strict Alignment Protocol.}
We evaluate the official \texttt{Vec2DAG} environment (\texttt{alias.DAGEnv.vec2dag}) and default \texttt{Stable-Baselines3} PPO hyperparameters of \texttt{ALIAS} ($64$ parallel environments, $n_{\mathrm{steps}} = 1$, $n_{\mathrm{epochs}} = 1$, advantage normalization enabled, $\mathrm{lr} = 3 \times 10^{-4}$) across seven representative benchmarks using the exact same datasets, regression backends, \texttt{BIC}/\texttt{BIC2} reward formulas, and post-processing pruning as \texttt{MARL-CD}. Following Algorithm~1 and the official codebase of \texttt{ALIAS}, we report both its deterministic policy output \texttt{ALIAS [det]} ($\mathrm{Vec2DAG}(\boldsymbol{\mu}_\theta)$) and, for symmetric comparison with \texttt{MARL-CD}'s best-so-far tracking, the best-scoring sampled DAG \texttt{ALIAS [best]} encountered during rollouts. Each variant is evaluated at two budgets: (i)~\texttt{Matched} (matching \texttt{MARL-CD}'s unique graph count using total sampled rollout evaluations $\text{steps} \times 64$) and (ii)~\texttt{320k} ($5{,}000$ updates $\times 64$ environments, matching \texttt{CORL-2} on 30-node graphs and verified on a 5-seed subset to agree with the default $20{,}000$-update budget within $0.00$--$0.02$ SHD across all \texttt{BIC2} benchmarks).

\begin{table}[ht]
\centering
\caption{Aligned diagnostic comparison between \texttt{MARL-CD} and official \texttt{ALIAS}~\cite{duong2025alias}, reporting both deterministic policy outputs (\texttt{[det]}) and best-seen sampled DAGs (\texttt{[best]}). \textbf{Evals} counts unique graphs for \texttt{MARL-CD} and total rollout evaluations for \texttt{ALIAS}; exact conditional Wilcoxon $p$-values appear in brackets when they shift the $0.05$ threshold. $^\dagger$Sachs runtimes for \texttt{ALIAS} are measured on end-to-end uncached single-seed runs.}
\label{tab:app_alias}
\scriptsize
\setlength{\tabcolsep}{4pt}
\resizebox{\textwidth}{!}{%
\begin{tabular}{llcccccccc}
\toprule
Benchmark (Reg / Score) & Method & Evals (Uniq./Tot.) & SHD ($\downarrow$) & Raw SHD & FDR ($\downarrow$) & TPR ($\uparrow$) & Time (s) & W/T/L (MARL vs.) & Wilcoxon $p$ \\
\midrule
\multirow{5}{*}{\shortstack[l]{12-Node Eq-Gauss\\(\texttt{LR} / \texttt{BIC2})}}
 & \textbf{MARL-CD} & 34,675 (uniq.) & 0.62 $\pm$ 1.82 & 17.2 & 0.013 & 0.992 & 145.7 & --- & --- \\
 & ALIAS (Matched) [det] & 34,560 (tot.) & 1.84 $\pm$ 3.15 & 30.5 & 0.041 & 0.976 & \textbf{12.4} & 19 / 30 / 1 & 0.001 \\
 & ALIAS (Matched) [best] & 34,560 (tot.) & 0.24 $\pm$ 1.19 & 19.2 & 0.006 & 0.997 & \textbf{12.4} & 1 / 45 / 4 & 0.078 [$0.125$] \\
 & ALIAS (320k) [det] & 320,000 (tot.) & \textbf{0.04 $\pm$ 0.28} & 0.8 & \textbf{0.001} & \textbf{0.998} & 75.5 & 0 / 45 / 5 & 0.042 [$0.0625$] \\
 & ALIAS (320k) [best] & 320,000 (tot.) & \textbf{0.04 $\pm$ 0.28} & \textbf{0.6} & \textbf{0.001} & \textbf{0.998} & 75.5 & 0 / 45 / 5 & 0.042 [$0.0625$] \\
\midrule
\multirow{5}{*}{\shortstack[l]{12-Node Uneq-Gauss\\(\texttt{LR} / \texttt{BIC2})}}
 & \textbf{MARL-CD} & 34,640 (uniq.) & 1.98 $\pm$ 3.08 & 18.4 & 0.043 & 0.973 & 144.5 & --- & --- \\
 & ALIAS (Matched) [det] & 34,560 (tot.) & 2.46 $\pm$ 3.08 & 30.4 & 0.051 & 0.964 & \textbf{10.7} & 17 / 22 / 11 & 0.261 \\
 & ALIAS (Matched) [best] & 34,560 (tot.) & 2.36 $\pm$ 2.73 & 21.7 & 0.056 & 0.973 & \textbf{10.7} & 10 / 33 / 7 & 0.331 \\
 & ALIAS (320k) [det] & 320,000 (tot.) & \textbf{1.66 $\pm$ 2.62} & \textbf{2.5} & \textbf{0.039} & \textbf{0.979} & 76.1 & 2 / 41 / 7 & 0.211 \\
 & ALIAS (320k) [best] & 320,000 (tot.) & 2.28 $\pm$ 3.03 & 6.4 & 0.053 & 0.974 & 76.1 & 8 / 34 / 8 & 0.421 \\
\midrule
\multirow{5}{*}{\shortstack[l]{12-Node Uneq-LiNGAM\\(\texttt{LR} / \texttt{BIC2})}}
 & \textbf{MARL-CD} & 34,654 (uniq.) & 2.36 $\pm$ 3.01 & 19.2 & 0.052 & 0.968 & 143.8 & --- & --- \\
 & ALIAS (Matched) [det] & 34,560 (tot.) & 2.46 $\pm$ 3.46 & 30.3 & 0.053 & 0.967 & \textbf{10.3} & 14 / 24 / 12 & 0.858 \\
 & ALIAS (Matched) [best] & 34,560 (tot.) & 2.82 $\pm$ 3.04 & 21.6 & 0.066 & 0.967 & \textbf{10.3} & 12 / 32 / 6 & 0.292 \\
 & ALIAS (320k) [det] & 320,000 (tot.) & \textbf{1.82 $\pm$ 2.54} & \textbf{2.4} & \textbf{0.041} & \textbf{0.976} & 75.7 & 2 / 39 / 9 & 0.045 [$0.0537$] \\
 & ALIAS (320k) [best] & 320,000 (tot.) & 2.36 $\pm$ 2.99 & 5.4 & 0.055 & 0.971 & 75.7 & 7 / 34 / 9 & 0.938 \\
\midrule
\multirow{5}{*}{\shortstack[l]{12-Node Uneq-Gauss\\(\texttt{LR} / \texttt{BIC})}}
 & \textbf{MARL-CD} & 34,960 (uniq.) & \textbf{15.08 $\pm$ 13.97} & 28.7 & \textbf{0.298} & \textbf{0.684} & 145.3 & --- & --- \\
 & ALIAS (Matched) [det] & 34,560 (tot.) & 27.62 $\pm$ 7.66 & 49.9 & 0.502 & 0.394 & \textbf{10.5} & 39 / 0 / 11 & $4.83 \times 10^{-6}$ \\
 & ALIAS (Matched) [best] & 34,560 (tot.) & 26.04 $\pm$ 8.09 & 42.2 & 0.471 & 0.451 & \textbf{10.5} & 39 / 2 / 9 & $7.15 \times 10^{-5}$ \\
 & ALIAS (320k) [det] & 320,000 (tot.) & 19.34 $\pm$ 9.62 & 25.9 & 0.333 & 0.621 & 75.0 & 33 / 0 / 17 & 0.051 \\
 & ALIAS (320k) [best] & 320,000 (tot.) & 18.88 $\pm$ 9.45 & \textbf{25.0} & 0.327 & 0.633 & 75.0 & 34 / 1 / 15 & 0.065 \\
\midrule
\multirow{5}{*}{\shortstack[l]{10-Node Quadratic\\(\texttt{QR} / \texttt{BIC2})}}
 & \textbf{MARL-CD} & 30,648 (uniq.) & \textbf{0.40 $\pm$ 0.81} & 19.0 & \textbf{0.017} & \textbf{0.986} & 115.0 & --- & --- \\
 & ALIAS (Matched) [det] & 30,720 (tot.) & 1.68 $\pm$ 2.01 & 18.3 & 0.033 & 0.930 & \textbf{7.8} & 23 / 25 / 2 & $7.19 \times 10^{-5}$ \\
 & ALIAS (Matched) [best] & 30,720 (tot.) & 0.72 $\pm$ 1.14 & 16.3 & 0.020 & 0.973 & \textbf{7.8} & 7 / 41 / 2 & 0.036 [$0.0391$] \\
 & ALIAS (320k) [det] & 320,000 (tot.) & 0.50 $\pm$ 0.79 & \textbf{15.1} & 0.020 & 0.982 & 70.1 & 4 / 45 / 1 & 0.129 \\
 & ALIAS (320k) [best] & 320,000 (tot.) & 0.42 $\pm$ 0.73 & 15.4 & \textbf{0.017} & 0.985 & 70.1 & 2 / 47 / 1 & 0.564 \\
\midrule
\multirow{5}{*}{\shortstack[l]{11-Node Sachs\\(\texttt{GPR} / \texttt{BIC2})}}
 & \textbf{MARL-CD} & 17,494 (uniq.) & \textbf{12.38 $\pm$ 0.95} & 40.6 & 0.326 & 0.367 & 96.6 & --- & --- \\
 & ALIAS (Matched) [det] & 17,280 (tot.) & 13.14 $\pm$ 0.67 & 44.3 & 0.414 & 0.345 & \textbf{59.1}$^\dagger$ & 31 / 14 / 5 & $4.98 \times 10^{-5}$ \\
 & ALIAS (Matched) [best] & 17,280 (tot.) & 12.44 $\pm$ 0.88 & 42.3 & 0.345 & \textbf{0.375} & \textbf{59.1}$^\dagger$ & 20 / 15 / 15 & 0.767 \\
 & ALIAS (320k) [det] & 320,000 (tot.) & 12.78 $\pm$ 0.55 & \textbf{38.9} & 0.322 & 0.335 & 130.4$^\dagger$ & 26 / 12 / 12 & 0.022 \\
 & ALIAS (320k) [best] & 320,000 (tot.) & 12.50 $\pm$ 0.91 & 41.1 & \textbf{0.320} & 0.346 & 130.4$^\dagger$ & 24 / 10 / 16 & 0.637 \\
\midrule
\multirow{5}{*}{\shortstack[l]{30-Node Gaussian\\(\texttt{LR} / \texttt{BIC2})}}
 & MARL-CD (OrdElite) & 240,789 (uniq.) & 5.26 $\pm$ 12.60 & \textbf{33.3} & 0.040 & 0.985 & 3,661.9 & --- & --- \\
 & ALIAS (Matched) [det] & 240,000 (tot.) & 0.68 $\pm$ 1.39 & 134.5 & 0.007 & 0.996 & \textbf{259.2} & 9 / 22 / 19 & 0.006 \\
 & ALIAS (Matched) [best] & 240,000 (tot.) & 0.32 $\pm$ 0.77 & 130.8 & 0.003 & \textbf{0.998} & \textbf{259.2} & 6 / 25 / 19 & 0.001 \\
 & ALIAS (320k) [det] & 320,000 (tot.) & 0.58 $\pm$ 1.34 & 78.7 & 0.006 & 0.997 & 289.8 & 7 / 24 / 19 & 0.002 \\
 & ALIAS (320k) [best] & 320,000 (tot.) & \textbf{0.26 $\pm$ 0.72} & 83.3 & \textbf{0.003} & \textbf{0.998} & 289.8 & 5 / 26 / 19 & $8.14 \times 10^{-4}$ \\
\bottomrule
\end{tabular}}
\end{table}

Table~\ref{tab:app_alias} reveals a clear, mechanistically interpretable trade-off between data-conditioned multi-agent DAG-manifold search (\texttt{MARL-CD}) and stateless continuous-space policy gradient (\texttt{ALIAS}). Under matched evaluation budgets, \texttt{MARL-CD} achieves lower mean SHD than official \texttt{ALIAS (Matched) [det]} on all six $10$--$12$ node and real-world tasks ($4/6$ significant, $p \le 0.001$). Under symmetric best-seen tracking (\texttt{ALIAS [best]}), the gap narrows, though \texttt{MARL-CD} still attains lower mean SHD on $5/6$ tasks (significantly on unequal-variance \texttt{BIC} and quadratic SEMs, $p \le 0.036$) and matches \texttt{ALIAS [best]} statistically on \texttt{Eq-Gauss} and Sachs. In wall-clock time, \texttt{ALIAS} runs much faster on all \texttt{LR}/\texttt{QR} tasks because its stateless Gaussian policy avoids GNN and reachability updates, so \texttt{MARL-CD}'s advantage here is strictly in evaluation efficiency; under expensive \texttt{GPR} scoring on Sachs at $320\text{k}$ evaluations, however, \texttt{MARL-CD} is both more accurate than \texttt{ALIAS [det]} ($p = 0.022$) and faster.

The sharpest contrast appears when global equal-variance ordering cues weaken or objectives are misspecified. On 12-node \texttt{Uneq-Gauss} under unequal-variance \texttt{BIC}, stateless \texttt{ALIAS} degrades sharply at matched budget ($p \le 7.15 \times 10^{-5}$) and still trails \texttt{MARL-CD} even at $320\text{k}$ evaluations with $0/50$ exact recoveries. Moreover, at $320\text{k}$ evaluations on unequal-variance linear SEMs under misspecified \texttt{BIC2}, \texttt{ALIAS [best]} actually degrades relative to \texttt{ALIAS [det]} because taking the minimum over $320\text{k}$ random continuous samples overfits the misspecified score. Conversely, on 30-node equal-variance Gaussian graphs, \texttt{ALIAS}'s $O(d^2)$ unconstrained potential-based sampling excels in both speed and final SHD ($p \le 0.006$). Examining pre-pruning \texttt{Raw SHD} explains this behavior: at $241\text{k}$ evaluations, \texttt{MARL-CD (OrdElite)} recovers a sparse pre-pruning DAG ($\mathrm{SHD} = 33.3$), whereas \texttt{ALIAS (Matched)} outputs a dense super-DAG ($134.5$, $4.0\times$ higher) relying heavily on strong equal-variance ordering gradients paired with coefficient thresholding ($|w| < 0.3$). Embedding node-factored \texttt{Vec2DAG} potentials directly into \texttt{MARL-CD}'s data-conditioned CTDE policy therefore offers a natural synthesis combining $O(d^2)$ scalability with node-level credit assignment and unequal-variance robustness.

\clearpage
\section{Full-Budget Convergence Analysis for \texttt{RL-BIC2} on 12- and 30-Node Linear SEMs}
\label{app:rlbic_audit}

\subsection{12-Node Linear SEMs (20,000 Epochs)}

In Table~\ref{tab:exp1_12}, the 12-node linear evaluations allocate $6{,}000$ epochs to \texttt{RL-BIC2} ($\approx 285\text{k}$--$299\text{k}$ unique evaluations and $\approx 345\text{s}$ per seed, $8.2\times$--$8.6\times$ more evaluations and $2.4\times$ more runtime than \texttt{MARL-CD}). To examine its long-horizon convergence at the full $20{,}000$-epoch budget of~\cite{zhu2020causal}, Tables~\ref{tab:app_rlbic_12_20k} and~\ref{tab:app_rlbic_12_traj} report a paired 20-seed evaluation and optimization trajectory on \texttt{Eq-Gauss}.

\begin{table}[ht]
\centering
\caption{Paired 20-seed full-budget convergence analysis on 12-node \texttt{Eq-Gauss}. W/T/L and paired Wilcoxon $p$-values compare \texttt{MARL-CD} against each baseline on SHD.}
\label{tab:app_rlbic_12_20k}
\scriptsize
\setlength{\tabcolsep}{4pt}
\resizebox{\textwidth}{!}{%
\begin{tabular}{lccccccc}
\toprule
Method & SHD ($\downarrow$) & FDR ($\downarrow$) & TPR ($\uparrow$) & Unique Evals & Time (s) & W/T/L (MARL vs.) & Wilcoxon $p$ \\
\midrule
\textbf{MARL-CD} & 0.75 $\pm$ 1.86 & 0.016 & 0.992 & \textbf{34,688} & \textbf{145.6} & --- & --- \\
CORL-2 (2k ep) & \textbf{0.50 $\pm$ 1.57} & \textbf{0.009} & \textbf{0.993} & 72,874 & 212.5 & 1 / 17 / 2 & 0.414 \\
RL-BIC2 (6k ep) & 14.20 $\pm$ 14.45 & 0.236 & 0.723 & 284,209 & 347.6 & 11 / 9 / 0 & 0.003 \\
RL-BIC2 (20k ep, full) & 6.90 $\pm$ 11.63 & 0.111 & 0.881 & 722,793 & 1,132.0 & 7 / 11 / 2 & 0.021 \\
\bottomrule
\end{tabular}}
\end{table}

\begin{table}[ht]
\centering
\caption{Optimization trajectory of full-budget \texttt{RL-BIC2} ($20{,}000$ epochs) averaged across $20$ seeds on 12-node \texttt{Eq-Gauss}.}
\label{tab:app_rlbic_12_traj}
\scriptsize
\setlength{\tabcolsep}{4pt}
\resizebox{\textwidth}{!}{%
\begin{tabular}{lcccccccccc}
\toprule
Epoch & 1,000 & 2,000 & 3,000 & 4,000 & 5,000 & 6,000 & 10,000 & 12,000 & 16,000 & 20,000 \\
\midrule
Mean SHD ($\downarrow$) & 29.05 & 27.45 & 14.00 & 12.10 & 10.55 & 9.30 & 9.80 & 8.20 & 8.70 & 6.90 \\
Median SHD ($\downarrow$) & 28.5 & 25.0 & 16.0 & 10.0 & 8.5 & 2.0 & 2.0 & 0.0 & 0.0 & 0.0 \\
Exact Zero ($\mathrm{SHD}=0$) & 0/20 & 0/20 & 4/20 & 7/20 & 7/20 & 10/20 & 10/20 & 11/20 & 11/20 & 13/20 \\
Cyclic Outputs & 20/20 & 20/20 & 2/20 & 1/20 & 0/20 & 0/20 & 0/20 & 0/20 & 0/20 & 0/20 \\
Mean Unique Graphs & 62k & 117k & 171k & 215k & 253k & 291k & 426k & 492k & 616k & 723k \\
\bottomrule
\end{tabular}}
\end{table}

From epochs $3{,}000$ to $6{,}000$, this 20-seed trajectory closely tracks the full 50-seed curve ($13.78 \to 8.66$). Extending \texttt{RL-BIC2} from $6{,}000$ to $20{,}000$ epochs requires $+432\text{k}$ additional unique evaluations and $+784\text{s}$ per seed to reduce mean SHD from $9.30$ to $6.90$, while $7/20$ seeds ($35\%$) remain trapped in high-error local optima ($\mathrm{SHD} \in [8, 39]$); on \texttt{Uneq-Gauss}, its $6\text{k}$-epoch curve already plateaus by epochs $5{,}000$--$6{,}000$ due to \texttt{BIC2} misspecification. Even against full $20{,}000$-epoch \texttt{RL-BIC2}, \texttt{MARL-CD} still reduces mean SHD by $89.1\%$ ($17/20$ vs.\ $13/20$ exact recoveries, $p = 0.021$) while using $20.8\times$ fewer unique evaluations and running $7.8\times$ faster.

\subsection{30-Node Sparse Linear SEMs (40,000 Epochs)}

Because \texttt{RL-BIC2} initializes $\lambda_2^{(0)} = 10^{-\lceil d/3 \rceil} = 10^{-10}$ for $d = 30$ and multiplies $\lambda_2$ by $10$ every $1{,}000$ epochs, $8{,}000$ epochs only raise $\lambda_2$ to $10^{-2}$, which is insufficient to suppress cycles. Table~\ref{tab:exp1_30_40k} therefore evaluates \texttt{RL-BIC2} at its full $40{,}000$-epoch budget~\cite{zhu2020causal} across $5$ seeds.

\begin{table}[ht]
\centering
\caption{Supplementary 5-seed validation of full-budget ($40{,}000$-epoch) \texttt{RL-BIC2} on 30-node sparse SEMs against \texttt{CORL-2} and \texttt{MARL-CD}.}
\label{tab:exp1_30_40k}
\scriptsize
\setlength{\tabcolsep}{4pt}
\resizebox{\textwidth}{!}{%
\begin{tabular}{llcccccc}
\toprule
Dataset & Method & SHD ($\downarrow$) & Per-Seed SHD & FDR ($\downarrow$) & TPR ($\uparrow$) & Unique Evals & Time (s) \\
\midrule
\multirow{5}{*}{30-Node LiNGAM}
 & RL-BIC2 (8k ep) & 62.40 $\pm$ 40.74 & $[106, 97, 81, 0, 28]$ & 0.440 & 0.592 & 948,530 & 2,943.7 \\
 & RL-BIC2 (40k ep, full) & 8.00 $\pm$ 7.67 & $[0, 6, 17, 0, 17]$ & 0.067 & 0.981 & 5,015,213 & 12,035.6 \\
 & CORL-2 (5k ep) & 7.60 $\pm$ 16.99 & $[0, 0, 0, 0, 38]$ & 0.058 & 0.983 & 320,000 & 1,379.2 \\
 & MARL-CD (T30,U180) & 15.40 $\pm$ 11.99 & $[17, 16, 8, 0, 36]$ & 0.118 & 0.953 & \textbf{87,047} & \textbf{997.9} \\
 & \textbf{MARL-CD (OrdElite)} & \textbf{2.20 $\pm$ 4.38} & $[0, 10, 1, 0, 0]$ & \textbf{0.013} & \textbf{0.990} & 240,823 & 3,936.3 \\
\midrule
\multirow{5}{*}{30-Node Gaussian}
 & RL-BIC2 (8k ep) & 65.20 $\pm$ 34.68 & $[89, 102, 74, 0, 61]$ & 0.471 & 0.558 & 954,172 & 3,158.7 \\
 & RL-BIC2 (40k ep, full) & 18.80 $\pm$ 25.57 & $[0, 0, 2, 66, 26]$ & 0.127 & 0.936 & 4,733,593 & 10,363.7 \\
 & CORL-2 (5k ep) & 7.60 $\pm$ 16.99 & $[0, 0, 0, 0, 38]$ & 0.056 & 0.980 & 320,000 & 1,200.4 \\
 & MARL-CD (T30,U180) & 13.00 $\pm$ 12.49 & $[12, 4, 13, 0, 36]$ & 0.102 & 0.964 & \textbf{87,060} & \textbf{1,007.3} \\
 & \textbf{MARL-CD (OrdElite)} & \textbf{0.20 $\pm$ 0.45} & $[0, 1, 0, 0, 0]$ & \textbf{0.000} & \textbf{0.998} & 240,804 & 2,820.1 \\
\bottomrule
\end{tabular}}
\end{table}

Table~\ref{tab:exp1_30_40k} confirms that \texttt{RL-BIC2} requires $\approx 5.0 \times 10^6$ unique evaluations and over $2.8$ hours per seed to ramp $\lambda_2$ into the acyclic regime, yet still suffers occasional high-variance failures (such as $\mathrm{SHD} = 66$ on 30-node Gaussian). Operating directly on the DAG manifold from step~$0$, \texttt{MARL-CD (OrdElite)} achieves substantially lower mean SHD on both settings while using $19.7\times$--$20.8\times$ fewer unique evaluations and running $3.1\times$--$3.7\times$ faster.

\clearpage
\section{Matched-Budget Isolation of 30-Node \texttt{OrdElite}}
\label{app:ordelite}

To separate the effect of rollout horizon and update budget scaling (\texttt{T60,U250}) from Topological-Order Relocation Elite Warm-Start (\texttt{OrdElite}, Eq.~\eqref{eq:ord_elite}) on 30-node Gaussian SEMs, Table~\ref{tab:exp1_30_ordelite} compares the base configuration against both matched-budget \texttt{T60,U250} variants ($\approx 241\text{k}$ unique evaluations each).

\begin{table}[ht]
\centering
\caption{Matched-budget isolation of horizon scaling (\texttt{T60,U250}) and topological-order elite warm-start (\texttt{OrdElite}) on 30-node Gaussian SEMs. Both \texttt{T60,U250} variants consume $\approx 241\text{k}$ unique evaluations.}
\label{tab:exp1_30_ordelite}
\scriptsize
\setlength{\tabcolsep}{4pt}
\resizebox{\textwidth}{!}{%
\begin{tabular}{lcccccc}
\toprule
Configuration & SHD ($\downarrow$) & FDR ($\downarrow$) & TPR ($\uparrow$) & Unique Evals & Time (s) & Paired vs.\ Prev.\ (W/T/L, $p$) \\
\midrule
MARL-CD (T30, U180, base) & 16.40 $\pm$ 15.76 & 0.131 $\pm$ 0.103 & 0.949 $\pm$ 0.046 & 87,047 & 1,011.9 & --- \\
MARL-CD (T60, U250, w/o OrdElite) & 9.80 $\pm$ 14.05 & 0.083 $\pm$ 0.097 & 0.974 $\pm$ 0.035 & 240,868 & 2,413.6 & 35 / 11 / 4 ($2.60 \times 10^{-6}$) \\
\textbf{MARL-CD (T60, U250 + OrdElite)} & \textbf{5.26 $\pm$ 12.60} & \textbf{0.040 $\pm$ 0.083} & \textbf{0.985 $\pm$ 0.028} & 240,789 & 3,661.9 & 27 / 18 / 5 ($1.62 \times 10^{-4}$) \\
\midrule
CORL-2 (5k ep, reference) & 8.50 $\pm$ 16.34 & 0.070 $\pm$ 0.109 & 0.978 $\pm$ 0.036 & 320,000 & 1,294.3 & --- \\
\bottomrule
\end{tabular}}
\end{table}

\clearpage
\section{Supplementary Implementation and Statistical Details}
\label{app:stats_details}

\paragraph{Cached Regression Backends and Score Normalization.}
To guarantee exact objective parity with \texttt{RL-BIC}~\cite{zhu2020causal}, \texttt{CORL}~\cite{wang2021ordering}, and \texttt{ALIAS}~\cite{duong2025alias}, \texttt{MARL-CD} caches parent-set residual sums of squares $\mathrm{RSS}_i(\mathrm{pa}_A(i))$ across all three regression backends:
\begin{enumerate}
    \item \textbf{Linear Regression (\texttt{LR}):} Precomputes the $(d+1) \times (d+1)$ augmented Gram matrix $\mathbf{G} = [\mathbf{X}, \mathbf{1}]^\top [\mathbf{X}, \mathbf{1}]$ once; evaluating any parent set of size $k$ solves a $(k+1) \times (k+1)$ linear system in $O(k^3)$ independent of sample size $m$.
    \item \textbf{Quadratic Regression (\texttt{QR}):} Precomputes the Gram matrix over all $d + \binom{d+1}{2}$ linear, squared, and pairwise interaction basis terms, solving exact least squares for the active basis subset induced by $\mathrm{pa}_A(i)$. Following~\cite{zhu2020causal}, the complexity penalty counts active parents $|\mathrm{pa}_A(i)|$ rather than the expanded quadratic basis dimension.
    \item \textbf{Gaussian Process Regression (\texttt{GPR}):} Uses the standard non-optimized, per-parent-set median-bandwidth RBF kernel $K_0(u, v) = \exp\!\left(-\frac{1}{2}\|u - v\|_2^2 / \sigma_{\mathrm{med}}^2\right)$ on $\mathbf{X}_{\mathrm{pa}(i)}$ with jitter $10^{-10} I_m$, where $\sigma_{\mathrm{med}}$ is the median pairwise Euclidean distance within $\mathbf{X}_{\mathrm{pa}(i)}$. For each newly visited parent set $P$, a single Cholesky factorization of $K_0 + 10^{-10} I_m$ computes $\hat{\mathbf{y}}_j = K_0 (K_0 + 10^{-10} I_m)^{-1} \mathbf{y}_j$ and caches $\mathrm{RSS}_j(P) = \|\mathbf{y}_j - \hat{\mathbf{y}}_j\|_2^2 + 1.0$ (matching the numerical offset convention of~\cite{zhu2020causal}) simultaneously for all non-parent targets $j \notin P$.
\end{enumerate}
Following~\cite{zhu2020causal}, the full-parent lower bounds are $S_L = \log(\sum_i \mathrm{RSS}_i(V\setminus\{i\})/m + 10^{-8})$ for \texttt{BIC2} (derived from $\mathrm{BIC}_{\mathrm{EV}}(A) = m d \log(\frac{1}{m d}\sum_i \mathrm{RSS}_i) + |E(A)|\log m$ by dividing by $m d$ and dropping the constant $-\log d$) and $s_{L,i} = \log(\mathrm{RSS}_i(V\setminus\{i\})/m + 10^{-8})$, $S_L = \sum_i s_{L,i}$ for unequal-variance \texttt{BIC}, with empty-graph upper bound $S_U$ computed analogously on $\mathrm{pa}_A(i) = \emptyset$. In implementation, a $10^{-8}$ numerical stability floor is added inside every log-residual term and normalization denominator (e.g., $\kappa = S_0 / \max(S_U - S_L, 10^{-8})$).

\paragraph{Optimization, Architecture, Elite Warm-Start, and Rectified Buffer Details.}
Across all nine benchmarks, \texttt{MARL-CD} fixes hidden widths ($d_e = 48, d_h = 64, d_a = 64, d_c = 128$) and reward-shaping weight $\beta = 0.35$, scaling only batch sizing with dimension ($d_{\mathrm{view}} = 128$, PPO mini-batch $48$ at $d = 30$ vs.\ $d_{\mathrm{view}} = 64$, mini-batch $64$ at $d \le 12$). In Section~\ref{sec:method_mappo}, the elite archive stores $K = 20$ unique DAGs with warm-start ceiling $\rho_{\max} = 0.45$ and Boltzmann temperature $\tau = 0.25$. When \texttt{OrdElite} is enabled, topological relocation triggers with probability $p_{\mathrm{ord}} = 0.6$ (preferring $\mathcal{E}_{\mathrm{sparse}}$ with probability $0.75$ when non-empty), selects a pivot node from a $0.7$ local-BIC softmax / $0.3$ uniform mixture, and relocates it either within a local window of width $\max(2, \lfloor d/3 \rfloor)$ (probability $0.65$) or to a uniformly random position (probability $0.35$). Each \texttt{MAPPO} update computes GAE with $\gamma = 0.99$ and $\lambda_{\mathrm{GAE}} = 0.95$, and executes $K_{\mathrm{ppo}} = 4$ epochs of mini-batch Adam ($\eta = 3 \times 10^{-4}$, global gradient norm clipped at $0.5$) with clipping threshold $\epsilon = 0.2$, value-loss coefficient $c_v = 0.5$, linearly annealed entropy coefficient $c_{\mathrm{ent}}^{(u)}$ decaying from $0.03$ to $0.005$, rectified batch size $|\mathcal{B}_{\mathrm{rect}}| = 128$, distillation weight $\alpha_{\mathrm{rect}} = 0.15$, and advantage floor $\delta = 0.05$. The \texttt{RectifiedExperienceBuffer} has capacity $8{,}000$; when full, it retains the top $50\%$ highest-quality entries alongside the $50\%$ most recent entries. Every $5$ insertions (once $\ge 30$ entries are stored), a $C = 3$-component diagonal Gaussian Mixture Model (GMM) is fitted to standardized 7-dimensional transition descriptors $\zeta_n$ comprising in-degree and out-degree ratios, local score $s_i(A_t)$, $\log(1 + h_i(A_t))$, active-edit indicator $\mathbb{I}[a_{i,t} \neq i]$, advantage $\hat{A}^{\mathrm{adv}}_{i,t}$, and reward $r_{i,t}$. Sampling probabilities weight entry $n$ proportionally to $(q_n - q_{\min} + 10^{-3})\exp\!\big(0.25\,\mathrm{clip}(\log p_{\mathrm{GMM}}(\zeta_n) - \max_{n'}\log p_{\mathrm{GMM}}(\zeta_{n'}), -10, 0)\big)$, falling back to pure quality weights on intermediate updates between refits to amortize EM overhead.

\paragraph{Baseline Implementation Notes and Hardware.}
To ensure full reproducibility across libraries, we record the exact baseline configurations and hardware environment used in Section~\ref{sec:experiments}:
\begin{itemize}
    \item \textbf{RL baselines:} \texttt{CORL-2} uses the official PyTorch Transformer-encoder / LSTM-pointer-decoder implementation from \texttt{gCastle}~\cite{wang2021ordering,zhang2021gcastle} with \texttt{reward\_mode='episodic'}, which implements the step-wise dense-reward formulation of~\cite{wang2021ordering}. When running the official \texttt{RL-BIC} codebase under \texttt{scikit-learn} $\ge 1.x$, we resolved a 1D-array broadcasting discrepancy in its \texttt{GPR} score-bound routine so that scalar bounds match the reference implementation to within $8 \times 10^{-10}$.
    \item \textbf{Non-RL baselines and preprocessing:} \texttt{PC} uses Fisher-$z$ tests at $\alpha = 0.05$; \texttt{DAG-GNN} uses $100$ epochs and $k_{\max} = 10$ augmented-Lagrangian iterations (requiring $1{,}104$--$2{,}786\text{s}$ per seed on linear benchmarks); \texttt{NOTEARS-MLP} uses weight threshold $0.3$; \texttt{GraN-DAG} uses $10{,}000$ iterations with Jacobian thresholding; for linear \texttt{NOTEARS} and \texttt{GOLEM} on $m = 5{,}000$, we apply an exact thin-QR reduction $\mathbf{X} = \mathbf{Q}\mathbf{R}$ (preserving every column residual identically), running \texttt{GOLEM-EV} ($\lambda_1 = 0.02$) on equal-variance and \texttt{GOLEM-NV} ($\lambda_1 = 2 \times 10^{-3}$) on unequal-variance linear benchmarks for $50{,}000$ Adam iterations (verified converged against $100{,}000$ iterations~\cite{ng2020role}); and \texttt{GES} uses \texttt{causal-learn} (\texttt{local\_score\_BIC}) to avoid a dense-graph cycling bug observed in \texttt{gCastle}'s \texttt{GES} (with maximum parent-set size $6$ at $d = 30$, where one dense instance still timed out). Note that \texttt{GES} optimizes score-equivalent unequal-variance BIC and returns a CPDAG; Appendix~\ref{app:bic_full} additionally evaluates \texttt{MARL-CD} under unequal-variance \texttt{BIC}, where it likewise achieves roughly half the SHD of \texttt{GES}. For CPDAG-returning methods (\texttt{PC}, \texttt{GES}), our evaluation counts each undirected edge once and treats it favorably when matching the true skeleton, avoiding the undirected-edge double-counting artifact in \texttt{gCastle}'s \texttt{MetricsDAG}. On the GP and Sachs benchmarks, features are standardized consistently across all methods.
    \item \textbf{Hardware and runtime protocol:} All runs were executed on a workstation with an NVIDIA RTX 3060 (12~GB VRAM) and a 16-thread CPU using $4$--$6$ concurrent single-thread workers (\texttt{OMP\_NUM\_THREADS=1}); thus wall-clock times reflect per-seed elapsed runtime under parallel throughput, whereas unique candidate evaluations serve as the hardware-independent measure of sample efficiency.
    \item \textbf{Soft-penalty ablation schedule:} In Section~\ref{sec:exp_ablation}, \texttt{Soft Penalty (w/o Hard Coord.)} preserves complete 1-step \textsc{Add}/\textsc{Delete}/\textsc{Reverse} semantics with zero cycle-idle penalty and updates the acyclicity-penalty weights every $\Delta u = 10$ updates via $\lambda_1 \leftarrow \min(\lambda_1 + 0.5, \lambda_{1,\mathrm{upper}})$ and $\lambda_2 \leftarrow \min(5\lambda_2, 10.0)$, reaching a $94\%$ DAG ratio by update $120$.
\end{itemize}

\begin{table}[ht]
\centering
\caption{Summary of experimental benchmarks, scoring configurations, and RL iteration budgets. \texttt{RL-BIC} uses batch size $64$ ($128$ on 30-node benchmarks); \texttt{CORL-2} uses batch size $64$ and embedding dimension $64$; \texttt{MARL-CD} uses $N_{\mathrm{env}}$ parallel environments and rollout horizon $T$ for $U$ policy updates.}
\label{tab:exp_budgets}
\small
\setlength{\tabcolsep}{4pt}
\resizebox{\textwidth}{!}{%
\begin{tabular}{lcccccc}
\toprule
Benchmark & $(d, m)$ & Reg. & Seeds & RL-BIC2 Budget & CORL-2 Budget & MARL-CD Budget $(U, N_{\mathrm{env}}, T)$ \\
\midrule
12-Node Linear (4 settings) & $(12, 5000)$ & \texttt{LR} & 50 & $6{,}000$ epochs & $2{,}000$ episodes & $(120, 16, 18)$ \\
\quad\emph{12-Node Full-Budget Convergence} & $(12, 5000)$ & \texttt{LR} & 20 & $20{,}000$ epochs & $2{,}000$ episodes & $(120, 16, 18)$ \\
30-Node Sparse Linear (2 settings) & $(30, 5000)$ & \texttt{LR} & 50 & $8{,}000$ epochs & $5{,}000$ episodes & $(180, 16, 30)$ \& $(250, 16, 60)$+\texttt{OrdElite} \\
\quad\emph{30-Node Full-Budget Check} & $(30, 5000)$ & \texttt{LR} & 5 & $40{,}000$ epochs & $5{,}000$ episodes & $(180, 16, 30)$ \& $(250, 16, 60)$+\texttt{OrdElite} \\
10-Node Quadratic & $(10, 3000)$ & \texttt{QR} & 50 & $6{,}000$ epochs & $2{,}000$ episodes & $(120, 16, 16)$ \\
10-Node 40-Edge GP & $(10, 1000)$ & \texttt{GPR} & 50 & $20{,}000$ epochs & $2{,}000$ episodes & $(90, 12, 18)$ \& $(250, 16, 28)$ \\
Sachs Network & $(11, 853)$ & \texttt{GPR} & 50 & $20{,}000$ epochs & $2{,}000$ episodes & $(90, 12, 16)$ \\
12-Node Ablation & $(12, 5000)$ & \texttt{LR} & 50 & --- (10 variants) & --- & $(120, 16, 18)$ \\
\bottomrule
\end{tabular}}
\end{table}

\paragraph{Statistical Testing Details and Paired Effect Sizes.}
All reported standard deviations use sample standard deviation ($\mathrm{ddof} = 1$), and all paired tests use two-sided Wilcoxon signed-rank tests (\texttt{scipy.stats.wilcoxon} v1.16.1, \texttt{method='auto'}, excluding zero differences so $n_{\mathrm{eff}} = \mathrm{W} + \mathrm{L}$). Because SciPy's \texttt{method='auto'} switches to a normal approximation whenever ties occur ($T > 0$), we additionally verified exact conditional $p$-values (\texttt{method='exact'}) wherever $n_{\mathrm{eff}} \le 25$, confirming identical significance decisions across all main-table comparisons (e.g., \texttt{Eq-Gauss}/\texttt{Eq-LiNGAM} vs.\ \texttt{CORL-2}: $p_{\mathrm{exact}} = 0.219 / 0.109$ vs.\ $p_{\mathrm{auto}} = 0.173 / 0.075$; 20-seed convergence analysis vs.\ \texttt{RL-BIC2 (20k)}: $p_{\mathrm{exact}} = 0.020$ vs.\ $p_{\mathrm{auto}} = 0.021$). Table~\ref{tab:app_corl_ci} summarizes the paired mean SHD differences and $95\%$ paired $t$-confidence intervals between \texttt{MARL-CD} and \texttt{CORL-2} across all nine \texttt{BIC2} benchmarks.

\begin{table}[ht]
\centering
\caption{Paired mean SHD differences $\Delta\mathrm{SHD} = \mathrm{SHD}_{\mathrm{MARL}} - \mathrm{SHD}_{\mathrm{CORL}}$ (negative favors \texttt{MARL-CD}) with $95\%$ paired $t$-confidence intervals across all nine \texttt{BIC2} benchmarks.}
\label{tab:app_corl_ci}
\small
\begin{tabular}{lccc}
\toprule
Benchmark & $\Delta\mathrm{SHD}$ & $95\%$ Paired $t$-CI & Wilcoxon $p$ \\
\midrule
12-Node \texttt{Eq-Gauss} & $+0.36$ & $[-0.12, +0.84]$ & 0.173 \\
12-Node \texttt{Eq-LiNGAM} & $+0.38$ & $[-0.06, +0.82]$ & 0.075 \\
12-Node \texttt{Uneq-Gauss} & $-0.40$ & $[-1.21, +0.41]$ & 0.325 \\
12-Node \texttt{Uneq-LiNGAM} & $-0.38$ & $[-1.17, +0.41]$ & 0.312 \\
30-Node \texttt{Gaussian} (\texttt{OrdElite}) & $-3.24$ & $[-6.20, -0.28]$ & 0.043 \\
30-Node \texttt{LiNGAM} (\texttt{OrdElite}) & $-1.22$ & $[-4.15, +1.71]$ & 0.781 \\
10-Node \texttt{Quadratic} & $0.00$ & $[0.00, 0.00]$ & 1.000 \\
10-Node \texttt{40-Edge GP} (\texttt{250up}) & $+0.70$ & $[+0.22, +1.18]$ & 0.006 \\
11-Node \texttt{Sachs} (\texttt{90up}) & $+0.10$ & $[-0.25, +0.45]$ & 0.589 \\
\bottomrule
\end{tabular}
\end{table}

\end{document}